%% file: main.tex
\documentclass{article}
\usepackage{iclr2027_conference,times}
\input{math_commands.tex}

\usepackage[hidelinks]{hyperref}
\usepackage{url}
\usepackage{booktabs}
\usepackage{placeins}
\usepackage{amsmath,amssymb,amsthm}
\usepackage{xcolor}
\usepackage{microtype}
\usepackage{graphicx}
\usepackage{tikz}
\usetikzlibrary{arrows.meta,calc}
\usepackage{pgfplots}
\usepgfplotslibrary{groupplots}
\usepgfplotslibrary{statistics}
\pgfplotsset{compat=1.18}
\usepackage{multirow}
\usepackage{tcolorbox}
\tcbuselibrary{breakable}
\usepackage{titletoc}

\titlecontents{section}[2.5em]
  {\vskip 4pt\bfseries}
  {\contentslabel{2.5em}}
  {\hspace*{-2.5em}}
  {\titlerule*[0.5pc]{.}\contentspage}
\titlecontents{subsection}[5.2em]
  {\vskip 1pt}
  {\contentslabel{3.2em}}
  {\hspace*{-3.2em}}
  {\titlerule*[0.5pc]{.}\contentspage}
\newcommand{\DoAppendixToC}{%
  \startcontents
  \begingroup
  \small
  \printcontents{}{1}{\hrulefill\vskip0pt}
  \vskip0pt\noindent\hrulefill\par
  \endgroup
}

\newtheorem{theorem}{Theorem}
\newtheorem{proposition}[theorem]{Proposition}
\newtheorem{corollary}[theorem]{Corollary}
\theoremstyle{remark}
\newtheorem{remark}{Remark}
\newtcolorbox{theoryblock}[1][]{
  colback=gray!15!white,
  colframe=gray!20!white,
  boxrule=0pt,
  boxsep=0pt,
  left=2pt,
  right=2pt,
  top=4pt,
  bottom=4pt,
  breakable,
  #1
}

\newcommand{\method}{\textsc{RPR}}

\newcommand{\rev}[1]{\textcolor{black}{#1}}
\newenvironment{revblock}{\color{black}}{}

\newcommand{\pmsd}[1]{\ensuremath{_{#1}}}

\title{Adapting Molecular Foundation Models for Macrocyclic Peptide Affinity Prediction via Robust Proxy Rehearsal}
\author{\textbf{Loka Li}$^{1}$, \textbf{Kun Zhang}$^{1,2}$\\
\normalfont $^{1}$Mohamed bin Zayed University of Artificial Intelligence \quad
$^{2}$Carnegie Mellon University}
\iclrfinalcopy

\begin{document}
\maketitle
\suppressfloats[t] 

\begin{abstract}
\rev{Adapting a molecular foundation model to macrocyclic peptides should improve peptide affinity
prediction without losing the small-molecule accuracy the model already has. We call keeping that
accuracy \emph{retention}. Retention is hard even to measure here, because the model's original affinity
corpus is not released: it has to be estimated on a proxy built from public measurements, whose
protein-family composition and coverage differ from the true pretraining mixture. We therefore ask which
per-family quantity should be controlled when the proxy is imperfect. Minimising the largest absolute
family risk is not enough, because the hardest family may be one that adaptation has already improved.
Controlling each family's degradation \emph{relative to the pretrained model} is enough: we show that
the largest such degradation is exactly the worst-case retention over all family compositions of the
source, and a conditional bound separates the effects of finite sampling, within-family mismatch and
missing coverage. We turn this into Robust Proxy Rehearsal (\method{}), which rehearses proxy data under
reference-relative penalties and adaptively emphasises the families that degrade during adaptation.
Instantiated with Boltz-2 and run over three random seeds, \method{} improves on uniform replay on both
sides of the trade-off, raising the median within-family Spearman correlation from 0.38 to 0.46 on small
molecules and from 0.17 to 0.26 on macrocycles, while also improving two external peptide benchmarks; it also
halves the largest per-family degradation on held-out small-molecule data, from 0.44 down to 0.23.
The code is publicly available at \url{https://github.com/lokali/RPR}.}
\end{abstract}

\section{Introduction}
\label{sec:intro}

\begin{table}[t]
\caption{\textbf{All methods use labeled target-domain data but differ in whether and
how they use source-domain information.} Source-domain information comprises data or
information derived from such data ($\checkmark$: required; $\times$: not required).
Pretrained parameters alone do not count as
source-domain information. No method has access to Boltz-2's actual affinity
corpus~\citep{passaro2025boltz2}, which is curated and not redistributed. FT: target-only fine-tuning;
$L^2$-SP: $L^2$ starting point; EWC: elastic weight consolidation; OD: output
distillation; UR: uniform replay; AGEM: averaged gradient episodic memory; RPR:
robust proxy rehearsal. See
Section~\ref{sec:intro} for detailed descriptions of the methods.}
\label{tab:methods}
\centering
\small
\resizebox{\ifdim\width>\linewidth\linewidth\else\width\fi}{!}{%
\begin{tabular}{l c l l}
\toprule
Method & Source info.? & Form (if required) & Mechanism \\
\midrule
FT~\citep{amini2026boltzft} & $\times$ & --- & Fine-tune on target only \\
$L^2$-SP~\citep{li2018explicit} & $\times$ & --- & Penalise $\|\theta-\theta_0\|$ \\
EWC~\citep{kirkpatrick2017overcoming} & $\checkmark$ & Fisher matrix from proxy data & Penalise $\|\theta-\theta_0\|_F$ with diagonal Fisher $F$ \\
OD~\citep{li2016learning} & $\checkmark$ & teacher outputs on proxy data & Match teacher outputs \\
UR~\citep{chaudhry2019tiny} & $\checkmark$ & proxy data & Draw half of each batch from proxy \\
AGEM~\citep{chaudhry2019agem} & $\checkmark$ & gradients on proxy data & Project conflicting gradients \\
\midrule
\method{} (ours) & $\checkmark$ & grouped proxy data & Reference-relative worst-group rehearsal \\
\bottomrule
\end{tabular}}
\vspace{-2mm}
\end{table}

Binding-affinity prediction helps prioritize protein--ligand pairs for experimental
validation in drug discovery~\citep{passaro2025boltz2}. Macrocyclic peptides are an
attractive modality because they can combine antibody-like affinity and selectivity
with the tissue penetration and tunable pharmacokinetic properties associated with
smaller therapeutics. They extend the chemical space of conventional small molecules,
can engage traditionally challenging protein surfaces, and offer opportunities for
oral drug development~\citep{driggers2008macrocycles,doak2014bro5,vinogradov2019macrocyclic}.
These advantages have drawn growing attention from the pharmaceutical industry.
Molecular foundation models are a natural starting point for predicting their
affinities. The AlphaFold family~\citep{jumper2021alphafold} has attracted substantial attention for biomolecular
structure prediction, but the latest AlphaFold~3~\citep{abramson2024alphafold3,alphafold3implementation} provides only an inference pipeline for structure prediction, without a
fine-tuning pipeline or an affinity head.
Boltz-2~\citep{passaro2025boltz2}, as a representative open-weight alternative,
couples structure prediction with a learned affinity predictor and releases its
model weights, and an open-source framework supports fine-tuning its affinity
head~\citep{amini2026boltzft}. However, its affinity training focuses on small molecules with at
most 50 heavy atoms, so extending it to the larger macrocyclic peptides requires
further fine-tuning.

However, because fine-tuning modifies the predictor originally trained on small
molecules, updates that improve peptide affinity prediction can degrade its
small-molecule performance---a form of catastrophic
forgetting~\citep{mccloskey1989catastrophic,kirkpatrick2017overcoming}.
Such forgetting is costly. Small molecules remain the dominant modality in drug
discovery, and programs may consider both peptide and small-molecule
candidates against the same protein target, motivating a single predictor that
remains reliable on both modalities. Moreover, knowledge learned from small
molecules may provide transferable protein--ligand interaction patterns that are
difficult to learn from scarce peptide data alone. We therefore study a joint adaptation and
retention problem: improving affinity prediction for macrocyclic peptides while
maintaining the pretrained model's capabilities for small molecules.

Prior Boltz-2 adaptations have addressed protein--protein
affinity~\citep{king2025boltzppi} and project-specific small-molecule
potency~\citep{amini2026boltzft}, but focus primarily on the new task. Our joint objective also requires retaining the original capability, which
target-only fine-tuning (FT) does not provide. Continual learning offers two families
of such methods (Table~\ref{tab:methods}). Parameter-space methods keep weights
near pretrained values: $L^2$ starting-point regularization
($L^2$-SP)~\citep{li2018explicit} penalizes the distance to them, and elastic weight
consolidation (EWC)~\citep{kirkpatrick2017overcoming} weights this penalty by a
Fisher matrix estimated on source data. Data-dependent methods use source examples
directly: output distillation (OD)~\citep{li2016learning} matches a frozen teacher's
predictions on them, uniform replay (UR)~\citep{chaudhry2019tiny} interleaves them
with target examples, and averaged gradient episodic memory
(AGEM)~\citep{chaudhry2019agem} projects out updates that conflict with their
gradients. Each family has a limitation in our setting: parameter constraints limit
how far weights move rather than how much predictions degrade, while
data-dependent methods safeguard only the portion of the source domain that their
available examples can faithfully represent.

The ideal source examples would therefore be Boltz-2's original affinity training
data, which by construction represent the source domain, but two obstacles prevent
their use. First, the curated data cannot be directly downloaded: although Boltz-2 describes
its affinity curation in detail~\citep{passaro2025boltz2}, neither its code repository
nor its Hugging Face organization releases it. Second,
rebuilding the described corpus exceeds the compute and storage of most academic
laboratories. It comprises about
4.6M protein--ligand examples (1.2M measured affinities and 3.4M binary labels), each needing a co-folding pass to produce the trunk features the affinity head
consumes. At a measured 20 seconds per complex on an A100 GPU, this amounts to over
25{,}000 GPU-hours (more than four months on a dedicated eight-GPU node) and about
1\,PB of uncropped embeddings, before
multiple-sequence alignments add a further ${\geq}1{,}800$ GPU-hours
(Appendix~\ref{app:data-construction}). 
Therefore, in practice we can only rehearse a tractable proxy built from public
affinity databases, whose protein coverage and composition may differ from those of the original corpus. This raises our central question: \emph{how should an imperfect proxy be used during fine-tuning to retain the model's small-molecule capability?}

Our key idea is to use the proxy not to preserve its average performance, but to identify and protect the parts of the source capability that deteriorate most during adaptation. We group proxy examples into protein families, operationalized as sequence-similarity clusters, and measure each family's degradation relative to the frozen pretrained model. This reference-relative view is crucial: unlike group distributionally robust optimization (group DRO)~\citep{sagawa2020distributionally}, which minimizes the largest absolute group loss, it distinguishes deterioration caused by fine-tuning from groups that were already difficult before adaptation (Figure~\ref{fig:intro_overview}b). Building on reference-relative retention and minimax regret~\citep{li2025retentioncentric,agarwal2022minimax}, we show in Section~\ref{sec:theory} that, when the proxy covers every source family and the within-family distributions match, the largest family-wise degradation exactly characterizes retention under unknown family proportions; we also formalize how proxy--source mismatch limits this guarantee. This motivates Robust Proxy Rehearsal (\method{}; Figure~\ref{fig:method}), which interleaves target and proxy examples while adaptively emphasizing protein families whose losses have increased most relative to the pretrained reference. Because reference losses are cached once, \method{} needs neither the pretraining corpus nor a second frozen model during adaptation.

\input{figures/intro_overview}

In summary, we make three contributions. First, a \emph{retention criterion}: we formulate affinity-model adaptation when the pretraining corpus is unavailable, and establish reference-relative worst-family degradation as the retention objective under unknown family proportions, in contrast to the absolute worst-group risk of group DRO. Second, a \emph{proxy-transfer analysis}: we characterize what breaks when only an imperfect proxy is available, separating finite-sample uncertainty, within-family mismatch and missing coverage, and identifying which terms are unobservable without the original corpus. Third, a \emph{practical instantiation}: we introduce \method{}, which combines target learning with reference-relative source penalties and adaptive family weighting, and study empirically when this criterion helps, across macrocyclic peptides, small molecules and two external peptide benchmarks under matched target exposure, against fine-tuning, parameter regularization, distillation, replay and gradient projection. \rev{Macrocyclic peptides are the instantiation rather than the scope of the method: \method{} needs only a target stream, a source proxy and a grouping of that proxy into protein families, and the retention criterion of Section~\ref{sec:theory} is a statement about unknown family proportions that does not refer to the ligand chemistry at all. Accordingly, retention here is measured on small molecules and the two external benchmarks are protein--protein affinity sets, neither of which is a macrocycle benchmark.}

\input{theoretical_analysis}

\section{Robust Proxy Rehearsal}
\label{sec:method}

\method{} turns the family-wise, reference-relative criterion of
Theorem~\ref{thm:relative-retention} into a training procedure
(Figure~\ref{fig:method}). The criterion motivates the method rather than being
optimized exactly: we pass from the population quantity $\max_g\Delta_g$ to a
per-record surrogate, and then to a stochastic estimator of that surrogate driven by
the stream sampler. We state each step below and quantify both gaps. We instantiate it with a pretrained Boltz-2 affinity
predictor $f_{\theta_0}$, macrocyclic peptides as target and the small-molecule proxy as source. We freeze the structural backbone and fine-tune the
affinity modules. The fixed pretrained reference supplies a cached pointwise loss for
every source record, so training needs neither the original corpus nor a second
reference forward pass. All methods start from $\theta_0$ with the same target data; Table~\ref{tab:methods} summarizes how each uses the source information, and in what form.

\suppressfloats[t] 
\begin{table}[t]
\caption{\textbf{Target and source proxy streams.} Counts after the filtering of Appendix~\ref{app:data-construction}, before the family-disjoint split of Section~\ref{sec:exp}. Target ligands contain a $\geq\!12$-atom ring, source ligands span 15--45 heavy atoms, and protein families are MMseqs2 clusters at 30\% identity. Storage covers the per-record MSAs and uncropped embeddings for training; MSA search also needs a 1.4\,TB local ColabFold database. Pro.: protein; Lig.: ligand; Emb.: embedding.}
\label{tab:streams}
\centering
\small
\resizebox{\ifdim\width>\linewidth\linewidth\else\width\fi}{!}{%
\begin{tabular}{lrrrrrr}
\toprule
 & Pro.--Lig.\ Pairs & Pro. & Lig. & Pro.\ Families & MSA (GB) & Emb.\ (TB) \\
\midrule
Target (macrocyclic peptides, $>\!50$ heavy atoms) & $19{,}959$ & $837$ & $10{,}419$ & $355$ & $15.2$ & $3.3$ \\
Source proxy (small molecules, $\leq\!50$ heavy atoms) & $19{,}993$ & $518$ & $16{,}974$ & $248$ & $12.1$ & $3.9$ \\
\midrule
Shared between streams & --- & $274$ & $0$ & $248$ & --- & --- \\
\textbf{Total}          & $39{,}952$ & $1{,}081$ & $27{,}393$ & $355$ & $27.3$ & $7.2$ \\
\bottomrule
\end{tabular}}
\end{table}

\paragraph{Reference-relative rehearsal objective.}
For a record $i$, write the pointwise part of the Boltz-2 affinity loss as
\begin{equation}
\label{eq:rpr-pointwise-loss}
\ell_i^{\mathrm{pt}}(\theta)
=w_{\mathrm{abs}}\ell_i^{\mathrm{abs}}(\theta)
+w_{\mathrm{bin}}\ell_i^{\mathrm{bin}}(\theta),
\end{equation}
and let $\mathcal{L}^{\mathrm{pair}}(\theta;\mathcal{B})$ denote the
within-assay pairwise term for batch $\mathcal{B}$. On a target batch
$\mathcal{B}_T$, we retain the original affinity objective
\begin{equation}
\label{eq:rpr-target-loss}
\mathcal{L}_T(\theta;\mathcal{B}_T)
=\frac{1}{|\mathcal{B}_T|}\sum_{i\in\mathcal{B}_T}
\ell_i^{\mathrm{pt}}(\theta)
+w_{\mathrm{pair}}\mathcal{L}^{\mathrm{pair}}(\theta;\mathcal{B}_T).
\end{equation}
For a source record $i$ in family $g_i$, we instead measure positive degradation
relative to the cached reference loss,
\begin{equation}
\label{eq:rpr-excess}
e_i(\theta)=
\left[\ell_i^{\mathrm{pt}}(\theta)
-\ell_i^{\mathrm{pt}}(\theta_0)-\epsilon\right]_+,
\end{equation}
where $\epsilon\geq0$ is a retention tolerance. Given family weights
$q\in\Pi_G$, the loss on a source batch $\mathcal{B}_S$ is
\begin{equation}
\label{eq:rpr-source-loss}
\mathcal{L}_S^{\mathrm{RPR}}(\theta;\mathcal{B}_S,q)
=\frac{\lambda G}{|\mathcal{B}_S|}
\sum_{i\in\mathcal{B}_S}q_{g_i}e_i(\theta)
+w_{\mathrm{pair}}\mathcal{L}^{\mathrm{pair}}(
\theta;\mathcal{B}_S).
\end{equation}
The factor $G$ makes uniform initialization, $q_g=1/G$, recover unit source
weight before scaling by $\lambda$. Equation~\ref{eq:rpr-excess} penalizes each record
separately, whereas Theorem~\ref{thm:relative-retention} constrains the family mean
$\Delta_g$, in which improvements offset degradations. The per-record form is the more
conservative of the two: the pointwise bound
$\ell_i^{\mathrm{pt}}(\theta)-\ell_i^{\mathrm{pt}}(\theta_0)\leq\epsilon+e_i(\theta)$
gives $\Delta_g\leq\epsilon+\mathbb{E}_g[e_i(\theta)]$ in expectation; driving the penalty to zero
therefore certifies $\Delta_g\leq\epsilon$, but a small positive penalty does not, and
the source pairwise term, which is retained without family reweighting, carries no such
bound. Alternating target and source assay batches gives a stochastic objective that combines Equations~\ref{eq:rpr-target-loss}
and~\ref{eq:rpr-source-loss}, with their frequencies determined by the
stream sampler. For the pairwise term, the independent unit is an assay block sampled
with weights matching the analyzed family risk, because the quadratically many within-assay comparisons are not independent.

\paragraph{Adaptive family weights and optimization.}
At step $t$, let $\mathcal{I}_g^t$ contain the source records from family $g$
observed across workers. For an observed family, we compute its batch mean excess
$m_g^t=|\mathcal{I}_g^t|^{-1}\sum_{i\in\mathcal{I}_g^t}e_i$ and update an
exponential moving average
\begin{equation}
\label{eq:rpr-ema}
\bar e_g^t=\rho\bar e_g^{t-1}+(1-\rho)m_g^t.
\end{equation}
The first observation initializes $\bar e_g$ directly. We then apply an
exponentiated-gradient update to observed families and renormalize,
\begin{equation}
\label{eq:rpr-q-update}
q_g^{t+1}=
\frac{q_g^t\exp\!\left(\eta\,\mathbf{1}
\{\mathcal{I}_g^t\neq\varnothing\}\bar e_g^t\right)}
{\sum_{h=1}^G q_h^t\exp\!\left(\eta\,\mathbf{1}
\{\mathcal{I}_h^t\neq\varnothing\}\bar e_h^t\right)}.
\end{equation}
Families with larger smoothed degradation receive more weight in
the source objective. The coefficient $\lambda$ sets the source-retention strength, $\eta$ controls adaptation of the family weights, and $\rho$
controls smoothing. Setting $\eta=0$ keeps $q$ uniform while retaining the relative excess and the pairwise term.

Relative to uniform replay, \method{} changes which source errors are prioritized,
not whether source data are used: it upweights observed loss increases rather than
average source difficulty. Relative to absolute group DRO, it compares each source
record with the pretrained reference. Because the per-record positive-part penalty
and online family weights only approximate the largest family degradation, we assess
retention empirically: Section~\ref{sec:exp} isolates these components by comparing
uniform replay, absolute and reference-relative objectives, fixed and adaptive family
weights, and the source sampler (Table~\ref{tab:ablation}), with all remaining
settings held constant. Appendix~\ref{app:joint-condition} gives a joint sufficient
condition for target improvement and source retention given additional target calibration data, although neither feasibility nor a strict improvement is guaranteed for every adaptation problem.

\begin{table}[t]
\caption{\textbf{Main results.} All methods start from Boltz-2~\citep{passaro2025boltz2}; the first row is the released pretrained Boltz-2 model without fine-tuning. Fam.\ $\rho$ is the median Spearman correlation over test families with at least ten records (36 source and 29 target families); the other metrics use all test records. External columns give $\rho$ on PpI\_ba (PpI), nc-PpI\_ba (nc-PpI) and both combined (All). In each column, bold marks the best of the eight rows. \rev{The baselines are target-only fine-tuning (FT)~\citep{amini2026boltzft}, $L^2$-SP~\citep{li2018explicit}, EWC~\citep{kirkpatrick2017overcoming}, output distillation (OD)~\citep{li2016learning}, uniform replay (UR)~\citep{chaudhry2019tiny} and AGEM~\citep{chaudhry2019agem}; Table~\ref{tab:methods} states what each one optimizes. Each fine-tuned entry is the mean over three random seeds, with the across-seed sd as a subscript, written to two decimals without its leading zero; the released model is seed-independent. Appendix Table~\ref{tab:main-singleseed} gives the seed-2027 results and Table~\ref{tab:main-perseed} gives the per-seed values behind these means.}}
\label{tab:main}
\centering
\small
\setlength{\tabcolsep}{1.3pt}
\resizebox{\ifdim\width>\linewidth\linewidth\else\width\fi}{!}{%
\begin{tabular}{l ccccc @{\hspace{4pt}} ccccc @{\hspace{4pt}} ccc}
\toprule
& \multicolumn{5}{c}{Small-molecule source ($n=1909$)} & \multicolumn{5}{c}{Macrocycle target ($n=2379$)} & \multicolumn{3}{c}{External ($n=1533$), $\rho\uparrow$} \\
\cmidrule(lr){2-6}\cmidrule(lr){7-11}\cmidrule(lr){12-14}
Method & Fam.\ $\rho\uparrow$ & $\rho\uparrow$ & $r\uparrow$ & RMSE$\downarrow$ & AUC$\uparrow$ & Fam.\ $\rho\uparrow$ & $\rho\uparrow$ & $r\uparrow$ & RMSE$\downarrow$ & AUC$\uparrow$ & PpI & nc-PpI & All \\
\midrule
Boltz-2 & 0.356 & 0.455 & 0.450 & 1.308 & 0.738 & 0.050 & 0.283 & 0.293 & 1.512 & 0.625 & 0.200 & 0.190 & 0.157 \\
\midrule
FT & 0.276\pmsd{.04} & 0.462\pmsd{.02} & 0.446\pmsd{.01} & 1.350\pmsd{.02} & 0.726\pmsd{.01} & 0.177\pmsd{.03} & 0.262\pmsd{.06} & 0.263\pmsd{.07} & 1.564\pmsd{.09} & 0.623\pmsd{.03} & 0.272\pmsd{.01} & 0.278\pmsd{.04} & 0.282\pmsd{.02} \\
$L^2$-SP & 0.279\pmsd{.04} & 0.391\pmsd{.10} & 0.404\pmsd{.07} & 1.398\pmsd{.11} & 0.704\pmsd{.04} & 0.186\pmsd{.03} & 0.256\pmsd{.11} & 0.256\pmsd{.10} & 1.647\pmsd{.06} & 0.621\pmsd{.05} & 0.220\pmsd{.04} & 0.206\pmsd{.05} & 0.201\pmsd{.00} \\
EWC & 0.351\pmsd{.03} & 0.378\pmsd{.08} & 0.390\pmsd{.06} & 1.398\pmsd{.12} & 0.701\pmsd{.04} & 0.182\pmsd{.03} & 0.290\pmsd{.09} & 0.289\pmsd{.08} & 1.584\pmsd{.07} & 0.637\pmsd{.04} & 0.210\pmsd{.06} & 0.247\pmsd{.03} & 0.194\pmsd{.03} \\
OD & 0.404\pmsd{.05} & 0.519\pmsd{.10} & 0.504\pmsd{.08} & 1.248\pmsd{.10} & 0.776\pmsd{.05} & 0.184\pmsd{.04} & 0.200\pmsd{.14} & 0.228\pmsd{.12} & 1.624\pmsd{.18} & 0.590\pmsd{.07} & 0.241\pmsd{.01} & 0.293\pmsd{.06} & 0.241\pmsd{.03} \\
UR & 0.384\pmsd{.07} & 0.567\pmsd{.05} & 0.538\pmsd{.05} & 1.230\pmsd{.09} & 0.790\pmsd{.03} & 0.171\pmsd{.05} & 0.265\pmsd{.04} & 0.275\pmsd{.04} & 1.570\pmsd{.01} & 0.622\pmsd{.03} & 0.230\pmsd{.08} & 0.320\pmsd{.05} & 0.246\pmsd{.06} \\
AGEM & 0.429\pmsd{.14} & 0.566\pmsd{.05} & 0.535\pmsd{.06} & 1.312\pmsd{.19} & 0.787\pmsd{.02} & 0.168\pmsd{.06} & 0.237\pmsd{.08} & 0.252\pmsd{.07} & 1.622\pmsd{.10} & 0.613\pmsd{.05} & 0.263\pmsd{.04} & 0.337\pmsd{.04} & 0.274\pmsd{.03} \\
\midrule
\method{} (ours) & \textbf{0.455}\pmsd{.04} & \textbf{0.603}\pmsd{.01} & \textbf{0.587}\pmsd{.01} & \textbf{1.152}\pmsd{.01} & \textbf{0.807}\pmsd{.01} & \textbf{0.261}\pmsd{.01} & \textbf{0.310}\pmsd{.03} & \textbf{0.322}\pmsd{.03} & \textbf{1.509}\pmsd{.04} & \textbf{0.646}\pmsd{.01} & \textbf{0.288}\pmsd{.04} & \textbf{0.349}\pmsd{.05} & \textbf{0.294}\pmsd{.06} \\
\bottomrule
\end{tabular}}
\end{table}

\section{Experiments}
\label{sec:exp}

\paragraph{Experimental setup.}
Both data streams follow Boltz-2's own affinity curation, so that each departs from its
training data only where intended (Appendix~\ref{app:data-construction}). The target
stream collects macrocyclic peptide affinities from ChEMBL and BindingDB, the
databases Boltz-2 curates from, and keeps peptide-like ligands (at least three amide
bonds, 500--3000\,Da) whose largest ring has at least 12 atoms and which have more than
50 heavy atoms, the size above which Boltz-2 discards molecules; every target ligand
therefore lies outside the range its affinity head was fitted on. The source proxy
applies Boltz-2's recipe to the same databases, keeping ligands of at most 50 heavy
atoms from single-protein assays that pass its hit-to-lead criteria, and draws whole
assays breadth-first over the 248 protein families (MMseqs2 clusters at 30\% identity)
shared with the target until it matches the target in size (19,993 and 19,959 pairs;
Table~\ref{tab:streams}). These are the families over which \method{} reweights its rehearsal. The target stream is split by protein family, so no target test
protein shares a family with target training: 15,516 pairs over 197 families for training,
2,064 over 90 for validation and 2,379 over 68 for test; the source-proxy training stream
nevertheless covers 50 of the 68 target test families.

\paragraph{Splits and protocol.}
Source retention is measured
on 1,909 held-out source records under a ligand-block split. External transfer uses the two
peptide--protein affinity regression sets of PepBenchmark~\citep{zhang2026pepbench},
PpI\_ba (1,256 records) and nc-PpI\_ba (277), neither of which is a macrocycle
benchmark. All methods start from Boltz-2 and train \rev{under a fixed step budget} at equal target
exposure, with rehearsal methods also drawing source records 1:1\rev{, which gives 7,760 steps for
the rehearsal methods and 3,880 for the target-only ones}. \rev{Every configuration is repeated over
three random seeds, and every number we report is a mean $\pm$ sd over those seeds; the released
model is seed-independent and is therefore a single value.} All reported results use one checkpoint-selection
protocol (protocol~IV): it selects each checkpoint by the median within-family
Spearman correlation on the target validation set and applies it unchanged to every
test set. We report this family-level statistic on the test sets
(Fam.\ $\rho$) with Spearman $\rho$, Pearson $r$, RMSE and AUC over all test records.
These metrics treat the 23\% of target test labels that are bounds ($>$ or $<$) as
exact values. Appendix Table~\ref{tab:censored} reports exact-label and
censoring-aware results for the seed-2027 checkpoints.

\paragraph{Methods and hyperparameters.}
Baselines follow
Table~\ref{tab:methods}. \rev{The rehearsal methods all draw the identical source stream at the same source:target ratio, so any difference between them is attributable to how that stream is weighted; the target-only baseline draws no source stream and is a reference point for what target-only adaptation costs on the source side, not a method run under the same conditions as the rehearsal baselines.} \method{}
uses $\lambda=1$, $\epsilon=0$ and $\rho=0.9$, with $\eta=0.4$ in Tables~\ref{tab:main} and~\ref{tab:ablation}, from the step-size sweep in
Table~\ref{tab:eta-main}, and $\eta=1.0$ elsewhere.
\rev{Two settings of \method{} are selected using validation data: the step size $\eta$, from the sweep in
Table~\ref{tab:eta-main}, and the source:target draw, from the sweep in Table~\ref{tab:source-ratio}. Both are
chosen on the target validation set by the same statistic that selects checkpoints, the median
within-family Spearman correlation, and $\eta=0.4$ stays selected over three random seeds. Fixed in
advance and never tuned are $\lambda=1$, $\epsilon=0$, $\rho=0.9$, the $G=248$ rehearsal families, equal
target exposure, the absolute, pairwise and binary loss weights, and the optimizer settings. The
studies of Figure~\ref{fig:sensitivity} and Table~\ref{tab:sensitivity-full} vary $\lambda$, $\epsilon$ and $\rho$ around
$\eta=1.0$ as a sensitivity analysis; they entered no selection and contributed nothing to
Table~\ref{tab:main}. No test data entered any choice.}
Appendix~\ref{app:exp-details} details the split, its family overlap and the implementation of every method we compare.

\begin{table}[!t]
\caption{\textbf{Ablation study.} Each \method{} row above the last changes one component of the full method in the last row. All entries are Spearman $\rho$. \rev{This table reports single runs using seed 2027. The last row is the seed-2027 run of the configuration in Table~\ref{tab:main}. These ablations did not inform model selection.} $q$ signal: family statistic driving the weight update; Sampler: source sampling scheme; Loss: rehearsed per-record term. Fam.\ $\rho$ and All are as in Table~\ref{tab:main}; bold marks the best per column. Abbreviations: rel., relative excess; abs., absolute loss; unif., fixed uniform weights; ---, no family weighting; Src.\ pw., the source's pairwise loss term.}
\label{tab:ablation}
\centering
\small
\setlength{\tabcolsep}{3.5pt}
\resizebox{\ifdim\width>\linewidth\linewidth\else\width\fi}{!}{%
\begin{tabular}{l cccc cc cc ccc}
\toprule
& & & & & \multicolumn{2}{c}{Source} & \multicolumn{2}{c}{Target} & \multicolumn{3}{c}{External} \\
\cmidrule(lr){6-7}\cmidrule(lr){8-9}\cmidrule(lr){10-12}
Method & $q$ signal & Sampler & Loss & Src.\ pw. & Fam.\ $\rho$ & $\rho$ & Fam.\ $\rho$ & $\rho$ & PpI\_ba & nc-PpI\_ba & All \\
\midrule
UR (no $q$ signal) & --- & assay & abs. & $\checkmark$ & 0.307 & 0.508 & 0.114 & 0.216 & 0.152 & 0.261 & 0.181 \\
Group DRO (absolute $q$ signal) & abs. & assay & abs. & $\checkmark$ & 0.350 & 0.543 & 0.094 & 0.286 & 0.276 & 0.328 & 0.278 \\
\midrule
\method{} (uniform $q$ signal) & unif. & assay & rel. & $\checkmark$ & 0.437 & 0.517 & 0.079 & 0.250 & 0.210 & 0.207 & 0.197 \\
\method{} (absolute $q$ signal) & abs. & assay & rel. & $\checkmark$ & 0.339 & 0.472 & \textbf{0.268} & \textbf{0.349} & 0.185 & 0.198 & 0.113 \\
\method{} (family-balanced sampler) & rel. & family & rel. & $\checkmark$ & 0.433 & 0.550 & 0.219 & 0.231 & 0.241 & \textbf{0.368} & 0.272 \\
\method{} (absolute loss) & rel. & assay & abs. & $\checkmark$ & 0.380 & 0.556 & 0.116 & 0.296 & 0.281 & 0.334 & 0.276 \\
\method{} (no source pairwise term) & rel. & assay & rel. & $\times$ & 0.390 & 0.568 & 0.174 & 0.309 & 0.276 & 0.346 & 0.276 \\
\midrule
\method{} (all components) & rel. & assay & rel. & $\checkmark$ & \textbf{0.485} & \textbf{0.611} & 0.255 & 0.312 & \textbf{0.316} & 0.323 & \textbf{0.317} \\
\bottomrule
\end{tabular}}
\end{table}

\paragraph{Main results.}
In Table~\ref{tab:main}, \method{} improves both source retention and target
adaptation relative to uniform replay. \rev{It raises source Fam.\ $\rho$ from 0.384 to 0.455 and $\rho$ from 0.567
to 0.603, raises target Fam.\ $\rho$ from 0.171 to 0.261 and $\rho$ from 0.265 to 0.310,
and lowers both RMSEs. It is first in all thirteen columns and improves on the
released model by the largest margin on the two axes that define the trade-off, by $+0.099$ on source
Fam.\ $\rho$ and $+0.211$ on target Fam.\ $\rho$, where the next largest margins among the baselines are
$+0.073$ and $+0.134$. Its target Fam.\ $\rho$ has the tightest across-seed spread in that column.
On exact target labels, \method{} leads in $\rho$, Fam.\ $\rho$, $r$ and AUC in the
seed-2027 comparison (Appendix Table~\ref{tab:censored}). Across three seeds,
its exact-label RMSE (1.416) is lower than UR's (1.448) and higher than that of
pretrained Boltz-2 (1.371) and FT (1.387). Affine recalibration fitted on the target
validation set reduces \method{}'s RMSE to 1.306 (Appendix Table~\ref{tab:rmse-decomp}).
Among the baselines, the parameter-space methods
$L^2$-SP and EWC fall below the pretrained model on the source (0.391 and 0.378), whereas UR and AGEM
retain more source correlation (0.567 and 0.566) but lose target correlation relative to it (0.265 and
0.237). On the external benchmarks \method{} reaches 0.288, 0.349 and 0.294, against 0.230, 0.320 and
0.246 for uniform replay, although FT keeps a higher AUC on the nc-PpI\_ba benchmark (Appendix
Table~\ref{tab:external}).}

\begin{table}[t]
\caption{\textbf{Hyperparameter study on source ratio.} \rev{Ratios are source:target draws, the convention used throughout.} Target draws stay at 7,758 \rev{per pass over the target set} while source draws shrink, so training shortens from 7,760 steps (1:1) to 3,880 (0:1); \rev{the \method{} (1:2, budget-matched) row instead keeps 7,760 steps, which raises target exposure rather than changing the mixture alone, and so separates the effect of the mixture from the effect of the training budget}. Metrics and bold as in Table~\ref{tab:main}. \rev{Single runs at $\eta=1.0$; these runs entered no selection, and only the mixture is varied here.}}
\label{tab:source-ratio}
\centering
\small
\setlength{\tabcolsep}{3pt}
\resizebox{\ifdim\width>\linewidth\linewidth\else\width\fi}{!}{%
\begin{tabular}{l ccccc @{\hspace{8pt}} ccccc @{\hspace{8pt}} ccc}
\toprule
& \multicolumn{5}{c}{Small-molecule source ($n=1909$)} & \multicolumn{5}{c}{Macrocycle target ($n=2379$)} & \multicolumn{3}{c}{External ($n=1533$), $\rho\uparrow$} \\
\cmidrule(lr){2-6}\cmidrule(lr){7-11}\cmidrule(lr){12-14}
Method & Fam.\ $\rho\uparrow$ & $\rho\uparrow$ & $r\uparrow$ & RMSE$\downarrow$ & AUC$\uparrow$ & Fam.\ $\rho\uparrow$ & $\rho\uparrow$ & $r\uparrow$ & RMSE$\downarrow$ & AUC$\uparrow$ & PpI\_ba & nc-PpI\_ba & All \\
\midrule
\rev{\method{} (1:1)} & \textbf{0.460} & \textbf{0.594} & \textbf{0.579} & \textbf{1.184} & \textbf{0.808} & 0.188 & 0.346 & 0.364 & 1.489 & 0.659 & \textbf{0.276} & 0.299 & 0.279 \\
\rev{\method{} (3:4)} & 0.456 & 0.525 & 0.503 & 1.234 & 0.776 & 0.177 & 0.349 & 0.367 & 1.510 & 0.667 & 0.251 & 0.312 & 0.252 \\
\rev{\method{} (1:2)} & 0.267 & 0.506 & 0.493 & 1.257 & 0.761 & 0.163 & \textbf{0.392} & \textbf{0.387} & \textbf{1.418} & \textbf{0.694} & 0.258 & 0.258 & 0.235 \\
\rev{\method{} (1:2, budget-matched)} & 0.325 & 0.532 & 0.526 & 1.208 & 0.776 & \textbf{0.225} & 0.303 & 0.329 & 1.483 & 0.645 & \textbf{0.276} & 0.274 & 0.239 \\
\rev{\method{} (1:4)} & 0.328 & 0.507 & 0.478 & 1.307 & 0.753 & 0.135 & 0.159 & 0.182 & 1.579 & 0.563 & 0.214 & \textbf{0.325} & 0.252 \\
\rev{FT (0:1)} & 0.249 & 0.467 & 0.440 & 1.357 & 0.723 & 0.144 & 0.237 & 0.233 & 1.591 & 0.613 & 0.273 & 0.313 & \textbf{0.300} \\
\bottomrule
\end{tabular}}
\end{table}

\input{figures/qweights}

\paragraph{Ablation study.}
Table~\ref{tab:ablation} changes one component of the main configuration at a time,
and answers three questions. \emph{Is the reference the right
comparator?} Making both the weight signal and the rehearsed loss absolute, as in group
DRO, lowers source and target Fam.\ $\rho$ to 0.350 and 0.094; an absolute loss alone
lowers the target value to 0.116. An absolute $q$ signal is the one change that raises
target Fam.\ $\rho$ (0.268), but at the cost of source Fam.\ $\rho$ (0.339) and combined
external $\rho$ (0.113 against 0.317), so the relative comparator trades target
accuracy for retention and transfer. \emph{Does adapting the weights matter?} Freezing
them at uniform lowers target Fam.\ $\rho$ to 0.079. \emph{Is the gain merely more
source data?} No: uniform replay and family-balanced sampling reach 0.114
and 0.219, and dropping the source pairwise term gives 0.174. Every change
also lowers source Fam.\ $\rho$, from 0.485 to 0.339--0.437. Figure~\ref{fig:qweights} shows how they behave: the family weights
depart from uniformity gradually and narrow to about 18 effective families, while an
absolute signal collapses onto one or two within 500 steps. The five most-weighted
families reach about 40\% of the weight, and the ten most-weighted, which degrade most
early in training, fall back to the level of the rest once rehearsed. As predicted by
Theorem~\ref{thm:relative-retention}, the weights do follow those families whose losses have grown the most.

\paragraph{Hyperparameter study.}
These studies change one setting at a time around $\eta=1.0$, $\lambda=1$, $\epsilon=0$ and
$\rho=0.9$. (i)~\emph{Source ratio.} Table~\ref{tab:source-ratio} shrinks source draws at fixed target exposure. \rev{Removing
rehearsal (0:1) lowers source Fam.\ $\rho$ from 0.460 to 0.249; 3:4 nearly keeps it
(0.456), while 1:2 and 1:4 fall to 0.267--0.328, and matching the budget at 1:2
recovers only part of the gap (0.325), so the source share, not only training
length, drives retention. That budget-matched row is also the only one that raises target exposure, and
it buys its target gain out of retention (source Fam.\ $\rho$ 0.325 against 0.460 at 1:1), whereas the
selected configuration of Table~\ref{tab:main} is higher on both axes.} (ii)~\emph{Step size.} Table~\ref{tab:eta-main} varies $\eta$\rev{, with the value used in Table~\ref{tab:main} chosen on
validation as described in Section~\ref{sec:exp}}. \rev{Every non-zero $\eta$ improves on uniform replay on
both axes over three seeds (source Fam.\ $\rho$ 0.394, 0.455 and 0.392 against 0.384; target 0.218, 0.261
and 0.197 against 0.171), whereas $\eta=0$, which freezes the family weights at uniform, gives up the
target-side gain (0.079 here). The effect of $\eta$ is therefore not monotone, but the degenerate setting
is the one that fails.} (iii)~\emph{Rehearsal weight, tolerance and EMA decay.}
Figure~\ref{fig:sensitivity} varies $\lambda$, $\epsilon$ and $\rho$. Source $\rho$ stays within 0.488--0.652, but source
Fam.\ $\rho$ spans 0.234--0.485, and the target statistics are fragile: target
$\rho$ collapses to 0.024 with weak rehearsal ($\lambda=0.1$) and falls to about
0.16 at $\epsilon=0.2$ or $\rho=0.99$, where target Fam.\ $\rho$ drops to 0.104 and
0.086. No positive tolerance $\epsilon$ improves source or target $\rho$ over
$\epsilon=0$, and settings that beat the defaults on single statistics, such as
$\lambda=10$ or $\rho=0.7$, are isolated single runs not chosen by validation, and so we keep the
defaults used in Tables~\ref{tab:main} and~\ref{tab:ablation}; Appendix Table~\ref{tab:sensitivity-full} lists every run.

\begin{table}[t]
\caption{\textbf{Hyperparameter study on step size.} Each row changes only the step size $\eta$ of the family-weight update, and $\eta=0$ freezes the weights at uniform. Metrics and bold are as in Table~\ref{tab:main}. \rev{All results in this table are from seed 2027. The $\eta=0.4$ row corresponds to the configuration reported across three seeds in Table~\ref{tab:main}. The value used in Table~\ref{tab:main} was chosen on the target validation set, and three-seed values for $\eta \in \{0.1, 0.4, 1.0\}$ are listed in Appendix Table~\ref{tab:main-perseed}.}}
\label{tab:eta-main}
\centering
\small
\setlength{\tabcolsep}{3pt}
\resizebox{\ifdim\width>\linewidth\linewidth\else\width\fi}{!}{%
\begin{tabular}{l ccccc @{\hspace{8pt}} ccccc @{\hspace{8pt}} ccc}
\toprule
& \multicolumn{5}{c}{Small-molecule source ($n=1909$)} & \multicolumn{5}{c}{Macrocycle target ($n=2379$)} & \multicolumn{3}{c}{External ($n=1533$), $\rho\uparrow$} \\
\cmidrule(lr){2-6}\cmidrule(lr){7-11}\cmidrule(lr){12-14}
Method & Fam.\ $\rho\uparrow$ & $\rho\uparrow$ & $r\uparrow$ & RMSE$\downarrow$ & AUC$\uparrow$ & Fam.\ $\rho\uparrow$ & $\rho\uparrow$ & $r\uparrow$ & RMSE$\downarrow$ & AUC$\uparrow$ & PpI\_ba & nc-PpI\_ba & All \\
\midrule
\method{} ($\eta=0$) & 0.437 & 0.517 & 0.510 & 1.239 & 0.774 & 0.079 & 0.250 & 0.268 & 1.558 & 0.617 & 0.210 & 0.207 & 0.197 \\
\method{} ($\eta=0.1$) & 0.464 & 0.600 & 0.573 & 1.167 & 0.810 & 0.249 & 0.247 & 0.259 & 1.555 & 0.625 & 0.275 & \textbf{0.343} & 0.299 \\
\method{} ($\eta=0.2$) & 0.359 & 0.567 & 0.555 & 1.204 & 0.794 & 0.094 & 0.061 & 0.105 & 1.693 & 0.512 & 0.215 & 0.306 & 0.253 \\
\method{} ($\eta=0.4$) & \textbf{0.485} & \textbf{0.611} & \textbf{0.593} & \textbf{1.144} & \textbf{0.814} & \textbf{0.255} & 0.312 & 0.324 & 1.497 & 0.640 & \textbf{0.316} & 0.323 & \textbf{0.317} \\
\method{} ($\eta=0.6$) & 0.295 & 0.562 & 0.538 & 1.211 & 0.786 & 0.182 & 0.341 & 0.345 & 1.510 & \textbf{0.665} & 0.302 & 0.314 & 0.298 \\
\method{} ($\eta=0.8$) & 0.400 & 0.514 & 0.488 & 1.270 & 0.765 & 0.105 & 0.218 & 0.216 & 1.740 & 0.603 & 0.187 & 0.303 & 0.205 \\
\method{} ($\eta=1.0$) & 0.460 & 0.594 & 0.579 & 1.184 & 0.808 & 0.188 & \textbf{0.346} & \textbf{0.364} & \textbf{1.489} & 0.659 & 0.276 & 0.299 & 0.279 \\
\bottomrule
\end{tabular}}
\end{table}

\input{figures/sensitivity}

\paragraph{Further analysis.}
Appendix~\ref{app:additional-results} reports the complete metrics behind every
main-text table (Tables~\ref{tab:external}--\ref{tab:sensitivity-full}), including a
re-evaluation of the target test set with censored labels handled explicitly
(Table~\ref{tab:censored}). \rev{Appendix~\ref{app:rebuttal} reports additional analyses of
held-out per-family degradation, including its upper tail and the fraction of families that
deteriorate (Table~\ref{tab:tail}, Figure~\ref{fig:tail}); the macrocycle test set split by how much of
it the source stream has seen (Table~\ref{tab:tiers}); the Pareto frontiers and hypervolume over every
configuration we swept (Figure~\ref{fig:pareto}, Tables~\ref{tab:hv} and~\ref{tab:sweep}); a within-assay
ranking evaluation with binding and functional endpoints separated (Table~\ref{tab:assay}); a
decomposition of the residual RMSE gap (Table~\ref{tab:rmse-decomp}); four perturbations of the retention
proxy, rerun for uniform replay as well (Table~\ref{tab:proxy}); and the provenance of every
hyperparameter (Table~\ref{tab:provenance}).} The remaining appendices cover statements on ethics,
reproducibility and limitations (Appendix~\ref{app:statements}), related work
(Appendix~\ref{app:related}), the proofs and the conditional proxy-retention bound
(Appendix~\ref{app:theory}), the construction of both data streams and the external
sets, with the compute and storage each stage cost (Appendix~\ref{app:data-construction}),
and the split, protocol and implementation used throughout (Appendix~\ref{app:exp-details}),
with the method-specific terms and hyperparameters of every method listed in Table~\ref{tab:impl}, together with the optimizer settings used for each.

\section{Conclusion}
\label{sec:conclusion}
We studied adapting a molecular foundation model to macrocyclic peptide affinity when
its original training corpus is unavailable and only an imperfect source proxy
remains. Controlling the absolute worst-family risk cannot certify retention, whereas
degradation relative to the pretrained model characterizes worst-case retention over
unknown family proportions; Robust Proxy Rehearsal turns this into a training signal.
With Boltz-2, \method{} improved macrocycle and small-molecule prediction together and
transferred to external peptide benchmarks \rev{over three random seeds}, and its adaptive weights
concentrated rehearsal on the families that degraded, which then recovered. \rev{The size of the gain
depends on the step size, and the degenerate setting that freezes the family weights gives up the
target-side improvement. The scope of these conclusions is bounded: retention is
measured on a rebuilt proxy, not the original corpus, the theory does not
certify that \method{} attains the constraint, and one model is
adapted to one modality.} Establishing when \method{} reliably
helps, and for which foundation models, target modalities and proxy corpora, is the main goal of the future work we plan.

\subsection*{AI use statement}
Large language models were used as general-purpose assistants for this work, in three
roles. They helped review and refactor experiment-management code, such as the job
submission, evaluation and result-aggregation scripts around the training runs. They
were used for editorial assistance on the manuscript: rewriting for concision,
checking that reported numbers in the text match the tables generated from the result
files, and copy-editing. They were also used as a search aid when locating related
work, whose claims we then verified against the primary sources. All research
contributions were made by the authors: the problem formulation, the retention
analysis and its proofs, the design of \method{}, the data-construction rules, the
experimental protocol, and the interpretation of results. Every number reported in
this paper is produced by the evaluation pipeline from stored model predictions, and
every citation was checked against the cited paper. The authors take full
responsibility for the contents of this paper, including any text that was drafted
with model assistance.

\subsubsection*{Acknowledgments}
We would like to acknowledge support from NSF Award No.~2229881, AI Institute for
Societal Decision Making (AI-SDM), the National Institutes of Health (NIH) under
Contract R01HL159805, and grants from Schmidt Sciences and MBZUAI-WIS Joint Program.

\FloatBarrier
\bibliography{references_refined}
\bibliographystyle{iclr2027_conference}

\clearpage
\appendix

\begin{center}
{\large\bfseries Appendix for ``Adapting Molecular Foundation Models for Macrocyclic Peptide Affinity Prediction via Robust Proxy Rehearsal''\par}
\end{center}

\section*{Appendix Contents}
\DoAppendixToC

\input{appendix_statements}

\input{related_work}

\input{theoretical_proofs}

\input{appendix_data_construction}

\input{appendix_exp_details}

\input{appendix_results}

\end{document}

%% file: math_commands.tex
\usepackage{amsmath,amsfonts,bm}

\def\eqref#1{equation~\ref{#1}}

\def\1{\bm{1}}

\DeclareMathAlphabet{\mathsfit}{\encodingdefault}{\sfdefault}{m}{sl}
\SetMathAlphabet{\mathsfit}{bold}{\encodingdefault}{\sfdefault}{bx}{n}

\DeclareMathOperator*{\argmax}{arg\,max}

%% file: figures/intro_overview.tex
\begin{figure}[t]
\centering
\definecolor{rprblue}{HTML}{276B9A}
\definecolor{rprorange}{HTML}{B87524}
\definecolor{rprred}{HTML}{B44449}
\definecolor{rprgreen}{HTML}{3F7F4F}
\definecolor{famA}{HTML}{3E8E7E}
\definecolor{famB}{HTML}{7D5BA6}
\definecolor{famC}{HTML}{9C8A3C}
\definecolor{rprmodel}{HTML}{2E8C97}
\newcommand{\biocard}[4]{\parbox[c]{#1}{\centering #2}\hspace{3pt}\parbox[c]{#3}{\centering #4}}
\resizebox{\linewidth}{!}{%
\begin{tikzpicture}[x=1cm,y=1cm,
 every node/.style={font=\footnotesize,align=center,inner sep=3pt},
 box/.style={draw=black!20,rounded corners=3pt,fill=white,line width=.5pt},
 flow/.style={-{Latex[length=1.6mm]},draw=black!55,line width=.7pt},
 lbl/.style={font=\scriptsize,inner sep=1pt}]
\path[use as bounding box] (0,0) rectangle (15.6,5.5);
\draw[rounded corners=4pt,fill=black!2,draw=black!12] (0,0) rectangle (7.7,5.5);
\draw[rounded corners=4pt,fill=black!2,draw=black!12] (7.85,0) rectangle (15.6,5.5);

\node[font=\small\bfseries,anchor=west] at (.12,5.2) {(a) Adaptation with the source proxy};
\node[box,draw=black!35,dash pattern=on 2pt off 1.5pt,fill=black!4,inner sep=3pt] (orig) at (1.72,4.2)
  {\biocard{1.5cm}{\includegraphics[height=.42cm]{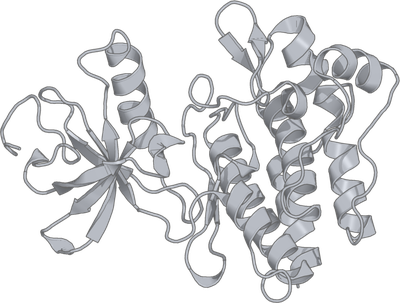}\includegraphics[height=.5cm]{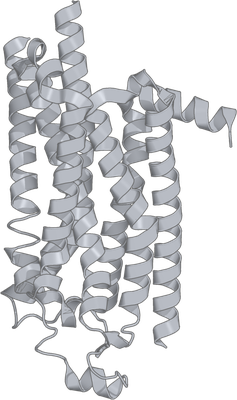}\includegraphics[height=.34cm]{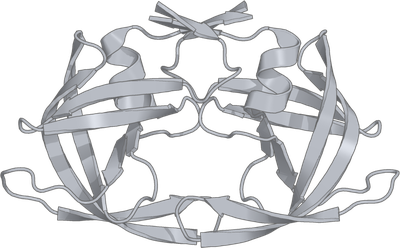}}
            {1.45cm}{\textcolor{black!55}{Original corpus}\\[1pt]{\scriptsize\textcolor{black!50}{not released}}}};
\node[box,draw=rprorange!50,fill=rprorange!8,inner sep=3pt] (proxy) at (5.88,4.2)
  {\biocard{1.2cm}{\includegraphics[height=.95cm]{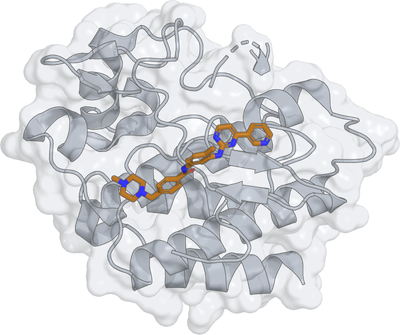}}
            {1.85cm}{\textcolor{rprorange}{Source proxy}\\[1pt]{\scriptsize small molecules}}};
\draw[flow,dashed,draw=black!40] (orig) -- node[lbl,above=1pt] {$\approx$} (proxy);
\node[box,draw=rprblue!50,fill=rprblue!8,inner sep=3pt] (target) at (1.5,2.5)
  {\biocard{1.2cm}{\includegraphics[height=.85cm]{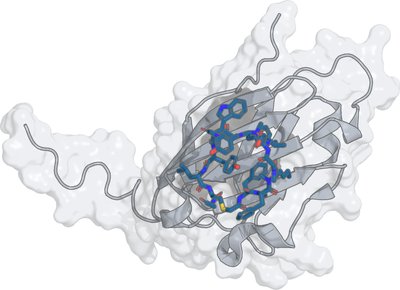}}
            {1.45cm}{\textcolor{rprblue}{Target data}\\[1pt]{\scriptsize macrocyclic peptides}}};
\node at (4.5,3.12) {\includegraphics[height=.42cm]{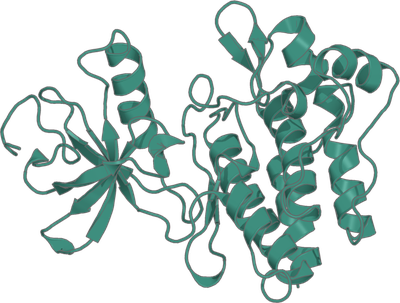}};
\node at (5.45,3.12) {\includegraphics[height=.52cm]{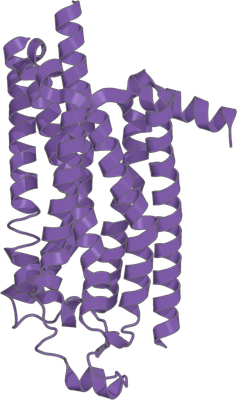}};
\node at (6.4,3.12)  {\includegraphics[height=.36cm]{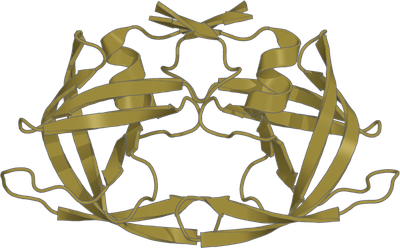}};
\node[lbl,text=famA] at (4.5,2.76) {kinase};
\node[lbl,text=famB] at (5.45,2.76) {GPCR};
\node[lbl,text=famC] at (6.4,2.76) {protease};
\node[lbl,anchor=east] at (3.98,2.45) {original};
\node[lbl,anchor=east] at (3.98,2.13) {proxy};
\fill[famA!75] (4.02,2.36) rectangle (4.95,2.54);
\fill[famB!75] (4.95,2.36) rectangle (5.9,2.54);
\fill[famC!75] (5.9,2.36) rectangle (6.95,2.54);
\fill[famA!75] (4.02,2.04) rectangle (5.75,2.22);
\fill[famB!75] (5.75,2.04) rectangle (6.15,2.22);
\fill[famC!75] (6.15,2.04) rectangle (6.95,2.22);
\node[lbl,text=rprred] at (5.48,1.82) {protein-family mix differs};
\node[box,draw=rprmodel!50,fill=rprmodel!8,inner sep=3pt] (model) at (3.85,.98)
  {\biocard{1.5cm}{\rule{0pt}{.62cm}}
            {5.25cm}{Fine-tune the Boltz-2 affinity module\\{\scriptsize pretrained on small molecules with $\leq$50 heavy atoms}}};
\node at ($(model.west)+(.86,.1)$) {\includegraphics[height=.62cm]{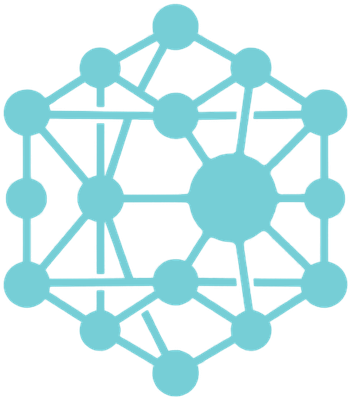}};
\node[font=\tiny,text=rprmodel!80!black] at ($(model.west)+(.86,-.3)$) {foundation model};
\draw[flow,draw=rprblue] (target.south) -- (target.south |- model.north);
\draw[flow,draw=rprorange] (7.3,0 |- proxy.south) -- (7.3,0 |- model.north);
\node[font=\footnotesize\bfseries] at (3.85,.28) {\textcolor{rprblue}{Target adaptation}\;+\;\textcolor{rprorange}{Source retention}};

\node[font=\small\bfseries,anchor=west] at (7.97,5.2) {(b) High loss $\neq$ forgetting};
\fill[black!30] (8.25,4.74) rectangle (8.41,4.86); \node[lbl,anchor=west] at (8.43,4.8) {pretrained $\theta_0$};
\fill[rprorange!70] (9.85,4.74) rectangle (10.01,4.86); \node[lbl,anchor=west] at (10.03,4.8) {adapted $\theta$};
\draw[black!50] (8.3,1.5) -- (11.95,1.5);
\node[lbl,rotate=90] at (8.12,2.85) {source family loss};
\fill[black!30]      (8.5,1.5) rectangle (8.9,4.1);
\fill[rprorange!70]  (8.92,1.5) rectangle (9.32,3.45);
\node[lbl,text=rprgreen] at (8.91,4.3) {improved};
\fill[black!30]      (9.75,1.5) rectangle (10.15,1.85);
\fill[rprorange!70]  (10.17,1.5) rectangle (10.57,2.7);
\draw[rprred,line width=.8pt,-{Latex[length=1.3mm]}] (9.62,1.85) -- (9.62,2.7);
\node[lbl,text=rprred,anchor=south] at (9.62,2.72) {$\Delta_B$};
\node[lbl,text=rprred] at (10.42,2.92) {degraded};
\fill[black!30]      (11.1,1.5) rectangle (11.5,2.95);
\fill[rprorange!70]  (11.52,1.5) rectangle (11.92,3.0);
\node at (8.91,1.02) {\includegraphics[height=.62cm]{figures/bio/trim/family_kinase_1IEP.png}};
\node at (10.16,1.0) {\includegraphics[height=.72cm]{figures/bio/trim/family_gpcr_4EIY.png}};
\node at (11.51,1.02) {\includegraphics[height=.5cm]{figures/bio/trim/family_protease_1HVR.png}};
\node[lbl,text=famA] at (8.91,.4) {fam.\ A};
\node[lbl,text=famB] at (10.16,.4) {fam.\ B};
\node[lbl,text=famC] at (11.51,.4) {fam.\ C};
\node[box,draw=rprred!50,fill=rprred!8,text width=3.25cm,anchor=west] (absbox) at (12.12,3.75)
  {\textbf{Absolute worst group}\\{\scriptsize DRO, $\max_g R_g$: picks \textbf{A}}\\{\scriptsize\textcolor{rprred}{$\times$ A has already improved}}};
\node[box,draw=rprgreen!50,fill=rprgreen!8,text width=3.25cm,anchor=west] (relbox) at (12.12,2.2)
  {\textbf{Largest degradation}\\{\scriptsize \method{}, $\max_g \Delta_g$: picks \textbf{B}}\\{\scriptsize\textcolor{rprgreen}{$\checkmark$ B is being forgotten}}};
\node[lbl,text=black!60] at (13.72,1.0) {$\max_g\Delta_g$ certifies retention};
\node[lbl,text=black!60] at (13.72,.7) {(Theorem~\ref{thm:relative-retention})};
\end{tikzpicture}}
\caption{\textbf{Adapting affinity prediction while retaining source-domain capability.}
(a) Boltz-2's curated affinity corpus is not publicly released, so adaptation to macrocyclic peptides (e.g., a PD-L1 inhibitor, PDB 5O45) rehearses a reconstructed small-molecule proxy (e.g., Abl kinase with imatinib, PDB 1IEP) whose protein-family mix can differ from the original source.
(b) Illustrative example: the family with the highest absolute loss (A) has improved, whereas a low-loss family (B) has degraded. An absolute worst-group objective targets A; the largest degradation relative to the pretrained model flags B, and Theorem~\ref{thm:relative-retention} shows that this quantity controls retention under unknown family proportions. Figure~\ref{fig:method} describes the \method{} procedure. Family icons: kinase (1IEP), GPCR (4EIY), protease (1HVR).}
\label{fig:intro_overview}
\end{figure}

%% file: theoretical_analysis.tex
\section{Problem Formulation and Retention Analysis}
\label{sec:theory}

Adaptation should improve macrocycle prediction without losing what the
pretrained model already does well on small molecules. Because the original corpus
cannot be used (Section~\ref{sec:intro}), the only source evidence is a proxy whose
family composition and coverage relative to that corpus are uncertain
(Figure~\ref{fig:intro_overview}a). We formalize this setting as target-risk
minimization under a constraint on source degradation relative to the pretrained
model, with protein families as units, and ask whether reducing the
loss of the hardest source family suffices and which quantity characterizes
retention when family proportions are unknown. Theorem~\ref{thm:relative-retention}
answers both: reducing the largest absolute group risk is not sufficient, whereas
the largest degradation relative to the pretrained model exactly characterizes
worst-case retention. This result motivates the training signal of \method{}
(Section~\ref{sec:method}); Proposition~\ref{prop:proxy-retention} in
Appendix~\ref{app:proxy-bound} specifies what else is needed to carry proxy retention to the unavailable original source.

\paragraph{Problem formulation.}
Let $P_S$ and $P_T$ denote the source small-molecule and target macrocycle
distributions.  An observation $Z$ contains a protein--ligand input and its
affinity supervision, including measurement qualifiers when relevant.
For predictor $f_\theta$ and a fixed loss $\ell_\theta(Z)$, define
\begin{equation}
\label{eq:population-retention}
R_P(\theta)=\mathbb{E}_{Z\sim P}[\ell_\theta(Z)],
\qquad
\Delta_P(\theta)=R_P(\theta)-R_P(\theta_0).
\end{equation}
The reference $\theta_0$ is the fixed pretrained model, following the
reference-relative view of retention in \citet{li2025retentioncentric}.
Negative $\Delta_P$ denotes improvement, and positive $\Delta_P$ denotes
degradation.  For a prescribed tolerance $\epsilon\geq0$, the population goal is
\begin{equation}
\label{eq:retention-constrained-goal}
\min_{\theta\in\Theta}R_{P_T}(\theta)
\quad\text{subject to}\quad
\Delta_{P_S}(\theta)\leq\epsilon.
\end{equation}
Strict target improvement additionally requires $\Delta_{P_T}(\theta)<0$.
The reference is feasible when $\theta_0\in\Theta$, but the existence of a
strictly improving feasible model is not automatic.  A loss-risk guarantee
does not by itself guarantee improvement in every reported metric, such as Spearman correlation or AUC.

We use protein families to denote groups of related proteins. Each
protein--ligand observation is assigned to the group containing its protein.
These groups are fixed before training and serve as the units for assessing
source retention; Appendix~\ref{app:exp-details} specifies their construction.
Let $g=1,\ldots,G$ index the groups covered by the proxy, with true source
conditional laws $P_g$ and proxy conditional laws $Q_g$. Write
$R_g=R_{P_g}$ and $\Delta_g=\Delta_{P_g}$.  The empirical proxy contains
samples from $Q_g$, not access to $P_g$, and the family proportions in the
source need not equal their proxy proportions.  We first consider full proxy coverage,
whereas Appendix~\ref{app:proxy-bound} allows an unobserved component of the original source.

\paragraph{Is improving the hardest family enough?}
Because the source family proportions are unknown, a natural robust strategy is
to control the worst family.  Group DRO~\citep{sagawa2020distributionally} does so by minimizing the largest
\emph{absolute} group risk.  Applied to rehearsal, it yields
\begin{equation}
\label{eq:absolute-gdro-rpr}
\min_\theta\max_g\widehat R_{Q_g}(\theta),
\qquad
\min_\theta\left\{\widehat R_T(\theta)
+\lambda\max_g\widehat R_{Q_g}(\theta)\right\},
\end{equation}
where hats denote empirical risks and $\lambda\geq0$.  Both objectives rank
families by how hard they are, not by how much they have changed.  Consider two
families whose source losses move from $0.8$ to $0.6$ (family A) and from $0.1$
to $0.3$ (family B). The absolute
worst-group objective focuses on A, which remains the hardest family although it
improved, and overlooks B, which has lost previously strong performance.  If B
accounts for $90\%$ of the source distribution, the largest absolute loss falls
from $0.8$ to $0.6$ while the average source loss rises from $0.17$ to $0.33$.
This example separates a family being \emph{difficult now} from becoming
\emph{worse than before} and motivates the first part of the result stated below.

\paragraph{Retention under unknown family proportions.}
Let $\Pi_G=\{p\in\mathbb{R}_+^G:\sum_g p_g=1\}$ and
$P_p=\sum_g p_gP_g$.  Here the group conditional distributions are fixed;
only their proportions vary.

\begin{theoryblock}
\begin{theorem}[Absolute group risk and reference-relative retention]
\label{thm:relative-retention}
The following statements hold.

\noindent\textup{(i)} There exist two group distributions $P_1,P_2$, a bounded
squared loss, reference and candidate predictors $f_{\theta_0},f_\theta$, and a
mixture $P_S=p_1P_1+p_2P_2$ such that
\begin{equation}
\label{eq:absolute-counterclaim}
\max_{g\in\{1,2\}}R_g(\theta)
<\max_{g\in\{1,2\}}R_g(\theta_0),
\qquad
\Delta_{P_S}(\theta)>0.
\end{equation}
Thus, reducing the maximum absolute group risk does not generally guarantee
source retention.

\noindent\textup{(ii)} For any reference and candidate predictors with finite
group risks,
\begin{equation}
\label{eq:relative-mixture-identity}
\sup_{p\in\Pi_G}\Delta_{P_p}(\theta)
=\max_{1\leq g\leq G}\Delta_g(\theta).
\end{equation}
Consequently, $\Delta_{P_p}(\theta)\leq\epsilon$ for every $p\in\Pi_G$
if and only if $\Delta_g(\theta)\leq\epsilon$ for every group $g$.
\end{theorem}
\end{theoryblock}

The example above makes both parts concrete. Families A and B change by
$\Delta_A=-0.2$ and $\Delta_B=+0.2$. Part~(i) is the example itself: the largest
absolute risk falls from $0.8$ to $0.6$, yet the source degrades whenever B is common.
Part~(ii) quantifies how badly. At the stated proportions the source degradation is
$0.1\Delta_A+0.9\Delta_B=0.16$, and over all possible proportions it is largest, at
$0.2=\max_g\Delta_g$, when the source consists of B alone. Tracking $\max_g\Delta_g$
therefore flags B whatever the unknown proportions, whereas tracking $\max_gR_g$
flags A, already improved. Part~(i) does not claim that absolute-risk optimization always causes
forgetting, only that it cannot certify retention.

\input{figures/method_overview}
\paragraph{Why subtract the reference risk?}
Subtracting the pretrained risk protects established capability while leaving
every family free to improve.  The identity is exact when proportions range over
the full simplex.  If reliable knowledge restricts them to a smaller set
$\mathcal{W}\subseteq\Pi_G$, the supremum over $\mathcal{W}$ is less
conservative, since gains in some families can then offset losses in others.
Unlike minimax regret~\citep{agarwal2022minimax}, which compares each group with
its own optimal predictor, the reference in our setting is the pretrained model whose small-molecule capabilities are to be retained.

\paragraph{Scope of the theorem.}
Theorem~\ref{thm:relative-retention} characterizes which predictors retain
source performance, not how to find them.  Controlling a fixed average does not in general guarantee this, although uniform replay may still satisfy every family constraint.  It therefore motivates focusing rehearsal on the high-degradation families
without prescribing a reweighting scheme or step size~$\eta$.
The theorem also concerns the true source-family
conditionals, whereas training samples the proxy laws $Q_g$ and
the proxy may not cover the entire source. Proposition~\ref{prop:proxy-retention}
in Appendix~\ref{app:proxy-bound} shows that transferring proxy retention to the
source additionally incurs finite-sample uncertainty, within-family
distribution mismatch, and uncovered source mass. The latter two are unobservable without the original corpus, so the proposition
delineates the proxy objective rather than certifying retention in our experiments.

%% file: figures/method_overview.tex
\begin{figure}[t]
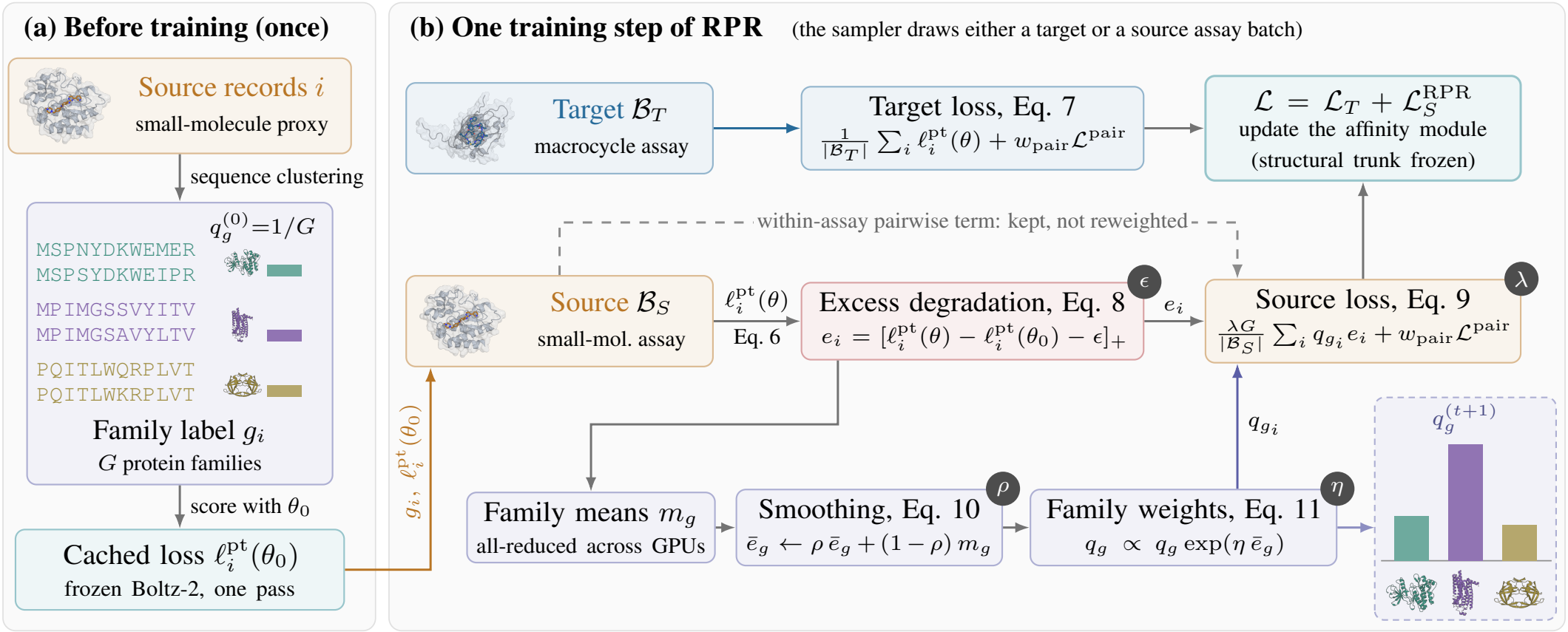

\centering
\definecolor{rprblue}{HTML}{276B9A}
\definecolor{rprorange}{HTML}{B87524}
\definecolor{rprred}{HTML}{B44449}
\definecolor{rprgreen}{HTML}{3F7F4F}
\definecolor{famA}{HTML}{3E8E7E}
\definecolor{famB}{HTML}{7D5BA6}
\definecolor{famC}{HTML}{9C8A3C}
\definecolor{rprmodel}{HTML}{2E8C97}
\definecolor{rprfamily}{HTML}{5B5EA6}
\providecommand{\biocard}[4]{\parbox[c]{#1}{\centering #2}\hspace{3pt}\parbox[c]{#3}{\centering #4}}
\newcommand{\seqrow}[2]{{\ttfamily\scriptsize\textcolor{#1}{#2}}}
\resizebox{\linewidth}{!}{%
\begin{tikzpicture}[x=1cm,y=1cm,
 every node/.style={font=\footnotesize,align=center,inner sep=3pt},
 box/.style={draw=black!20,rounded corners=3pt,fill=white,line width=.5pt},
 flow/.style={-{Latex[length=1.6mm]},draw=black!55,line width=.7pt},
 lbl/.style={font=\scriptsize,inner sep=1pt},
 hp/.style={circle,fill=black!70,text=white,font=\scriptsize,inner sep=.6pt,minimum size=3.8mm}]
\path[use as bounding box] (0,0) rectangle (17.4,7.0);
\draw[rounded corners=4pt,fill=black!2,draw=black!12] (0,0) rectangle (4.15,7.0);
\draw[rounded corners=4pt,fill=black!2,draw=black!12] (4.3,0) rectangle (17.4,7.0);

\node[font=\small\bfseries,anchor=west] at (.12,6.7) {(a) Before training (once)};
\node[box,draw=rprorange!50,fill=rprorange!8,inner sep=3pt] (rec) at (1.97,5.85)
  {\biocard{1.05cm}{\includegraphics[height=.85cm]{figures/bio/trim/source_complex_1IEP.png}}
            {2.45cm}{\textcolor{rprorange}{Source records $i$}\\[1pt]{\scriptsize small-molecule proxy}}};
\node[box,draw=rprfamily!50,fill=rprfamily!8,inner sep=3pt] (fam) at (1.97,3.2)
  {\begin{tabular}{@{}l@{}}
    \seqrow{famA}{MSPNYDKWEMER}\\[-2pt]
    \seqrow{famA}{MSPSYDKWEIPR}\\[1pt]
    \seqrow{famB}{MPIMGSSVYITV}\\[-2pt]
    \seqrow{famB}{MPIMGSAVYLTV}\\[1pt]
    \seqrow{famC}{PQITLWQRPLVT}\\[-2pt]
    \seqrow{famC}{PQITLWKRPLVT}
   \end{tabular}\hspace{2pt}%
   \raisebox{4pt}{\parbox[c]{1.35cm}{\centering{\scriptsize $q_g^{(0)}{=}1/G$}\\[1pt]%
   \begin{tabular}{@{}c@{\hspace{2pt}}l@{}}\includegraphics[height=.3cm]{figures/bio/trim/family_kinase_1IEP.png} & \textcolor{famA!75}{\rule{.38cm}{.13cm}}\\[7pt]%
   \includegraphics[height=.38cm]{figures/bio/trim/family_gpcr_4EIY.png} & \textcolor{famB!85}{\rule{.38cm}{.13cm}}\\[7pt]%
   \includegraphics[height=.26cm]{figures/bio/trim/family_protease_1HVR.png} & \textcolor{famC!75}{\rule{.38cm}{.13cm}}\end{tabular}}}\\[2pt]
   Family label $g_i$\\{\scriptsize $G$ protein families}};
\node[box,draw=rprmodel!50,fill=rprmodel!8,inner sep=3pt,text width=3.45cm] (cache) at (1.97,.68)
  {Cached loss $\ell^{\mathrm{pt}}_i(\theta_0)$\\{\scriptsize frozen Boltz-2, one pass}};
\draw[flow] (1.97,0 |- rec.south) -- node[lbl,right=2pt] {sequence clustering} (1.97,0 |- fam.north);
\draw[flow] (1.97,0 |- fam.south) -- node[lbl,right=2pt] {score with $\theta_0$} (1.97,0 |- cache.north);

\begin{scope}[xshift=.2cm]
\node[font=\small\bfseries,anchor=west] at (4.22,6.7) {(b) One training step of \method{}\quad{\normalfont\scriptsize(the sampler draws either a target or a source assay batch)}};
\node[box,draw=rprblue!50,fill=rprblue!8,inner sep=3pt] (bT) at (6.0,5.6)
  {\biocard{1.05cm}{\includegraphics[height=.8cm]{figures/bio/trim/target_complex_5O45.png}}
            {2.05cm}{\textcolor{rprblue}{Target} $\mathcal{B}_T$\\[1pt]{\scriptsize macrocycle assay}}};
\node[box,draw=rprblue!50,fill=rprblue!8,text width=3.6cm] (LT) at (10.6,5.6)
  {Target loss, Eq.~\ref{eq:rpr-target-loss}\\{\scriptsize $\frac{1}{|\mathcal{B}_T|}\sum_i\ell^{\mathrm{pt}}_i(\theta)+w_{\mathrm{pair}}\mathcal{L}^{\mathrm{pair}}$}};
\node[box,draw=rprmodel!50,fill=rprmodel!8,line width=.7pt,text width=3.3cm] (obj) at (14.95,5.6)
  {$\mathcal{L}=\mathcal{L}_T+\mathcal{L}_S^{\mathrm{RPR}}$\\{\scriptsize update the affinity module\\(structural trunk frozen)}};
\draw[flow,draw=rprblue] (bT.east) -- (LT.west);
\draw[flow] (LT.east) -- (obj.west);
\node[box,draw=rprorange!50,fill=rprorange!8,inner sep=3pt] (bS) at (6.0,3.45)
  {\biocard{1.05cm}{\includegraphics[height=.8cm]{figures/bio/trim/source_complex_1IEP.png}}
            {2.05cm}{\textcolor{rprorange}{Source} $\mathcal{B}_S$\\[1pt]{\scriptsize small-mol.\ assay}}};
\node[box,draw=rprred!50,fill=rprred!8,text width=3.6cm] (ex) at (10.6,3.45)
  {Excess degradation, Eq.~\ref{eq:rpr-excess}\\{\scriptsize $e_i=[\ell^{\mathrm{pt}}_i(\theta)-\ell^{\mathrm{pt}}_i(\theta_0)-\epsilon]_+$}};
\node[box,draw=rprorange!50,fill=rprorange!8,text width=3.3cm] (LS) at (14.95,3.45)
  {Source loss, Eq.~\ref{eq:rpr-source-loss}\\{\scriptsize $\frac{\lambda G}{|\mathcal{B}_S|}\sum_i q_{g_i}e_i+w_{\mathrm{pair}}\mathcal{L}^{\mathrm{pair}}$}};
\draw[flow,draw=rprorange] (cache.east) -| ($(bS.south west)+(.28,0)$);
\node[lbl,text=rprorange,fill=black!2,rotate=90,anchor=south] at ($(bS.south west)+(.24,-1.05)$) {$g_i,\ \ell^{\mathrm{pt}}_i(\theta_0)$};
\draw[flow] (bS.east) -- node[lbl,above=1pt] {$\ell^{\mathrm{pt}}_i(\theta)$} node[lbl,below=1pt] {Eq.~\ref{eq:rpr-pointwise-loss}} (ex.west);
\draw[flow] (ex.east) -- node[lbl,above=1pt] {$e_i$} (LS.west);
\draw[flow] (LS.north) -- (obj.south);
\draw[flow,dashed,draw=black!45] (bS.north) |- (13.55,4.55) -- (13.55,0 |- LS.north);
\node[lbl,text=black!60,fill=black!2] at (10.6,4.55) {within-assay pairwise term: kept, not reweighted};
\node[box,draw=rprfamily!50,fill=rprfamily!8,text width=2.55cm] (mg) at (6.35,1.15)
  {Family means $m_g$\\{\scriptsize all-reduced across GPUs}};
\node[box,draw=rprfamily!50,fill=rprfamily!8,text width=2.75cm] (ema) at (9.45,1.15)
  {Smoothing, Eq.~\ref{eq:rpr-ema}\\{\scriptsize $\bar e_g\leftarrow\rho\,\bar e_g+(1-\rho)\,m_g$}};
\node[box,draw=rprfamily!50,fill=rprfamily!8,text width=3.2cm] (q) at (12.95,1.15)
  {Family weights, Eq.~\ref{eq:rpr-q-update}\\{\scriptsize $q_g\propto q_g\exp(\eta\,\bar e_g)$}};
\draw[flow] (9.1,0 |- ex.south) -- (9.1,2.3) -- (6.35,2.3) -- (mg.north);
\draw[flow] (mg.east) -- (ema.west);
\draw[flow] (ema.east) -- (q.west);
\draw[flow,draw=rprfamily] (13.55,0 |- q.north) -- node[lbl,right=2pt] {$q_{g_i}$} (13.55,0 |- LS.south);
\node[hp] at (ex.north east) {$\epsilon$};
\node[hp] at (LS.north east) {$\lambda$};
\node[hp] at (ema.north east) {$\rho$};
\node[hp] at (q.north east) {$\eta$};
\draw[rounded corners=3pt,draw=rprfamily!50,fill=rprfamily!8,dash pattern=on 2pt off 1.5pt,line width=.5pt] (15.08,.12) rectangle (17.1,2.6);
\draw[black!45] (15.15,.78) -- (17.05,.78);
\fill[famA!75] (15.3,.78) rectangle ++(.38,.5);
\fill[famB!85] (15.9,.78) rectangle ++(.38,1.3);
\fill[famC!75] (16.5,.78) rectangle ++(.38,.4);
\node[lbl,text=rprfamily!80!black] at (16.09,2.36) {$q_g^{(t+1)}$};
\node at (15.49,.42) {\includegraphics[height=.42cm]{figures/bio/trim/family_kinase_1IEP.png}};
\node at (16.09,.42) {\includegraphics[height=.5cm]{figures/bio/trim/family_gpcr_4EIY.png}};
\node at (16.69,.42) {\includegraphics[height=.34cm]{figures/bio/trim/family_protease_1HVR.png}};
\draw[flow,draw=rprfamily!70] (q.east) -- (15.08,0 |- q.east);
\end{scope}
\end{tikzpicture}}
\caption{\textbf{Robust Proxy Rehearsal (\method{}).}
(a) Before training, source-proxy records are clustered into protein families with uniform initial weights, and each record's pointwise loss under the frozen pretrained model is cached once, so training needs neither the original corpus nor a second model.
(b) Each step draws a target or a source assay batch. Target batches keep the original affinity loss. For source batches, each record's loss is compared with its cached reference to give the positive excess degradation $e_i$; per-family means are all-reduced across GPUs, smoothed, and used to update the family weights $q$, which reweight $e_i$ in the source loss, so a family that keeps degrading (here GPCR) gains weight. The pairwise term is not reweighted. Dark circles indicate where $\epsilon$, $\lambda$, $\rho$, and $\eta$ enter.}
\label{fig:method}
\end{figure}

%% file: figures/qweights.tex
\definecolor{vizsrc}{HTML}{2A78D6}
\definecolor{viztgt}{HTML}{EB6834}
\definecolor{vizext}{HTML}{1BAF7A}
\definecolor{vizyel}{HTML}{EDA100}
\definecolor{vizmag}{HTML}{E87BA4}
\begin{figure}[!t]
\centering
\begin{tikzpicture}
\begin{groupplot}[
  group style={group size=3 by 1, horizontal sep=1.25cm},
  scale only axis, width=3.45cm, height=2.35cm,
  tick label style={font=\scriptsize}, label style={font=\scriptsize}, title style={font=\scriptsize, yshift=-5pt},
  axis line style={gray!60}, tick style={gray!60},
  every axis plot/.append style={line width=0.9pt},
  xlabel style={yshift=3pt}, xticklabel style={yshift=1pt},
]
\nextgroupplot[title={(a) Effective families}, xlabel={Training step}, ylabel={$1/\sum_g q_g^2$}, ylabel shift=-3pt,
  xmin=0, xmax=7760, xtick={0,2000,4000,6000}, xticklabels={0,{2{,}000},{4{,}000},{6{,}000}},
  ymode=log, ymin=0.85, ymax=9000, ytick={1,10,100}, yticklabels={1,10,100},
  ymajorgrids, grid style={gray!20, line width=0.3pt},
  legend style={font=\tiny, draw=none, fill=white, fill opacity=0.85, text opacity=1, at={(0.98,0.98)}, anchor=north east, row sep=-3pt, inner sep=1pt, nodes={scale=0.85, transform shape}}]
\addplot[vizsrc, no marks] table[x=step, y=rel] {figures/data/qfig_neff.dat};
\addplot[vizsrc!45, no marks, dashdotted, line width=0.8pt] table[x=step, y=rel1] {figures/data/qfig_neff.dat};
\addplot[viztgt, no marks, densely dashed] table[x=step, y=absq] {figures/data/qfig_neff.dat};
\addplot[vizext, no marks, densely dotted, line width=1.1pt] table[x=step, y=gdro] {figures/data/qfig_neff.dat};
\legend{Relative $q$ ($\eta=0.4$), Relative $q$ ($\eta=1.0$), Absolute $q$, Group DRO}
\nextgroupplot[title={(b) Weight shares}, xlabel={Training step}, ylabel={Share of $q$},
  xmin=0, xmax=7760, xtick={0,2000,4000,6000}, xticklabels={0,{2{,}000},{4{,}000},{6{,}000}}, ymin=0, ymax=0.5, ytick={0,0.2,0.4},
  yticklabel style={/pgf/number format/fixed, /pgf/number format/precision=1},
  ymajorgrids, grid style={gray!20, line width=0.3pt}, axis on top=false,
  stack plots=y, area style, enlarge x limits=false,
  every axis plot/.append style={line width=0.6pt},
  legend style={font=\tiny, draw=none, fill=white, fill opacity=0.85, text opacity=1, at={(0.5,0.995)}, anchor=north, legend columns=5, column sep=0pt, row sep=-4pt, inner sep=0.5pt, nodes={scale=0.75, transform shape}},
  legend image code/.code={\fill[#1] (0cm,-0.07cm) rectangle (0.18cm,0.07cm);}]
\addplot[fill=vizsrc!18, draw=vizsrc!80] table[x=step, y=f1] {figures/data/qfig_stack.dat} \closedcycle;
\addplot[fill=viztgt!18, draw=viztgt!80] table[x=step, y=f2] {figures/data/qfig_stack.dat} \closedcycle;
\addplot[fill=vizext!18, draw=vizext!80] table[x=step, y=f3] {figures/data/qfig_stack.dat} \closedcycle;
\addplot[fill=vizyel!18, draw=vizyel!80] table[x=step, y=f4] {figures/data/qfig_stack.dat} \closedcycle;
\addplot[fill=vizmag!18, draw=vizmag!80] table[x=step, y=f5] {figures/data/qfig_stack.dat} \closedcycle;
\legend{1st,2nd,3rd,4th,5th}
\nextgroupplot[title={(c) Excess over training}, xlabel={Training step}, ylabel={Relative excess},
  xmin=0, xmax=7760, xtick={0,2000,4000,6000}, xticklabels={0,{2{,}000},{4{,}000},{6{,}000}}, ymin=0, ymax=0.29, ytick={0,0.1,0.2},
  yticklabel style={/pgf/number format/fixed, /pgf/number format/precision=1}, ymajorgrids, grid style={gray!20, line width=0.3pt},
  legend style={font=\tiny, draw=none, fill=white, fill opacity=0.85, text opacity=1, at={(0.98,0.98)}, anchor=north east, row sep=-3pt, inner sep=1pt, nodes={scale=0.85, transform shape}}]
\addplot[viztgt, no marks] table[x=step, y=top10] {figures/data/qfig_excess.dat};
\addplot[gray, no marks, densely dashed] table[x=step, y=rest] {figures/data/qfig_excess.dat};
\legend{Top-10 families by $q$, Other 238 families}
\end{groupplot}
\end{tikzpicture}
\vspace{-8mm}
\caption{\textbf{Ablation study on family weights.} \method{} of Table~\ref{tab:main}, with $q$ logged every 50 steps over the 248 source families. (a)~Relative weights narrow steadily to about 18 effective families, and faster with a larger step size, whereas absolute signals (Table~\ref{tab:ablation}) collapse onto one or two within 500 steps. (b)~Shares of the five most-weighted families, ranked by mean $q$ over training, which reach about 40\% of the weight, with none above 18\%. (c)~The ten most-weighted families first degrade more than the rest and then fall to their level once rehearsed, averaging 0.068 versus 0.062 from step 5,000 on. \rev{This figure reports the training signal, the excess loss on the rehearsed records, rather than retention itself, which is measured on the 1,909 held-out source test records in Appendix~\ref{app:rebuttal-tail} instead of here.}}
\label{fig:qweights}
\end{figure}
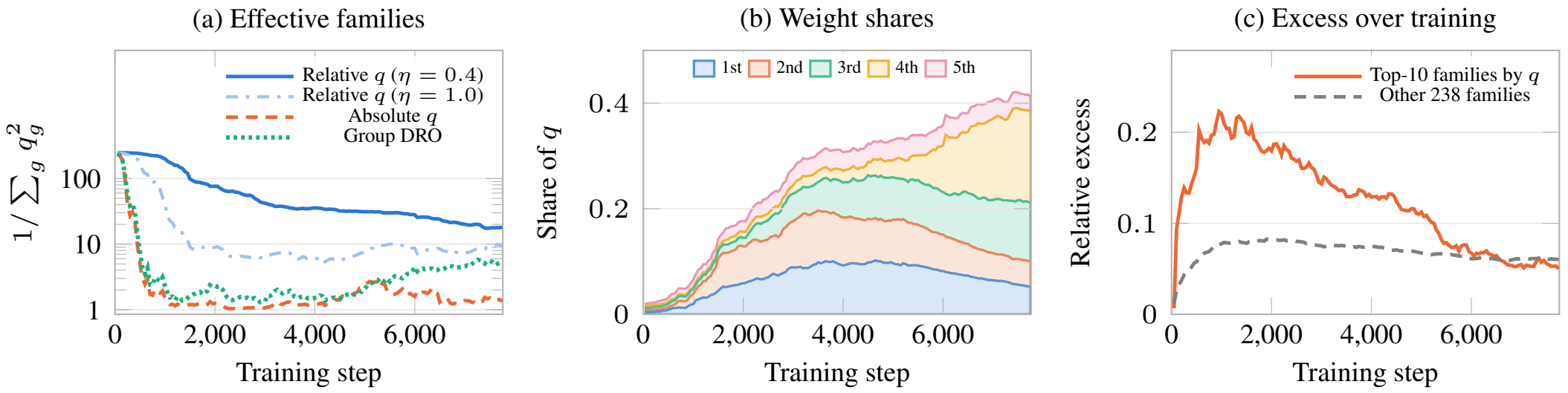

%% file: figures/sensitivity.tex
\definecolor{sensA}{HTML}{2A78D6}
\definecolor{sensB}{HTML}{1BAF7A}
\definecolor{sensC}{HTML}{EB6834}
\definecolor{sensD}{HTML}{EDA100}
\definecolor{sensE}{HTML}{E87BA4}
\begin{figure}[t]
\centering
\begin{tikzpicture}
\begin{groupplot}[
  group style={group size=3 by 1, horizontal sep=1.2cm},
  scale only axis, width=3.45cm, height=2.35cm,
  ymin=0, ymax=0.72, ytick={0,0.2,0.4,0.6},
  yticklabel style={/pgf/number format/fixed,/pgf/number format/precision=1},
  tick label style={font=\scriptsize}, label style={font=\small}, title style={font=\small, yshift=-4pt},
  ylabel={Spearman $\rho$},
  ymajorgrids, grid style={gray!20, line width=0.3pt},
  axis line style={gray!60}, tick style={gray!60},
  enlarge x limits=0.1,
  xticklabel style={yshift=1pt},
  every axis plot/.append style={line width=0.9pt, mark size=1.9pt},
  legend style={font=\small, draw=none, fill=none, legend columns=5, column sep=5pt},
]
\nextgroupplot[title={(a) Source weight $\lambda$}, symbolic x coords={0.1,0.3,1,3,10}, xtick=data, legend to name=senslegend]
\draw[gray!55, dashed, line width=0.6pt] (axis cs:1,0) -- (axis cs:1,0.72);
\addplot[sensA, mark=*, mark options={fill=sensA!18, draw=sensA}] coordinates {(0.1,0.337) (0.3,0.412) (1,0.46) (3,0.374) (10,0.485)};
\addplot[sensB, densely dashed, mark=*, mark options={solid, fill=sensB!18, draw=sensB}] coordinates {(0.1,0.558) (0.3,0.547) (1,0.594) (3,0.561) (10,0.652)};
\addplot[sensC, mark=square*, mark options={fill=sensC!18, draw=sensC}] coordinates {(0.1,0.107) (0.3,0.263) (1,0.188) (3,0.146) (10,0.199)};
\addplot[sensD, densely dashed, mark=square*, mark options={solid, fill=sensD!18, draw=sensD}] coordinates {(0.1,0.024) (0.3,0.265) (1,0.346) (3,0.286) (10,0.335)};
\addplot[sensE, mark=triangle*, mark size=2.3pt, mark options={fill=sensE!18, draw=sensE}] coordinates {(0.1,0.245) (0.3,0.291) (1,0.279) (3,0.288) (10,0.264)};
\legend{Source Fam.\ $\rho$, Source $\rho$, Target Fam.\ $\rho$, Target $\rho$, All external $\rho$}
\nextgroupplot[title={(b) Tolerance $\epsilon$}, symbolic x coords={0,0.05,0.1,0.2,0.3}, xtick=data]
\draw[gray!55, dashed, line width=0.6pt] (axis cs:0,0) -- (axis cs:0,0.72);
\addplot[sensA, mark=*, mark options={fill=sensA!18, draw=sensA}] coordinates {(0,0.46) (0.05,0.46) (0.1,0.405) (0.2,0.372) (0.3,0.269)};
\addplot[sensB, densely dashed, mark=*, mark options={solid, fill=sensB!18, draw=sensB}] coordinates {(0,0.594) (0.05,0.589) (0.1,0.576) (0.2,0.505) (0.3,0.561)};
\addplot[sensC, mark=square*, mark options={fill=sensC!18, draw=sensC}] coordinates {(0,0.188) (0.05,0.193) (0.1,0.202) (0.2,0.104) (0.3,0.156)};
\addplot[sensD, densely dashed, mark=square*, mark options={solid, fill=sensD!18, draw=sensD}] coordinates {(0,0.346) (0.05,0.305) (0.1,0.324) (0.2,0.161) (0.3,0.315)};
\addplot[sensE, mark=triangle*, mark size=2.3pt, mark options={fill=sensE!18, draw=sensE}] coordinates {(0,0.279) (0.05,0.283) (0.1,0.267) (0.2,0.243) (0.3,0.261)};
\nextgroupplot[title={(c) EMA decay $\rho$}, symbolic x coords={0.5,0.7,0.9,0.95,0.99}, xtick=data]
\draw[gray!55, dashed, line width=0.6pt] (axis cs:0.9,0) -- (axis cs:0.9,0.72);
\addplot[sensA, mark=*, mark options={fill=sensA!18, draw=sensA}] coordinates {(0.5,0.395) (0.7,0.292) (0.9,0.46) (0.95,0.234) (0.99,0.354)};
\addplot[sensB, densely dashed, mark=*, mark options={solid, fill=sensB!18, draw=sensB}] coordinates {(0.5,0.592) (0.7,0.562) (0.9,0.594) (0.95,0.488) (0.99,0.547)};
\addplot[sensC, mark=square*, mark options={fill=sensC!18, draw=sensC}] coordinates {(0.5,0.23) (0.7,0.278) (0.9,0.188) (0.95,0.243) (0.99,0.086)};
\addplot[sensD, densely dashed, mark=square*, mark options={solid, fill=sensD!18, draw=sensD}] coordinates {(0.5,0.334) (0.7,0.377) (0.9,0.346) (0.95,0.291) (0.99,0.162)};
\addplot[sensE, mark=triangle*, mark size=2.3pt, mark options={fill=sensE!18, draw=sensE}] coordinates {(0.5,0.314) (0.7,0.304) (0.9,0.279) (0.95,0.202) (0.99,0.295)};
\end{groupplot}
\end{tikzpicture}

\vspace{1pt}
\pgfplotslegendfromname{senslegend}
\vspace{-4mm}
\caption{\textbf{Hyperparameter study on $\lambda$, $\epsilon$ and $\rho$.} Each point is a separately trained run in which one hyperparameter varies while the others stay at their defaults (dashed line). Circles mark the source, squares the target and triangles the external set; solid lines show Fam.\ $\rho$ and dashed lines $\rho$ over all test records, as in Table~\ref{tab:main}. Appendix Table~\ref{tab:sensitivity-full} lists each value, its selected step and every test-set $\rho$.}
\label{fig:sensitivity}
\end{figure}
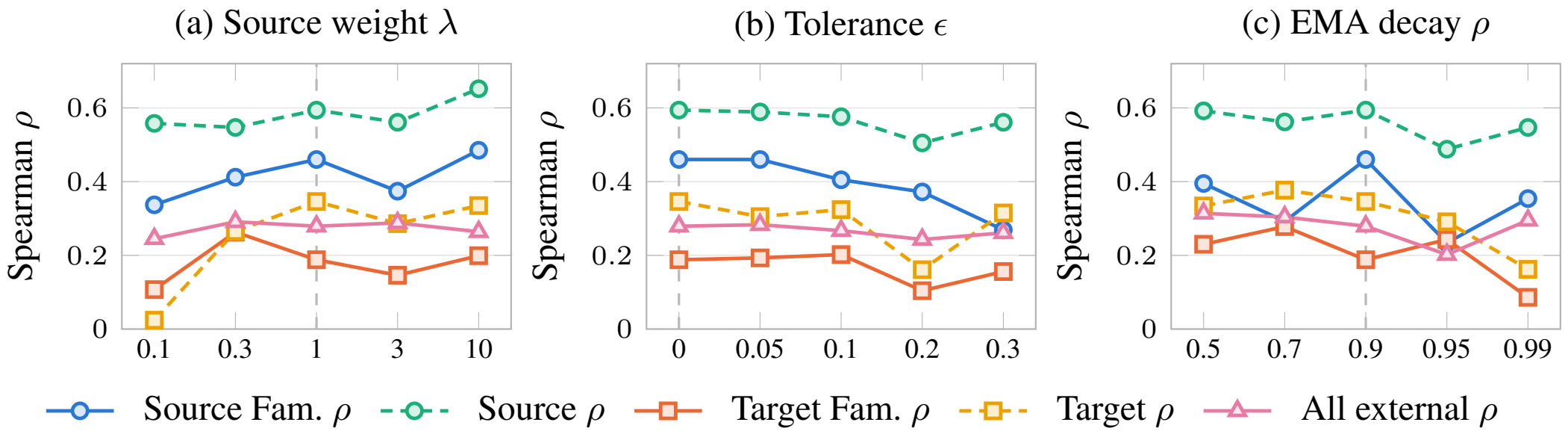

%% file: appendix_statements.tex
\section{Ethics, Reproducibility, and Limitations}
\label{app:statements}

\subsection{Ethics statement}
\label{app:ethics}
This work uses only public, non-human-subject data: measured protein--ligand
affinities from ChEMBL, BindingDB, PDBBind and PPB-Affinity, the public
PepBenchmark~\citep{zhang2026pepbench} evaluation sets, and the openly released Boltz-2
weights~\citep{passaro2025boltz2}. No personal or identifying data is involved, and
no human or animal experiments were performed. We comply with the terms of use of each
database and of the Boltz-2 release, and we do not redistribute any data we are not
licensed to redistribute; our released artifacts consist of record identifiers,
construction scripts and model code, from which the datasets can be rebuilt.

Affinity prediction for macrocyclic peptides is a dual-use capability. The intended
use is to prioritise candidates for experimental validation in therapeutic discovery,
which reduces the number of syntheses and assays required. The same models could in
principle be used to design molecules that bind targets for harmful purposes. We
judge the marginal risk here to be limited: the model ranks candidates for measured
targets rather than designing novel agents, its accuracy is far from sufficient to
replace experimental validation, and the underlying affinity data and the pretrained
model are already public. We also note a misuse risk specific to our claims. 

\subsection{Reproducibility statement}
\label{app:reproducibility}
We describe every step needed to reproduce this work. The data-construction rules,
including the databases queried, the filters in the order applied, the deduplication
and standardisation steps, and the resulting counts, are given in
Appendix~\ref{app:data-construction}; the two upstream featuriser defects we had to
repair are documented there as well, since leaving them unfixed silently removes
$5.1\%$ of the target benchmark. The family-disjoint split, the checkpoint-selection
rule (protocol~IV), the training budget, the loss weights and the hyperparameters of
every method are given in Appendix~\ref{app:exp-details}. The method itself is stated
in Section~\ref{sec:method} as equations rather than prose, and all proofs are in
Appendix~\ref{app:theory}.

Every experiment in this paper uses fixed training seeds that are reported with the
results, and checkpoint selection is performed by a rule applied automatically to the
validation set rather than by manual choice. The evaluation pipeline writes
per-record predictions to disk, and all reported metrics are recomputed from those
files, so the tables can be regenerated without retraining. We report the full
hyperparameter sweeps rather than only the configurations that worked
(Tables~\ref{tab:eta-main} and~\ref{tab:sensitivity-full}), and we state which
configuration was taken from the step-size sweep. Code for data construction, training and
evaluation, together with the record identifiers defining each split, will be
released.

Training the main comparison, the ablations and the sweeps reported here took on
the order of $10^4$ GPU-hours on NVIDIA A100-80GB GPUs, excluding the
alignment and embedding precomputation whose storage is quantified in
Table~\ref{tab:streams}. Reproducing the full set of experiments therefore requires
substantial compute; reproducing a single comparison, such as \method{} against
uniform replay at one seed, requires about two four-GPU days.

\subsection{Limitations and future directions}
\label{app:limitations}

\paragraph{\rev{Scope: macrocyclic peptides are the instantiation, not the method.}}
\rev{The paper is framed around macrocyclic peptides because that is where the capability gap in a
released affinity model is sharpest and where the data allow a clean family-disjoint split. The method
itself makes no use of anything macrocycle-specific: it needs a target stream, a source proxy, and a
grouping of the proxy into families, which here are sequence-similarity clusters of proteins and would
be the same construction for linear peptides, peptidomimetics or any other ligand class outside a
model's fitted range. The retention criterion and Theorem~\ref{thm:relative-retention} are statements
about unknown family proportions and are independent of the chemistry entirely. Two pieces of evidence
in this paper already sit outside the macrocycle setting: retention is measured on small molecules, and
the external benchmarks PpI\_ba and nc-PpI\_ba are protein--protein affinity sets rather than macrocycle
sets, where \method{} also improves on every baseline. We nonetheless state the claims for the setting
we tested, and extending the evaluation to other target modalities is the first item below.}

\paragraph{One model, one target modality.}
All experiments adapt a single foundation model, Boltz-2, to a single target
modality. Whether the same conclusions hold for other affinity predictors, for other
shifts in ligand chemistry, or for structure rather than affinity prediction is
untested here. Applying the analysis to settings where the pretraining corpus is
partially available, so that proxy mismatch can be measured rather than assumed, is
the most direct extension of this work.

\paragraph{\rev{Sensitivity to training randomness.}}
\rev{Every configuration of Table~\ref{tab:main} and every baseline sweep point is repeated over three
random seeds at about 60 GPU-hours per run, and all reported numbers are means with across-seed
standard deviations; the per-seed values are in Table~\ref{tab:main-perseed}. Three seeds support
statements about the ordering of the methods, and the ordering on both Fam.\ $\rho$ axes is stable:
\method{} is above uniform replay on the target axis in all three seeds with non-overlapping ranges.
They do not support precise effect sizes or significance testing, and we do not report $p$-values at
this sample size. The hyperparameter studies in Table~\ref{tab:eta-main} and
Figure~\ref{fig:sensitivity} remain single runs that vary one setting at a time, so the spread they
show mixes the effect of the setting with seed noise; they are reported as sensitivity analyses and
entered no selection.}

\paragraph{Retention is measured on a proxy, not on the pretraining corpus.}
Boltz-2's curated affinity corpus is not publicly available, so retention is measured
on a proxy we rebuilt from the same databases under the same documented rules. All
retention numbers therefore concern that proxy.
Proposition~\ref{prop:proxy-retention} states what else would be needed to carry proxy
retention to the original source, and two of its terms, within-family mismatch and
uncovered source mass, are unobservable without the corpus itself.

%% file: related_work.tex
\section{Related Work}
\label{app:related}
This appendix places the paper in four bodies of work: molecular foundation models,
strategies for adapting them, continual learning and retention, and affinity
prediction for macrocyclic peptides. We close by stating what distinguishes the
setting studied here.

\subsection{Molecular and biomolecular foundation models}
\label{app:rel-foundation}
Structure prediction has been reshaped by large pretrained models. The AlphaFold
family established the paradigm for protein structure~\citep{jumper2021alphafold},
and AlphaFold~3 extended it to general biomolecular complexes including
protein--ligand interactions~\citep{abramson2024alphafold3}. Its released
implementation, however, provides an inference pipeline without a fine-tuning path or
an affinity head~\citep{alphafold3implementation}, which makes it unsuitable as a
starting point for the adaptation problem we study.

Boltz-2~\citep{passaro2025boltz2} is the model we adapt. It couples a structure trunk
with a learned affinity module trained on measured protein--ligand affinities, and it
releases weights openly. Two properties matter for this paper. First, its affinity
curation is documented in enough detail to be re-executed: the databases queried, the
assay-quality criteria, the unit conventions, and the size bound of 50 heavy atoms.
This is what makes a principled source proxy possible at all, and Appendix~\ref{app:data-construction}
follows those rules step by step. Second, the curated corpus itself is not
distributed, which is precisely the constraint our problem formulation assumes.

Affinity prediction sits alongside a larger body of work on protein--ligand structure
prediction, from which these models inherit their architectures. Regression-based
geometric methods such as EquiBind predict a bound pose
directly~\citep{stark2022equibind}, while DiffDock reformulates docking as generative
sampling over ligand poses~\citep{corso2023diffdock}. These predict geometry rather
than affinity, and are therefore complementary to the capability we protect: our
constraint is on a scalar the affinity head outputs, not on the structure the trunk
produces.

Work adapting Boltz-2 has so far targeted new tasks rather than retention.
\citet{king2025boltzppi} fine-tune it for protein--protein affinity,
\citet{kim2025fine} for antibody--antigen binding, and
\citet{amini2026boltzft} provide an open framework for affinity fine-tuning on
project-specific potency data, which is the implementation our target-only baseline
uses. All optimise performance on the new task; none measures what happens to the
model's original small-molecule capability, which is the quantity this paper places
under constraint.

\paragraph{\rev{LLM-assisted modelling and data curation.}}
\rev{BioDyad~\citep{du2026biodyad} incorporates biomedical evidence into an
LLM agent's iterative model-building workflow and evaluates the system on
BioXArena~\citep{li2026bioxarena}. The benchmark's successor, BioXArena-Pro,
adds research-level modelling tasks, most of which hold out entire biological
units such as species or cohorts~\citep{li2026bioxarenapro}.
In multimodal data curation, PersonaX pairs behavioural traits inferred from
text by LLMs with existing visual and biographical records~\citep{li2026personax}.}

\subsection{Fine-tuning and adaptation strategies}
\label{app:rel-finetune}
Adapting a pretrained model to a new domain admits several families of methods, and
they differ in what they constrain.

\paragraph{Parameter-space constraints.}
$L^2$-SP regularises the fine-tuned weights toward the pretrained
starting point~\citep{li2018explicit}, and elastic weight consolidation weights that
penalty by a diagonal Fisher estimate so that parameters the reference model relies on
move less~\citep{kirkpatrick2017overcoming}. These methods need no source data at
training time beyond, for EWC, a Fisher estimate. Their limitation in our setting is
structural: they bound how far weights travel, not how much predictions degrade, and
the map from parameter distance to predictive degradation is neither uniform across
families nor known in advance. Table~\ref{tab:main} shows both falling below the
pretrained model on source correlation while also losing target performance.

\paragraph{Function-space constraints.}
Output distillation keeps the adapted model close to the reference in function space
by matching the reference's predictions on inputs drawn from the source
domain~\citep{li2016learning}. This constrains predictions rather than weights, which
is closer to what retention means, but it protects only the region the available
inputs cover, and it treats all such inputs alike regardless of how much each has
degraded.

\paragraph{Data-space methods.}
Rehearsal interleaves source examples with target
examples~\citep{chaudhry2019tiny,rolnick2019experience}, which directly supervises the
behaviour to be retained when labelled source data exist. Uniform replay, the standard
form, applies the same objective to every source record. Our method belongs to this family and
changes only which source errors are prioritised.

\paragraph{Restricting what can change.}
A different response to forgetting is to reduce the capacity that adaptation may use
at all. Low-rank adaptation freezes the pretrained weights and trains a low-rank
update~\citep{hu2022lora}, which restricts the direction of the update and makes the
adaptation cheap to store and revert. This is orthogonal to our contribution: it
constrains the hypothesis class, whereas we constrain the objective, and the two can
be combined. It also does not by itself decide \emph{which} source behaviour to
protect when the protected domain is heterogeneous, which is the question
Theorem~\ref{thm:relative-retention} answers.

\paragraph{Gradient-space methods.}
Gradient episodic memory constrains updates so that the loss on stored examples does
not increase~\citep{lopezpaz2017gem}; AGEM relaxes this to a single averaged
constraint and is far cheaper~\citep{chaudhry2019agem}, and it is the variant we run.
Related work projects conflicting task gradients to reduce
interference~\citep{yu2020gradient}. These methods constrain the direction of each
update using source gradients, which is a local condition and is enforced per step
rather than over the whole adaptation trajectory.

\subsection{Continual learning and retention}
\label{app:rel-continual}
Catastrophic forgetting, the loss of previously acquired capability when a network is
trained on new data, has been studied since \citet{mccloskey1989catastrophic}, and a large
literature has grown from it; \citet{lee2024continual}, for instance, analyse how
spurious correlations propagate across a task sequence and propose a simple baseline
against them. Most of this literature measures forgetting over a sequence
of tasks whose data the learner has seen, and reports average accuracy and a
forgetting measure across them.

The classical responses fall into the families listed above and were largely developed
on task-incremental image classification: importance-weighted parameter penalties
estimated from the Fisher~\citep{kirkpatrick2017overcoming} or accumulated along the
optimisation path~\citep{zenke2017synaptic}, and function-space constraints that keep
the new model's outputs close to the old model's on available
inputs~\citep{li2016learning}. Our setting differs from that benchmark in three ways
that matter: there is no task sequence, only one adaptation step from a public
checkpoint; the protected data are not stored but reconstructed; and the protected
domain has internal structure, the protein families, over which the composition is
unknown.

Two threads are directly relevant here. The first is retention as an explicit
constraint rather than an average. \citet{li2025retentioncentric} formulate model
development as improving a target task subject to bounds on the loss increase relative
to a reference model on protected tasks, give a retention generalisation bound and a
constrained optimisation algorithm, and instantiate it for CLIP adaptation. Our
problem formulation in Section~\ref{sec:theory} adopts this reference-relative view.
What we add is the consequence of the reference data being unavailable: retention must
be estimated on a reconstructed proxy whose family proportions, within-family
distribution and coverage may all differ from the original, which is what
Proposition~\ref{prop:proxy-retention} accounts for.

The second thread is robustness to unknown group proportions. Group distributionally
robust optimisation minimises the worst-group risk over a set of
groups~\citep{sagawa2020distributionally}, which protects against unknown mixing
weights. Theorem~\ref{thm:relative-retention} shows why the \emph{absolute} worst-group
risk is the wrong functional for retention: it ranks groups by current difficulty
rather than by change, so it can certify nothing about degradation. Benchmarks such as WILDS have made group shift a standard
axis of evaluation~\citep{koh2021wilds}, and in most of that literature the groups are
observed attributes and the objective is accuracy under shift; here the groups are
protein families, and the objective is degradation against a fixed reference rather
than accuracy itself. Minimax
regret~\citep{agarwal2022minimax} also measures each group against a comparator, but
that comparator is the group's own optimal predictor; in our setting the comparator is
fixed and given, namely the pretrained model whose behaviour is to be preserved. Because
the comparator is fixed, the mixture risk stays linear in the family proportions, so
the supremum in Equation~\ref{eq:relative-mixture-identity} is attained at a vertex of
the simplex and reduces to a maximum over families.

\begin{revblock}
\paragraph{Sample selection for replay, and reference-relative penalties.}
A line of work selects \emph{which} samples to replay rather than how to weight them. Maximally
Interfered Retrieval~\citep{aljundi2019online} retrieves from the buffer the samples whose loss would rise
most under a virtual update $\theta^v = \theta^t - \alpha\nabla\mathcal{L}(\text{incoming batch})$,
scoring each candidate by $\ell_{\theta^v}(x) - \ell_{\theta^t}(x)$. It therefore shares with \method{}
the idea of prioritising by a loss \emph{increase} rather than a loss level, and the differences are
where our contribution lies. MIR's reference is the current model one step ahead: it is moving, local,
and re-anchored at every step, so the quantity it subtracts is the current model's own loss and the
score measures interference from the next update, not how far a family has drifted from the pretrained
capability that is to be preserved. The two coincide for a single step and diverge over a 7,760-step adaptation. MIR also scores
per sample, for buffer retrieval, whereas Theorem~\ref{thm:relative-retention} is a statement about
unknown family proportions, so the object that has to be controlled is a per-family quantity and a
per-sample criterion gives no handle on the worst case over mixtures. Finally MIR pays a virtual update
and an extra forward pass over candidates at every step, whereas \method{} caches one pointwise loss per
source record under $\theta_0$ and needs no second model at training time.
These differences also make MIR the wrong object to swap in as a controlled baseline here: it changes
which samples are retrieved from a buffer, whereas our stream is fixed at source:target 1:1 with equal
target exposure and a fixed step budget, so nothing can be retrieved differently without changing the
data budget at the same time. At a fixed stream the change that isolates our ingredient is the weight
signal itself, which is the comparison reported as Group DRO with the absolute $q$ signal in
Table~\ref{tab:ablation}: it shares the grouping, the stream and the machinery and differs only in
prioritising by loss level rather than by increase relative to the reference, and its worst-family
degradation is 0.317 against 0.226 for \method{} (Table~\ref{tab:tail}).
GSS~\citep{aljundi2019gradient} selects buffer samples to maximise gradient diversity; like MIR it is a
sample-level retrieval criterion with no reference model, so the first two differences above apply to it
unchanged. DER and DER++~\citep{buzzega2020dark} store the network's own pre-softmax logits, sampled along the
optimization trajectory, and match them with a squared Euclidean penalty. They are the closest existing
methods to a reference-relative penalty, being in effect our output-distillation baseline with stored
past responses in place of a live teacher; over three random seeds that baseline reaches source Fam.\ $\rho$
0.404 and target Fam.\ $\rho$ 0.184 against 0.455 and 0.261 for \method{}, with a worst-family
degradation of 0.281 against 0.226. The two families of ideas are composable, since MIR-style retrieval
chooses what enters the batch while \method{}-style reweighting chooses how it is scored, and we note
that as future work.
\end{revblock}

\subsection{Affinity prediction and macrocyclic peptides}
\label{app:rel-affinity}
Binding-affinity prediction ranks protein--ligand pairs to prioritise experimental
validation, and it is the capability Boltz-2's affinity module
provides~\citep{passaro2025boltz2}. \rev{In the related task of virtual screening,
CausalBind models sparse protein--molecule interactions and evaluates retrieval
on held-out targets and scaffolds~\citep{li2026causalbind}.} Macrocyclic peptides
are an attractive modality because they combine antibody-like affinity and
selectivity with the tissue penetration
and tunable pharmacokinetics associated with smaller
therapeutics~\citep{driggers2008macrocycles,vinogradov2019macrocyclic}. They sit
outside the descriptor ranges that guided small-molecule discovery for
decades~\citep{lipinski1997ro5}, in the region characterised as beyond the rule of
five~\citep{doak2014bro5}, and that is exactly why the models fitted on small
molecules do not transfer to them for free: Boltz-2's affinity curation discards
molecules above 50 heavy atoms, while our target corpus has a median of 80.

Evaluation resources for peptides are comparatively scarce.
PepBenchmark~\citep{zhang2026pepbench} standardises 35 peptide datasets
across activity, ADME and toxicity, of which only the PepPI group measures
peptide--protein binding. Since we adapt a regression head, we use its two regression
sets for affinity regression, taking both rather than selecting on score; neither is
macrocycle-specific, as Appendix~\ref{app:data-construction} quantifies.

\subsection{What is different here}
\label{app:rel-difference}
The setting combines three constraints that are individually familiar and jointly
unaddressed. The pretraining corpus is unavailable, so retention cannot be measured
where it is defined and must be estimated on a proxy with unknown mismatch. The
protected domain is naturally partitioned into protein families whose proportions in
the original corpus are unknown, so an average over the proxy is not a safe surrogate.
And the reference model is fixed and public, which makes reference-relative
degradation both the right quantity and a measurable one. Within these constraints,
our contribution is to characterise which functional certifies retention
(Theorem~\ref{thm:relative-retention}), to turn it into a rehearsal signal that costs
no more than uniform replay, and to report honestly how far the resulting empirical
gains do and do not generalise.

%% file: theoretical_proofs.tex
\section{Proofs and Scope of the Retention Analysis}
\label{app:theory}
This appendix restates the retention problem in full, explains why the functional we
analyse is the one that matters, proves Theorem~\ref{thm:relative-retention}, and then
gives the conditional result that carries proxy retention to the unavailable source.
Section~\ref{sec:theory} states the same material compactly; nothing here supersedes
it.

\subsection{Setup and motivation}
\label{app:theory-setup}
\paragraph{The problem.}
A pretrained model $\theta_0$ performs well on a source domain $P_S$, here
small-molecule affinity, and is to be adapted to a target domain $P_T$, here
macrocyclic peptides. Adaptation must improve target performance without losing
source performance. With $R_P(\theta)$ the risk under $P$ and
$\Delta_P(\theta)=R_P(\theta)-R_P(\theta_0)$ the degradation relative to the
pretrained model, the goal is Equation~\ref{eq:retention-constrained-goal}: minimise
$R_{P_T}(\theta)$ subject to $\Delta_{P_S}(\theta)\leq\epsilon$.

\paragraph{Why this is not a standard continual-learning problem.}
Two features of our setting break the usual assumptions. First, $P_S$ is not
available. Boltz-2's curated affinity corpus is not distributed
(Appendix~\ref{app:data-construction}), so the constraint $\Delta_{P_S}(\theta)\leq\epsilon$
cannot be evaluated; only a proxy $Q$ rebuilt from public databases can be. Second,
the source domain is not homogeneous. It decomposes into protein families whose
proportions in the original corpus are unknown, and the proxy's proportions need not
match them. An average over the proxy is therefore not a safe surrogate for the
constraint: a method can lower the proxy average while degrading badly on families the
proxy under-represents.

\paragraph{Why the functional must be reference-relative.}
Given unknown family proportions, the natural robust strategy is to control the worst
family. The question is which per-family quantity to control. Group
DRO~\citep{sagawa2020distributionally} controls the largest \emph{absolute} risk
$\max_g R_g(\theta)$, which ranks families by how hard they are now. Retention is a
statement about \emph{change}, so the corresponding quantity is the largest
\emph{degradation} $\max_g \Delta_g(\theta)$. These differ whenever difficulty and
degradation are not aligned, which is the normal case: a family that was always hard
stays hard after improving, while a family the pretrained model handled well can
deteriorate and still look easy in absolute terms.
Theorem~\ref{thm:relative-retention} makes both halves of this precise. Part~(i) shows
that reducing $\max_g R_g$ certifies nothing about $\Delta_{P_S}$, and part~(ii) shows
that $\max_g \Delta_g$ is exactly the worst-case degradation over all mixtures, so
bounding it is equivalent to satisfying the constraint for every possible family
composition. The proof of part~(i) is a two-point construction, given below; the proof
of part~(ii) is the observation that a supremum of a linear functional over a simplex
is attained at a vertex.

\paragraph{What the result does not say.}
The theorem characterises which predictors retain source performance; it does not say
how to find them, and it concerns the true family conditionals rather than the proxy
laws we train on. Both gaps are addressed, as far as they can be, in
Appendices~\ref{app:proxy-bound} and~\ref{app:theory-scope}.

\subsection{Proof of Theorem~\ref{thm:relative-retention}}
\begin{proof}
\textit{Part (i).}
Let the input space be $\{a,b\}$, let the response be identically zero, and
consider squared loss $\ell(f(x),0)=f(x)^2$ with predictions in $[0,1]$.
Let $P_1$ and $P_2$ be point masses at $(a,0)$ and $(b,0)$, respectively, and
define
\[
f_{\theta_0}(a)=\sqrt{0.8},\quad f_{\theta_0}(b)=\sqrt{0.1},\qquad
f_\theta(a)=\sqrt{0.6},\quad f_\theta(b)=\sqrt{0.3}.
\]
The group-risk vectors are therefore $(0.8,0.1)$ and $(0.6,0.3)$, so their
maxima decrease from $0.8$ to $0.6$. For $P_S=0.1P_1+0.9P_2$,
\[
R_{P_S}(\theta_0)=0.1(0.8)+0.9(0.1)=0.17,
\qquad
R_{P_S}(\theta)=0.1(0.6)+0.9(0.3)=0.33.
\]
Hence $\Delta_{P_S}(\theta)=0.16>0$, proving the claimed non-implication.

\textit{Part (ii).}
For any $p\in\Pi_G$, finite group risks and linearity of expectation imply
\[
\Delta_{P_p}(\theta)
=\sum_{g=1}^G p_g\bigl[R_g(\theta)-R_g(\theta_0)\bigr]
=\sum_{g=1}^G p_g\Delta_g(\theta)
\leq\max_g\Delta_g(\theta).
\]
Since the number of groups is finite, choose
$g^\star\in\argmax_g\Delta_g(\theta)$.  The simplex vertex with
$p_{g^\star}=1$ attains equality.  Taking the supremum proves
(\ref{eq:relative-mixture-identity}).  If every group degradation is at most
$\epsilon$, every mixture degradation is at most $\epsilon$.  Conversely,
if every mixture satisfies this tolerance, applying the condition at each
simplex vertex gives $\Delta_g(\theta)\leq\epsilon$ for every $g$.
\end{proof}

The quantifier over all mixtures is essential.  For a fixed mixture,
positive and negative group degradations may cancel.  Restricting admissible
proportions to $\mathcal{W}\subseteq\Pi_G$ yields the support function
$\sup_{p\in\mathcal{W}}\sum_g p_g\Delta_g(\theta)$; this is no greater
than the full-simplex maximum, but is valid only if the actual proportions
belong to $\mathcal{W}$.  Also,
$\max_g[R_g(\theta)-R_g(\theta_0)]$ is generally different from
$\max_gR_g(\theta)-\max_gR_g(\theta_0)$, as the preceding counterexample shows.

\subsection{Conditional transfer from the proxy to the source}
\label{app:proxy-bound}
Theorem~\ref{thm:relative-retention} assumes access to the true family
conditionals. The proxy instead provides samples from $Q_g$ and may miss parts
of the source. We represent incomplete coverage as
\begin{equation}
\label{eq:source-coverage-mixture}
P_S=(1-\omega)\sum_{g=1}^G p_gP_g+\omega P_U,
\quad p\in\Pi_G,\quad 0\leq\omega\leq1,
\end{equation}
where $P_U$ is the uncovered component and $\omega$ its source probability mass,
distinct from the optimization step size $\eta$. Assume
$0\leq\ell_\theta(z)\leq B$ for the reference and all candidates. This applies,
for example, to a clipped evaluation loss, but not automatically to an unbounded
training loss. Let
$\operatorname{TV}(P_g,Q_g):=\sup_A|P_g(A)-Q_g(A)|\leq\delta_g$, where the laws
include both inputs and supervision.

For a finite set $\mathcal{F}=\{\theta^{(1)},\ldots,\theta^{(K)}\}$ fixed
independently of calibration data, observe $n_g\geq1$ independent calibration
units $Z_{gi}\sim Q_g$ in each group. Define
\begin{equation}
\label{eq:paired-proxy-estimate}
\widehat{\Delta}_g^Q(\theta)=\frac{1}{n_g}\sum_{i=1}^{n_g}
\bigl[\ell_\theta(Z_{gi})-\ell_{\theta_0}(Z_{gi})\bigr],
\qquad
u_g=B\sqrt{\frac{2\log(2GK/\alpha)}{n_g}},
\end{equation}
for $\alpha\in(0,1)$. The reference is also fixed independently of these units.
Training may generate the candidates, but calibration must not shape candidate
generation.

\begin{theoryblock}
\begin{proposition}[Conditional source-retention bound from a proxy]
Under the preceding assumptions, with probability at least $1-\alpha$ over
the proxy calibration samples, simultaneously for every $\theta\in\mathcal{F}$,
\begin{equation}
\label{eq:proxy-retention-bound}
\Delta_{P_S}(\theta)
\leq
\underbrace{(1-\omega)\max_{1\leq g\leq G}
\left\{\widehat{\Delta}_g^Q(\theta)+u_g+2B\delta_g\right\}
+\omega B}_{U_S(\theta)}.
\end{equation}
Hence $U_S(\theta)\leq\epsilon$ is sufficient for
$R_{P_S}(\theta)\leq R_{P_S}(\theta_0)+\epsilon$ on this event. The bound holds
uniformly over the covered-family proportions $p\in\Pi_G$.
\label{prop:proxy-retention}
\end{proposition}
\end{theoryblock}

The terms $u_g$, $2B\delta_g$, and $\omega B$ represent sampling uncertainty,
within-family mismatch, and missing coverage, respectively. More independent
samples reduce the first term, but not necessarily the other two. Since the
original corpus is unavailable, $\delta_g$ and $\omega$ require assumptions or
sensitivity analysis; the proposition alone does not provide an observable
certificate.

\begin{proof}
Write $d_\theta(z)=\ell_\theta(z)-\ell_{\theta_0}(z)$.
Boundedness implies $d_\theta(z)\in[-B,B]$.

\paragraph{Step 1: simultaneous sampling control.}
For fixed $g$ and $\theta\in\mathcal{F}$, Hoeffding's inequality applied
to $n_g$ independent variables of range length $2B$ gives
\[
\Pr\!\left(
\left|\widehat{\Delta}_g^Q(\theta)-\mathbb{E}_{Q_g}d_\theta\right|>t
\right)
\leq 2\exp\!\left(-\frac{n_gt^2}{2B^2}\right).
\]
At $t=u_g$ from (\ref{eq:paired-proxy-estimate}), this probability is at
most $\alpha/(GK)$.  A union bound over all $GK$ group--candidate pairs
therefore gives an event $\mathcal{E}$ of probability at least $1-\alpha$
on which
\begin{equation}
\label{eq:proof-proxy-sampling}
\mathbb{E}_{Q_g}d_\theta
\leq\widehat{\Delta}_g^Q(\theta)+u_g
\quad\text{for every }g,\theta.
\end{equation}
This argument can be conditioned on training data and training randomness
provided the calibration units retain the stated laws and independence.
Independence between different groups is not required for the union bound.

\paragraph{Step 2: transfer within a covered family.}
For any measurable $h\in[0,1]$, the layer-cake representation gives
\[
\left|\mathbb{E}_Ph-\mathbb{E}_Qh\right|
=\left|\int_0^1[P(h>t)-Q(h>t)]\,dt\right|
\leq\operatorname{TV}(P,Q).
\]
Apply this to $h=(d_\theta+B)/(2B)$ for $B>0$.  The constant offset
cancels between probability measures, so
\[
\mathbb{E}_{P_g}d_\theta
\leq\mathbb{E}_{Q_g}d_\theta+2B\operatorname{TV}(P_g,Q_g)
\leq\mathbb{E}_{Q_g}d_\theta+2B\delta_g.
\]
Combined with (\ref{eq:proof-proxy-sampling}), on $\mathcal{E}$ this yields
\begin{equation}
\label{eq:proof-group-transfer}
\Delta_g(\theta)
\leq\widehat{\Delta}_g^Q(\theta)+u_g+2B\delta_g.
\end{equation}
For $B=0$, all risks and degradations vanish and the proposition is immediate.

\paragraph{Step 3: account for uncovered source mass.}
The mixture decomposition (\ref{eq:source-coverage-mixture}) gives
\begin{align*}
\Delta_{P_S}(\theta)
&=(1-\omega)\sum_g p_g\Delta_g(\theta)
  +\omega\mathbb{E}_{P_U}d_\theta\\
&\leq(1-\omega)\sum_g p_g
  \left[\widehat{\Delta}_g^Q(\theta)+u_g+2B\delta_g\right]+\omega B\\
&\leq(1-\omega)\max_g
  \left[\widehat{\Delta}_g^Q(\theta)+u_g+2B\delta_g\right]+\omega B.
\end{align*}
The first inequality uses (\ref{eq:proof-group-transfer}) and
$d_\theta\leq B$ on the unobserved component.  The last uses the simplex
constraint on $p$.  All inequalities hold simultaneously for the candidate
set and every covered-group mixture on $\mathcal{E}$.
If the final upper bound is at most $\epsilon$, the retention conclusion
follows directly from the definition of $\Delta_{P_S}$.
\end{proof}

\subsection{A sufficient condition for both adaptation goals}
\label{app:joint-condition}
The source bound alone does not establish target improvement.  A separate
calibration argument can state precisely what additional evidence suffices.

\begin{theoryblock}
\begin{corollary}[Joint target improvement and source retention]
\label{cor:joint-retention}
Use Proposition~\ref{prop:proxy-retention} at failure probability $\alpha_S$.
In addition, let $m\geq1$ independent target calibration units
$Z_j^T\sim P_T$ be independent of the fixed reference and candidate set,
with the same loss bound $B$.  Define
\[
\widehat{\Delta}_T(\theta)=\frac1m\sum_{j=1}^m d_\theta(Z_j^T),
\qquad
v_T=B\sqrt{\frac{2\log(2K/\alpha_T)}{m}}.
\]
With probability at least $1-\alpha_S-\alpha_T$, every candidate satisfying
\[
U_S(\theta)\leq\epsilon,
\qquad
\widehat{\Delta}_T(\theta)+v_T<0
\]
simultaneously satisfies
\[
R_{P_S}(\theta)\leq R_{P_S}(\theta_0)+\epsilon,
\qquad R_{P_T}(\theta)<R_{P_T}(\theta_0).
\]
This remains true for a candidate selected using these calibration results.
\end{corollary}
\end{theoryblock}

\begin{remark}[An acceptance condition, not guaranteed feasibility]
The corollary permits selecting the best target candidate among those meeting
the stated source condition, but does not guarantee that any candidate passes.
The known reference always has zero true degradation; a loose proxy bound
need not certify it, and the reference cannot satisfy strict target improvement.
If mismatch and coverage are not bounded credibly, $U_S$ remains a conditional
quantity rather than an operational certificate.  These conditions describe a
possible calibration protocol, not an additional step already used in the experiments.
\end{remark}

\begin{proof}
The same Hoeffding and union-bound argument as Step 1 above gives, with
probability at least $1-\alpha_T$,
$\Delta_{P_T}(\theta)\leq\widehat{\Delta}_T(\theta)+v_T$
simultaneously for all $K$ candidates.  Intersect this event with the source
event of Proposition~\ref{prop:proxy-retention}.  A union bound gives probability
at least $1-\alpha_S-\alpha_T$ for the intersection; independence between
the source and target events is unnecessary.  On that intersection, the two
acceptance inequalities imply the two population conclusions.  Simultaneity
over the candidate set permits subsequent data-dependent selection.
\end{proof}

\subsection{Interpretation of assumptions and limits}
\label{app:theory-scope}
\paragraph{What constitutes an independent unit.}
For per-complex loss, the proposition assumes independently sampled complexes.
For a loss containing within-assay differences, one can instead let $Z$ be
an independently sampled assay block and $\ell_\theta(Z)$ its bounded
aggregate loss.  Then $n_g$ counts independent blocks, not compounds or
pairwise differences.  The resulting population risk is over that block
sampling distribution; it is not automatically the pair-weighted risk of
a different benchmark.  Dependence across assays or repeated proteins
requires an appropriate dependence-aware concentration argument.

\paragraph{Adaptive fitting and calibration.}
The finite-candidate guarantee applies to candidates generated independently
of the calibration samples.  Reusing those samples to adjust model weights,
design new hyperparameter trials, or repeatedly expand the candidate set
violates this assumption.  Such reuse requires a uniform-complexity or
adaptive-data-analysis argument.  Calibration is conceptually distinct
from the final held-out evaluation.

\paragraph{Mismatch is over the joint law.}
The total-variation term concerns protein--ligand inputs and affinity
supervision together.  Sequence similarity or a feature-distance estimate
does not automatically upper-bound it.  Different assay mechanisms can
contribute to $\delta_g$ even for similar proteins.  If only ranges for
$\omega$ and $\delta_g$ are assumed, one must maximize the bound over the
admissible ranges rather than treat unknown quantities as measured.

\paragraph{Missing coverage and metric scope.}
Without additional assumptions, $\mathbb{E}_{P_U}d_\theta\leq B$ cannot
be improved uniformly: losses zero for the reference and $B$ for the
candidate on $P_U$ attain it while leaving all covered-group observations
unchanged.  This does not imply that every update fails on uncovered data;
it identifies the limit of a guarantee based only on covered data.
Finally, bounded-loss retention need not imply preservation of Spearman
correlation, enrichment, or an unbounded regression loss.  Those metrics
require separate analysis or empirical evaluation.

%% file: appendix_data_construction.tex
\section{Data construction and earlier split}
\label{app:data-construction}
Every step below is fixed by an external constraint or a stated rule; none is tuned
against results.

\paragraph{Target domain: which databases, and why those.}
Boltz-2's appendix states that it curates continuous affinity data \emph{``primarily
from ChEMBL and BindingDB''}, amounting to $1.2$M measured pairs over $2$k protein
targets.  We search the \emph{same two} databases for macrocyclic
peptides, so that the target domain is drawn from the same provenance as the
distribution the model was fitted on and extends its ligand-size range.  We
additionally consider two databases that report affinity \emph{together with} an
experimental structure --- PDBBind and PPB-Affinity --- so that the benchmark is not
narrower than it needs to be.  From these four we keep only records satisfying, in
order:
\begin{enumerate}
\item \textbf{Peptide-like}: $\geq 3$ amide bonds and $500 \leq \mathrm{MW} \leq 3000$.
      An operational definition, stated rather than tuned.
\item \textbf{Assay normalisation}: values converted to $\log_{10}\mu$M following
      Boltz-2's convention; on conflict, assay types are preferred Kd $>$ Ki $>$
      IC$_{50}$ $>$ EC$_{50}$ (thermodynamic before functional) and records carrying an
      experimental structure win ties.
\item \textbf{Deduplication} by (canonical SMILES, protein sequence).
\item \textbf{Heavy atoms $> 50$.}  \emph{This bound is Boltz-2's, not ours}: its
      curation \emph{``filter[s] out molecules with more than 50 heavy atoms''}, so
      every target example lies outside the range its affinity head was fitted on.
\item \textbf{Standardisation}, applied exactly as Boltz-2's affinity path applies
      it: the ChEMBL structure-curation pipeline, which strips counterions and
      co-crystallised fragments and keeps the largest component.  Two of its rules
      remove ligands outright --- molecules containing a metal or more than seven
      borons are excluded ($87$ pairs, largely \textsuperscript{177}Lu/\textsuperscript{188}Re/\textsuperscript{68}Ga-chelated
      radiopharmaceutical peptides), and $373$ further pairs fall below the
      $50$-heavy-atom bound once their counterions are removed.  We apply the size
      bounds to the standardised molecule, i.e.\ to what the model actually sees.
\item \textbf{Heavy atoms $\leq 256$}, the affinity module's token-cropping capacity.
      This removes $155$ pairs, the largest reaching $423$ heavy atoms.
\item \textbf{Availability}: the protein must have a computed alignment.  We compute
      alignments in-house for every protein in the pool, so unlike the size bounds
      this step removes nothing.
\item \textbf{Actually macrocyclic}, applied last: largest ring $\geq 12$ atoms, the standard bound
      in the beyond-rule-of-five literature.  This matters more than it sounds.  The
      peptide-like rule alone admits linear peptides carrying an ordinary substituent
      ring: $64\%$ of the pool's ligands have a largest ring of $1$--$7$ atoms, a
      phenyl or a piperidine.  A benchmark named after macrocycles cannot be two
      thirds linear ones, so we require the ring, which removes $40{,}364$ pairs and
      leaves a median ring size of $23$.
\end{enumerate}
Steps 1--4 yield $60{,}964$ pairs over $2{,}769$ proteins that are by construction
outside Boltz-2's training range; steps 5--7 remove a further $615$, and the
macrocycle requirement (step 8) removes $40{,}364$ more.  This leaves $19{,}985$ pairs
over $844$ proteins and $10{,}442$ distinct ligands in $358$ families at $30\%$
identity.  Removing the $26$ pairs that overlap the external benchmarks gives the
target stream of Table~\ref{tab:streams}: $\mathbf{19{,}959}$ pairs over
$\mathbf{837}$ proteins and $\mathbf{10{,}419}$ ligands in $355$ families.

\paragraph{What the distribution looks like, and why we do not reshape it.}
The rules above fix the distribution; we report it rather than balance it.  Heavy-atom
counts span $51$--$213$ with a median of $80$: $27.2\%$ of pairs fall in $51$--$70$,
$33.0\%$ in $70$--$90$, and $39.9\%$ above $90$, with $34.4\%$ inside the $85$--$135$
window that clinical oral macrocycles occupy.  Contributions are ChEMBL $67.4\%$,
BindingDB $31.6\%$, PDBBind $1.1\%$; PPB-Affinity passes the earlier filters but none
of its entries are macrocyclic.  Labels carry a qualifier in $18.5\%$ of pairs
($17.6\%$ ``$>$'', $0.9\%$ ``$<$''), which we treat as censored rather than discard.

The protein side is severely long-tailed, and this shapes the method more than the
size distribution does.  The median protein contributes $3$ pairs while the mean is
$23.7$; the largest single protein contributes $795$, and $273$ of $844$ proteins
($32\%$) appear exactly once.  Both streams are sampled assay by assay, following Boltz-2's
Algorithm~4: assays are drawn in proportion to the interquartile range of their
affinities and five compounds are taken from each, so that within-assay differences
supervise the pairwise term; family structure enters through the split and, for the
source, through the family weights of \method{}.

\paragraph{Two silent losses we had to repair first.}
Building the pool surfaced two defects in the upstream featuriser that discard
ligands without failing the run --- each logs a traceback, skips the molecule, and
reports success.  Both are size-dependent, so they disproportionately affect the macrocycles
this benchmark is about, and both remove a chemotype rather than a random sample.
First, ligand atoms are named \texttt{SYMBOL}$+$\emph{index} and validated against a
four-character field; since indices run over all atoms including hydrogens, any
two-letter element past index $99$ overflows.  Every ligand here exceeds $100$ atoms
with hydrogens, so this rejected $1{,}209$ pairs, $78\%$ of them chlorinated.  We
encode the index in base $36$ (\texttt{CL118} $\rightarrow$ \texttt{CL3A}), which
keeps the element symbol, stays unique, and leaves the names of all other molecules
byte-identical.  Second, standardisation parses with \texttt{sanitize=False} and then
calls a fragment chooser that requires implicit valences, raising on $1{,}928$ pairs;
priming the property cache repairs all of them.  Left unfixed, the two defects would
have silently removed $5.1\%$ of the benchmark with a systematic bias toward
halogenated and multi-fragment ligands --- a bias invisible in any success/failure
count, since every job still reports success.

\paragraph{Earlier ligand-disjoint split.}
Splitting on individual pairs leaks: a ligand measured against several proteins, or an
assay whose compounds are scattered across splits, puts training information in the
test set.  We therefore split \emph{blocks}.  Two target records are linked when they
share a ligand or a known assay, and each connected component is assigned whole; the
$13.5\%$ of target records with no recoverable assay are never linked on that key.
The source stream links on the ligand alone, because its test set asks whether the
model has forgotten small molecules, not whether it generalises to a new experiment;
we report that $99.7\%$ of source test records come from assays seen in training and
read that number as retention on unseen compounds of seen assays.  No ligand and no
known target assay crosses a split boundary in either stream.

Blocks are allocated family-stratified, where families are MMseqs2 $30\%$-identity
clusters: within a family, each block goes to whichever of validation or test has the
larger fraction of its quota left, and blocks that fit neither go to training, so
nothing is discarded and neither held-out set is systematically served the other's
leftovers.  Target quotas are capped at $\min(60, 40\%)$ per family.  The cap matters:
without it one family supplies a quarter of the test set and the effective number of
independent units collapses.  Families are used for this cap and for stratification.  The result is
$81.7/9.0/9.4$ for the target stream and $80.9/9.5/9.5$ for the source.  This
protocol measures lead optimisation --- ranking new ligands against a target --- and
not extrapolation to unseen families. The experiments keep it for the source stream
only; the target stream uses the family-disjoint split of Appendix~\ref{app:exp-details}.

\paragraph{What the source distribution actually is.}
Boltz-2 documents its affinity curation precisely, which lets us define the proxy by
following its recipe rather than guessing.  For the head we adapt --- the regression
head that predicts a value, not the binary binder/decoy head --- its appendix states
that continuous affinity data are curated \emph{``primarily from ChEMBL and
BindingDB''}, keeping \emph{``only assays that target a single protein and are
categorized as either biochemical or functional, excluding any labeled as
low-confidence or unreliable''}, with all values \emph{``standardized to $\log_{10}$
scale derived from values measured in $\mu$M''} and molecules above $50$ heavy atoms
removed.  ChEMBL is the primary source; BindingDB is used to \emph{``retain only
records not already covered by ChEMBL''}.  Table~1 of that paper puts the result at
\textbf{1.2M measured pairs over $2$k protein targets and 600k compounds} (1.45M
before a structural-quality filter that discards complexes with iPTM $<0.75$).

\paragraph{What we could actually build, and why it is smaller.}
Two obstacles rule out rehearsing Boltz-2's own affinity corpus.
\emph{Availability.} Although the Boltz-2 paper states that code, weights and data are
available from its repository (\url{https://github.com/jwohlwend/boltz}), none of the
public release channels provides the curated affinity set (all checked in September
2026). The repository's data documentation covers only the Boltz-1 structural data
(PDB and OpenFold distillation sets) and links no affinity data. The Hugging Face organization (\url{https://huggingface.co/boltz-community})
hosts the Boltz-1 and Boltz-2 weights and lists no public datasets. A GitHub request for
the affinity training, validation and test data (issue \#660, March 2026) was closed as
``not planned'' without a reply. A third-party
reconstruction that follows the preprint (SandboxAQ's AQAffinity) releases assay lists
but defers its queries and preprocessing scripts. The recipe itself is given in prose,
and two of its steps --- randomly shuffled synthetic decoys and an assay filter scored
by Boltz-2's own confidence module --- cannot be reproduced exactly.
\emph{Scale.} Table~\ref{tab:boltz2-scale} combines the corpus size that Boltz-2 reports
with unit costs we measured in our own pipeline. Rebuilding the full corpus would
require over $25{,}000$ GPU-hours of co-folding, about $1$\,PB of uncropped trunk
embeddings, and at least $1{,}800$ GPU-hours of alignment before any training begins.
We therefore follow the same recipe at a fraction of the scale: $19{,}993$ pairs over
$518$ proteins, about $0.4\%$ of the corpus.

\begin{table}[tp]
\centering
\small
\caption{Cost of rebuilding Boltz-2's affinity training corpus. Corpus sizes are taken
from Table~1 of~\citet{passaro2025boltz2} (after its structural-quality filter; before
it in parentheses); protein targets are its clusters at $90\%$ identity, summed over
sources. Unit costs are measured in our pipeline on NVIDIA A100-80GB GPUs with the
inference settings used for our proxy (3 recycling steps, 50 sampling steps, one
sample): co-folding time is the median interval between consecutive predictions in
$12$ inference jobs; embedding size is the median over $200$ uncropped embeddings
written by Boltz-2 (mean $0.34$\,GB); alignment cost is $182.9$ GPU-hours for $396$
sequences using GPU MMseqs2 against a local ColabFold database. Boltz-2 crops features
to the binding pocket, so its own storage is smaller than the uncropped estimate.}
\label{tab:boltz2-scale}
\resizebox{\ifdim\width>\linewidth\linewidth\else\width\fi}{!}{%
\begin{tabular}{l r r}
\toprule
Quantity & Unit cost & Full corpus \\
\midrule
Protein--ligand examples & --- & 4.62M (7.17M) \\
\quad with measured affinity values & --- & 1.20M (1.45M) \\
\quad with binary binder/decoy labels & --- & 3.42M (5.72M) \\
Protein targets (90\% clusters) & --- & ${\approx}3.9$k (5.9k) \\
\midrule
Co-folding for trunk features & 20\,s per complex & 25{,}700 (39{,}800) GPU-h \\
Uncropped trunk embeddings & 0.20\,GB per complex & 0.94 (1.43)\,PB \\
Multiple-sequence alignments & 0.46 GPU-h per sequence & ${\geq}1{,}800$ (${\geq}2{,}700$) GPU-h \\
Alignment database & --- & 1.4\,TB \\
\midrule
Our proxy (Table~\ref{tab:streams}) & --- & 19{,}993 pairs, 518 proteins \\
\bottomrule
\end{tabular}}
\end{table}

Two rules then fix its shape.  First, the \emph{assay} is the unit.  Boltz-2 draws each
batch as five compounds from one assay and supervises their pairwise differences,
because affinity values are not comparable across assays --- an IC$_{50}$ depends on
substrate concentration, and the Cheng--Prusoff correction needs metadata the public
records rarely carry --- so a difference taken inside one assay cancels what a raw
value cannot.  We therefore sample whole assays, never individual pairs, and apply the
hit-to-lead criteria of Boltz-2's Appendix A.2.1: single-protein assays with at least
ten measurements, at least ten distinct activity values, a unique-to-total ratio above
$0.2$, and an activity standard deviation of at least $0.25$ log units.  Assays are
keyed by measurement type as well as identifier, since BindingDB's assay id is a DOI
and one paper routinely reports IC$_{50}$ and K$_i$ side by side.
\rev{Because the assay is the unit of supervision, it should also be a unit of evaluation: a correlation
pooled over a protein family can improve by separating different proteins or assays without improving
the ordering of candidate ligands within one assay, which is the ordering that a prioritisation decision
actually uses. Appendix~\ref{app:rebuttal-assay} reports that evaluation, within-assay pairwise
concordance and within-assay Spearman correlation on the macrocycle test set, with binding (K$_d$,
K$_i$) and functional (IC$_{50}$, EC$_{50}$) endpoints separated.}

Second, we aim for a protein count comparable to the target's, so that neither stream
is simply broader than the other.  How far that is achievable is itself a measurement:
clustering both sides at $30\%$ identity, the target occupies $355$ families, and only
$248$ of them yield source assays that survive those criteria.  We draw whole assays
breadth-first over those $248$ families --- families, not proteins, are what rehearsal
protects and what the group-DRO objective ranges over --- until the pair count matches
the target's ($19{,}993$ against $19{,}959$), so that a difference in results cannot be
attributed to one stream carrying more data.

The remaining $107$ families --- $30.1\%$ of those the target perturbs --- cannot be
rehearsed at all, having either no small-molecule counterpart anywhere in ChEMBL or
BindingDB or one whose assays carry too little activity spread to supply a difference
signal.  One plausible reason is that macrocyclic
peptides are developed against interfaces that small-molecule campaigns avoid, though
our data only establish that no record in these databases passes the filters, not why.
Either way it is the premise of the method in quantitative form ---
uniform rehearsal and group-robust rehearsal both obtain direct source supervision
only for the $69.9\%$ of target families covered by the proxy.  Any benefit for the
remaining families must be established empirically; group reweighting alone does
not supply their missing supervision (Section~\ref{sec:theory}).  Target pairs in
unreachable families are kept: the assay-level criteria judge \emph{source}
measurements, and the macrocycle data for the same family are different experiments on
different chemistry.  Appendix~\ref{app:proxy}
gives the derivation.

\paragraph{Source retention set.}
The main tables measure retention on the 1,909-record source test split,
held out by ligand blocks from the reconstructed source data. Protein and assay
overlap with source training records is possible. These results measure retention
on held-out proxy-domain compounds; they do not directly measure risk on the
unavailable original pretraining distribution.

\paragraph{What this study itself cost.}
Table~\ref{tab:our-cost} breaks down our own compute and storage by stage. Two
properties of this pipeline drive the cost. First, the trunk features are precomputed
once per protein--ligand record and reused across every training run, which is why the
one-off embedding stage dominates storage while contributing little compute. Second,
each training run is short in wall-clock terms but is repeated many times: the main
comparison, the mechanism ablations and the four hyperparameter sweeps together account for the bulk of the GPU-hours reported here.
The figures cover the experiments reported in this paper and exclude exploratory runs
that were discarded. They are also specific to a corpus of $39{,}952$ pairs; the same
pipeline applied to Boltz-2's full affinity corpus would incur the costs in
Table~\ref{tab:boltz2-scale}, about two orders of magnitude larger in storage
(0.94\,PB against 7.2\,TB).

\begin{table}[tp]
\centering
\small
\caption{Compute and storage for this study, by stage, on NVIDIA A100-80GB GPUs.
Alignment and embedding are one-off preprocessing over the $39{,}952$ pairs of
Table~\ref{tab:streams} and are reused by every run; training and evaluation are
repeated per configuration. Per-run figures are medians over completed jobs. Storage
follows the symbolic links of the consolidated corpus, so shared records are counted
once.}
\label{tab:our-cost}
\resizebox{\ifdim\width>\linewidth\linewidth\else\width\fi}{!}{%
\begin{tabular}{l r r r}
\toprule
Stage & Per run & Runs & Total \\
\midrule
Multiple-sequence alignments & 0.46 GPU-h per sequence & 1{,}081 sequences & ${\approx}500$ GPU-h \\
Trunk embeddings (uncropped) & 20\,s per complex & 39{,}952 complexes & ${\approx}220$ GPU-h \\
Fine-tuning (\rev{full budget}, 4 GPUs) & ${\approx}15$\,h, 60 GPU-h & 272 runs & ${\approx}16{,}300$ GPU-h \\
Evaluation (4 test sets, 1 GPU) & ${\approx}1.8$ GPU-h & 130 runs & ${\approx}240$ GPU-h \\
\midrule
Total compute & --- & --- & ${\approx}17{,}300$ GPU-h \\
Alignment storage & --- & --- & 27.3\,GB \\
Embedding storage & --- & --- & 7.2\,TB \\
Alignment database & --- & --- & 1.4\,TB \\
\bottomrule
\end{tabular}}
\end{table}

\subsection{How the source proxy's size was decided}
\label{app:proxy}
The target set is fixed at $19{,}985$ pairs over $844$ proteins; the proxy's protein
count is not set to match it, because no mechanism makes $844$ the right number for a
rehearsal set.  Two alternatives were considered and rejected.  Matching
Boltz-2's own ratio ($1.2$M pairs over $2$k targets, i.e.\ ${\sim}600$ pairs per
target) would give ${\sim}100$ proteins --- defensible, but an order of magnitude
narrower than the target, and narrowness is what the method is measured against.
Matching $844$ exactly would force ${\sim}24$ pairs per protein, which means
splitting assays apart; since Boltz-2 batches five compounds from one assay and
supervises only within-assay differences, that would disable the supervision.

What does have a mechanism is coverage.  Fine-tuning perturbs the model where the
target lives, and rehearsal can only protect a family it holds data for --- which is
also how the method is built, since the group-DRO groups are MMseqs2 $30\%$ families.
We therefore cluster the $844$ target proteins jointly with the $3{,}522$ source
proteins carrying at least one single-protein assay of $\geq\!10$ compounds, using
\texttt{--min-seq-id 0.3 -c 0.5 --cov-mode 1} (the flags of Boltz-2 Appendix D.2.1),
ignoring alignment availability so that compute cost does not decide which families
exist.  The target occupies $358$ families, of which $248$ yield source assays passing
the A.2.1 hit-to-lead criteria.  Assays are then drawn whole, breadth-first over those
$248$ families, until the pair budget is met; going breadth-first over \emph{proteins}
instead overshoots it by half, since $1{,}426$ proteins each owed a whole
ten-compound assay come to $30{,}981$ pairs.  The quality criteria
are applied to source assays only.  Target pairs whose family lost its source
counterpart are kept --- they are different experiments on different chemistry, and
their labels show the same spread as the rest of the target set --- since filtering the
benchmark by what the proxy happens to cover would hide the families for which
direct source rehearsal is unavailable.  Assays are drawn whole and uniformly under a fixed seed --- the IQR
weighting of Boltz-2's Algorithm~4 is applied at training time, and applying it here
as well would bias the corpus toward activity cliffs twice.

\subsection{External benchmarks: which sets, and why those}
PepBenchmark~\citep{zhang2026pepbench} standardises $35$ peptide datasets --- $29$ canonical
and $6$ non-canonical --- across seven groups spanning activity, absorption, distribution, metabolism and excretion (ADME), and toxicity.
Only one group, PepPI, measures peptide--protein binding, and it holds three datasets:
\texttt{PpI} ($44{,}148$ pairs, binary), \texttt{PpI\_ba} ($1{,}433$, regression on
$-\lg M$) and \texttt{nc-PpI\_ba} ($277$, regression).  We adapt a regression head and
report $\rho$ and RMSE, so the binary set is not a valid target; we therefore take \emph{both} regression sets and neither is chosen
for how it scores.  ``Non-canonical'' in that benchmark means a peptide that
``incorporate[s] cyclic structures or non-canonical amino acid monomers'': in
\texttt{nc-PpI\_ba} these are hydrocarbon staples ($7\%$), disulfide bridges ($5\%$),
$N$-methylation ($3\%$) and halogenation ($2\%$) --- the modifications medicinal
chemists make for protease stability and permeability, which is the chemistry our
target domain is drawn from.  We note plainly that neither set is a macrocycle
benchmark: \texttt{PpI\_ba} contains no ring of twelve or more atoms and
\texttt{nc-PpI\_ba} only $22.7\%$.  They test whether adaptation carries to peptide
chemistry \emph{outside} the macrocycle window, which supports transfer beyond the
macrocycle subset rather than macrocycle-specific generalisation.

%% file: appendix_exp_details.tex
\section{Experimental details}
\label{app:exp-details}
This appendix gives the data split and the training and selection protocol summarised in Section~\ref{sec:exp}; Appendix~\ref{app:data-construction} describes the data themselves.

\paragraph{Protein grouping and split.}
We operationally define protein families as sequence clusters constructed with
MMseqs2~\citep{steinegger2017mmseqs2}, using a minimum sequence-identity threshold
of $30\%$ (\texttt{--min-seq-id 0.3}) and coverage settings
\texttt{-c 0.5 --cov-mode 1}. These are sequence-based groups rather than curated
biological family annotations.
The target corpus is partitioned by these protein groups, so no target test protein
has a family represented in target training: $15{,}516$ pairs over $197$ families for
training, $2{,}064$ over $90$ for validation and $2{,}379$ over $68$ for test.  Three
families larger than $8\%$ of the corpus are held in training rather than allowed to
land in a held-out set, where they would dominate it.  The source stream keeps its own
ligand-block split and is unchanged. The two streams share protein families: the
source-proxy training stream covers 50 of the 68 target test families and 2,205 of the
2,379 target test records, and 57 target test proteins appear in it with identical
sequences. Target test families are therefore unseen by the target stream, not by the
model's training as a whole.

\paragraph{Training and selection protocol.}
All experiments use equal target exposure (\texttt{eq}). \rev{Every configuration is repeated over three
random seeds and reported as mean $\pm$ sd; this covers the nine methods of Table~\ref{tab:main} and
every baseline sweep point, 141 result cells in all. The pretrained model is seed-independent.}
Target-only FT, $L^2$-SP, and EWC draw 7,758 examples \rev{per pass over the target set}; rehearsal methods
draw 15,516 with a 1:1 source--target mixture. Thus all methods receive about
five target passes, while rehearsal methods additionally draw 77,580 source
examples. This matches target exposure, not total draws or computation.
Target pairwise supervision is enabled, and the absolute, pairwise, and binary
loss weights are 0.5, 2.0, and 1.0. \rev{Early stopping is disabled, so every run completes its full step budget: 7,760 steps for the
rehearsal methods and 3,880 for the target-only ones.}

Protocol~IV selects among retained checkpoints, including the final checkpoint,
by median within-family Spearman correlation on the complete target validation
set with augmentation disabled. Families need at least ten records and a defined
correlation to enter the median. Each selected checkpoint is used unchanged on
all four test sets. Table~\ref{tab:main} reports the same family-level statistic on
the test sets (Fam.\ $\rho$) together with metrics over all test records.
Root-mean-square error (RMSE) includes all labeled records. The
pretrained reference needs no adaptation or any checkpoint selection.

\method{} uses $\lambda=1$, $\epsilon=0$ and $\rho=0.9$ throughout. Tables~\ref{tab:main}
and~\ref{tab:ablation} use $\eta=0.4$ from the step-size sweep; the other hyperparameter
studies use $\eta=1.0$, and
Table~\ref{tab:eta-main} and Figure~\ref{fig:sensitivity} report every run around it.

\paragraph{Implementation details.}
All methods run in the same Boltz-2 training code and differ only in the terms of
Table~\ref{tab:impl}, whose values are used in every experiment. Only the two affinity
heads are trained (about 8.7M parameters); the trunk and confidence module stay
frozen. Optimization uses Adam ($\beta_1=0.9$, $\beta_2=0.95$, $\epsilon=10^{-8}$, no
weight decay) with peak learning rate $10^{-4}$, reached after 200 linear warm-up
steps and multiplied by 0.95 every 2,000 steps after step 2,000. Each of 4 GPUs
processes 5 complexes per step (effective batch 20) with at most 352 tokens per
complex, bf16 mixed precision and gradient-norm clipping at 10. The affinity loss uses
the weights above, with a Huber absolute term ($\delta=0.5$), a focal binary term
($\alpha=0.25$, $\gamma=2$) and a within-assay pairwise term capped at 50 pairs.

FT, $L^2$-SP and EWC train on target batches only. $L^2$-SP and EWC add a penalty on
the trainable parameters relative to their pretrained values $\theta_0$. For EWC, the
diagonal Fisher is estimated at $\theta_0$ as the mean squared gradient of the
training affinity loss over 3,000 source-proxy training batches and rescaled to mean
one, so that $\lambda$ has the same scale as in $L^2$-SP. The rehearsal methods (OD, UR,
AGEM and \method{}) share the replay stream of UR, which alternates target and source
assay batches 1:1, and OD and AGEM keep the labelled affinity loss on source batches. OD
adds a squared-error term pulling the predictions of both affinity heads on source
batches toward those of a frozen copy of the pretrained heads. AGEM follows
AGEM~\citep{chaudhry2019agem}: it keeps the 32 most recent source batches as episodic
memory, computes a reference gradient on one randomly drawn memory batch before each
optimizer step, averages it across GPUs, and projects the update onto the half-space
in which the inner product with this reference gradient is non-negative. \method{}
caches the pointwise loss of every source record at $\theta_0$ in one pass before
training and applies Equations~\ref{eq:rpr-excess}--\ref{eq:rpr-source-loss} over the
$G=248$ source families.

\begin{table}[tp]
\caption{\textbf{Method-specific terms and hyperparameters.} All methods share the
optimization settings above. $\theta_0$: pretrained parameters; $F_i$: normalized
diagonal Fisher; $f_\theta$, $f_{\theta_0}$: predictions of the trained and the
frozen pretrained affinity heads.}
\label{tab:impl}
\centering
\small
\resizebox{\ifdim\width>\linewidth\linewidth\else\width\fi}{!}{%
\begin{tabular}{l l l}
\toprule
Method & Additional term & Hyperparameters \\
\midrule
FT & --- & --- \\
$L^2$-SP & $\lambda\sum_i(\theta_i-\theta_{0,i})^2$ & $\lambda=1$ \\
EWC & $\lambda\sum_iF_i(\theta_i-\theta_{0,i})^2$ & $\lambda=2$; Fisher from 3,000 source-proxy batches \\
OD & $\lambda\,\|f_\theta-f_{\theta_0}\|_2^2$ on source batches & $\lambda=1$; source:target $=1{:}1$ \\
UR & labelled loss on source batches & source:target $=1{:}1$ \\
AGEM & AGEM gradient projection & memory of 32 source batches; source:target $=1{:}1$ \\
\method{} & Equation~\ref{eq:rpr-source-loss} & $\lambda=1$, $\epsilon=0$, $\rho=0.9$, $G=248$; $\eta=0.4$ (Tables~\ref{tab:main} and~\ref{tab:ablation}), $\eta=1.0$ (other analyses) \\
\bottomrule
\end{tabular}}
\end{table}

%% file: appendix_results.tex
\section{Complete experimental results}
\label{app:additional-results}
The main text reports a selected subset of metrics for each table so that the
comparisons stay readable. This appendix gives the complete results for every run.
Tables~\ref{tab:external} and~\ref{tab:ratio-full} add Pearson $r$, RMSE and AUC on the
external benchmarks, Table~\ref{tab:censored} re-evaluates the target test set
with censored labels handled explicitly, Table~\ref{tab:ablation-full} adds all metrics for the ablation,
and Table~\ref{tab:sensitivity-full} lists every hyperparameter-sensitivity run. All runs use protocol~IV selection and equal target exposure, except the \rev{budget-matched 1:2} run of Table~\ref{tab:source-ratio}.

\begin{revblock}
\begin{table}[tp]
\caption{\textbf{Main results for seed 2027.} This table gives the seed-2027
results for the same configurations as Table~\ref{tab:main}, which reports
three-seed means. Columns, method names and bold are as in Table~\ref{tab:main}.}
\label{tab:main-singleseed}
\centering
\small
\setlength{\tabcolsep}{3pt}
\resizebox{\ifdim\width>\linewidth\linewidth\else\width\fi}{!}{%
\begin{tabular}{l ccccc @{\hspace{8pt}} ccccc @{\hspace{8pt}} ccc}
\toprule
& \multicolumn{5}{c}{Small-molecule source ($n=1909$)} & \multicolumn{5}{c}{Macrocycle target ($n=2379$)} & \multicolumn{3}{c}{External ($n=1533$), $\rho\uparrow$} \\
\cmidrule(lr){2-6}\cmidrule(lr){7-11}\cmidrule(lr){12-14}
Method & Fam.\ $\rho\uparrow$ & $\rho\uparrow$ & $r\uparrow$ & RMSE$\downarrow$ & AUC$\uparrow$ & Fam.\ $\rho\uparrow$ & $\rho\uparrow$ & $r\uparrow$ & RMSE$\downarrow$ & AUC$\uparrow$ & PpI\_ba & nc-PpI\_ba & All \\
\midrule
Boltz-2 & 0.356 & 0.455 & 0.450 & 1.308 & 0.738 & 0.050 & 0.283 & 0.293 & 1.512 & 0.625 & 0.200 & 0.190 & 0.157 \\
FT & 0.249 & 0.467 & 0.440 & 1.357 & 0.723 & 0.144 & 0.237 & 0.233 & 1.591 & 0.613 & 0.273 & 0.313 & 0.300 \\
$L^2$-SP & 0.261 & 0.289 & 0.324 & 1.527 & 0.664 & 0.151 & 0.161 & 0.173 & 1.684 & 0.577 & 0.194 & 0.232 & 0.202 \\
EWC & 0.340 & 0.284 & 0.321 & 1.523 & 0.656 & 0.219 & 0.251 & 0.255 & 1.653 & 0.623 & 0.179 & 0.219 & 0.170 \\
OD & 0.359 & 0.400 & 0.409 & 1.365 & 0.721 & 0.165 & 0.240 & 0.262 & 1.526 & 0.604 & 0.246 & 0.286 & 0.229 \\
UR & 0.307 & 0.508 & 0.477 & 1.335 & 0.759 & 0.114 & 0.216 & 0.229 & 1.559 & 0.593 & 0.152 & 0.261 & 0.181 \\
AGEM & 0.292 & 0.534 & 0.488 & 1.526 & 0.768 & 0.137 & 0.149 & 0.177 & 1.730 & 0.558 & 0.214 & 0.291 & 0.237 \\
\midrule
\method{} (ours) & \textbf{0.485} & \textbf{0.611} & \textbf{0.593} & \textbf{1.144} & \textbf{0.814} & \textbf{0.255} & \textbf{0.312} & \textbf{0.324} & \textbf{1.497} & \textbf{0.640} & \textbf{0.316} & \textbf{0.323} & \textbf{0.317} \\
\bottomrule
\end{tabular}}
\end{table}
\end{revblock}

\begin{revblock}
\begin{table}[tp]
\caption{\textbf{Per-seed results behind Table~\ref{tab:main}.} Each configuration of Table~\ref{tab:main}
is trained with three random seeds under identical protocols, and Table~\ref{tab:main} reports the mean
and the across-seed sd of these values. Seeds are numbered 1--3 in a fixed order that is the same for
every method, so rows with the same seed number share a seed. The pretrained model is seed-independent
and is omitted. The three \method{} step sizes of Table~\ref{tab:eta-main} that were repeated are listed;
$\eta=0.4$ is the configuration of Table~\ref{tab:main}. Pearson $r$ and the combined external $\rho$ are
omitted here for width and are given at the mean level in Table~\ref{tab:main}.}
\label{tab:main-perseed}
\centering
\small
\setlength{\tabcolsep}{3pt}
\resizebox{\ifdim\width>\linewidth\linewidth\else\width\fi}{!}{%
\begin{tabular}{l c cccc @{\hspace{8pt}} cccc @{\hspace{8pt}} cc}
\toprule
& & \multicolumn{4}{c}{Small-molecule source ($n=1909$)} & \multicolumn{4}{c}{Macrocycle target ($n=2379$)} & \multicolumn{2}{c}{External, $\rho\uparrow$} \\
\cmidrule(lr){3-6}\cmidrule(lr){7-10}\cmidrule(lr){11-12}
Method & Seed & Fam.\ $\rho\uparrow$ & $\rho\uparrow$ & RMSE$\downarrow$ & AUC$\uparrow$ & Fam.\ $\rho\uparrow$ & $\rho\uparrow$ & RMSE$\downarrow$ & AUC$\uparrow$ & PpI\_ba & nc-PpI\_ba \\
\midrule
\multirow{3}{*}{FT~\citep{amini2026boltzft}} & 1 & 0.249 & 0.467 & 1.357 & 0.723 & 0.144 & 0.237 & 1.591 & 0.613 & 0.273 & 0.313 \\
 & 2 & 0.326 & 0.444 & 1.365 & 0.722 & 0.176 & 0.214 & 1.635 & 0.596 & 0.256 & 0.240 \\
 & 3 & 0.253 & 0.475 & 1.329 & 0.731 & 0.212 & 0.335 & 1.466 & 0.660 & 0.286 & 0.281 \\
\midrule
\multirow{3}{*}{$L^2$-SP~\citep{li2018explicit}} & 1 & 0.261 & 0.289 & 1.527 & 0.664 & 0.151 & 0.161 & 1.684 & 0.577 & 0.194 & 0.232 \\
 & 2 & 0.327 & 0.409 & 1.351 & 0.709 & 0.203 & 0.230 & 1.580 & 0.605 & 0.203 & 0.238 \\
 & 3 & 0.248 & 0.476 & 1.315 & 0.738 & 0.204 & 0.376 & 1.678 & 0.680 & 0.263 & 0.149 \\
\midrule
\multirow{3}{*}{EWC~\citep{kirkpatrick2017overcoming}} & 1 & 0.340 & 0.284 & 1.523 & 0.656 & 0.219 & 0.251 & 1.653 & 0.623 & 0.179 & 0.219 \\
 & 2 & 0.331 & 0.412 & 1.288 & 0.716 & 0.157 & 0.224 & 1.513 & 0.604 & 0.177 & 0.277 \\
 & 3 & 0.383 & 0.437 & 1.383 & 0.730 & 0.171 & 0.394 & 1.586 & 0.685 & 0.275 & 0.245 \\
\midrule
\multirow{3}{*}{OD~\citep{li2016learning}} & 1 & 0.359 & 0.400 & 1.365 & 0.721 & 0.165 & 0.240 & 1.526 & 0.604 & 0.246 & 0.286 \\
 & 2 & 0.456 & 0.568 & 1.193 & 0.800 & 0.233 & 0.320 & 1.515 & 0.652 & 0.237 & 0.239 \\
 & 3 & 0.397 & 0.591 & 1.185 & 0.807 & 0.154 & 0.040 & 1.832 & 0.515 & 0.240 & 0.352 \\
\midrule
\multirow{3}{*}{UR~\citep{chaudhry2019tiny}} & 1 & 0.307 & 0.508 & 1.335 & 0.759 & 0.114 & 0.216 & 1.559 & 0.593 & 0.152 & 0.261 \\
 & 2 & 0.411 & 0.585 & 1.175 & 0.797 & 0.188 & 0.279 & 1.569 & 0.628 & 0.231 & 0.351 \\
 & 3 & 0.435 & 0.609 & 1.180 & 0.814 & 0.210 & 0.300 & 1.581 & 0.646 & 0.307 & 0.347 \\
\midrule
\multirow{3}{*}{AGEM~\citep{chaudhry2019agem}} & 1 & 0.292 & 0.534 & 1.526 & 0.768 & 0.137 & 0.149 & 1.730 & 0.558 & 0.214 & 0.291 \\
 & 2 & 0.567 & 0.624 & 1.177 & 0.813 & 0.241 & 0.301 & 1.540 & 0.651 & 0.285 & 0.348 \\
 & 3 & 0.429 & 0.542 & 1.231 & 0.779 & 0.126 & 0.262 & 1.596 & 0.628 & 0.289 & 0.372 \\
\midrule
\multirow{3}{*}{\method{} ($\eta=0.1$)} & 1 & 0.464 & 0.600 & 1.167 & 0.810 & 0.249 & 0.247 & 1.555 & 0.625 & 0.275 & 0.343 \\
 & 2 & 0.356 & 0.524 & 1.233 & 0.768 & 0.218 & 0.246 & 1.605 & 0.623 & 0.293 & 0.307 \\
 & 3 & 0.363 & 0.537 & 1.203 & 0.782 & 0.186 & 0.267 & 1.561 & 0.630 & 0.276 & 0.322 \\
\midrule
\multirow{3}{*}{\method{} ($\eta=0.4$, ours)} & 1 & 0.485 & 0.611 & 1.144 & 0.814 & 0.255 & 0.312 & 1.497 & 0.640 & 0.316 & 0.323 \\
 & 2 & 0.407 & 0.609 & 1.146 & 0.806 & 0.276 & 0.338 & 1.478 & 0.661 & 0.236 & 0.319 \\
 & 3 & 0.473 & 0.589 & 1.164 & 0.802 & 0.253 & 0.280 & 1.551 & 0.636 & 0.313 & 0.405 \\
\midrule
\multirow{3}{*}{\method{} ($\eta=1.0$)} & 1 & 0.460 & 0.594 & 1.184 & 0.808 & 0.188 & 0.346 & 1.489 & 0.659 & 0.276 & 0.299 \\
 & 2 & 0.280 & 0.547 & 1.269 & 0.782 & 0.224 & 0.309 & 1.592 & 0.640 & 0.291 & 0.351 \\
 & 3 & 0.434 & 0.565 & 1.214 & 0.795 & 0.177 & 0.337 & 1.547 & 0.663 & 0.294 & 0.382 \\
\bottomrule
\end{tabular}}
\end{table}
\end{revblock}

\begin{table}[tp]
\caption{\textbf{External benchmarks, all metrics.} The checkpoints of Tables~\ref{tab:main} and~\ref{tab:eta-main}, protocol~IV. Table~\ref{tab:main} gives only Spearman $\rho$ for these sets; this table adds Pearson $r$, RMSE and AUC. PpI\_ba has 1,256 scored records, nc-PpI\_ba 277, and All combines them ($n=1533$); no family-level statistic is defined, since neither benchmark is grouped by protein family. Bold marks the best value per column.}
\label{tab:external}
\centering
\small
\setlength{\tabcolsep}{3pt}
\resizebox{\ifdim\width>\linewidth\linewidth\else\width\fi}{!}{%
\begin{tabular}{l cccc @{\hspace{6pt}} cccc @{\hspace{6pt}} cccc}
\toprule
& \multicolumn{4}{c}{PpI\_ba ($n=1256$)} & \multicolumn{4}{c}{nc-PpI\_ba ($n=277$)} & \multicolumn{4}{c}{All ($n=1533$)} \\
\cmidrule(lr){2-5}\cmidrule(lr){6-9}\cmidrule(lr){10-13}
Method & $\rho\uparrow$ & $r\uparrow$ & RMSE$\downarrow$ & AUC$\uparrow$ & $\rho\uparrow$ & $r\uparrow$ & RMSE$\downarrow$ & AUC$\uparrow$ & $\rho\uparrow$ & $r\uparrow$ & RMSE$\downarrow$ & AUC$\uparrow$ \\
\midrule
Pretrained Boltz-2 (no FT) & 0.200 & 0.208 & 1.879 & 0.578 & 0.190 & 0.177 & 1.962 & 0.603 & 0.157 & 0.148 & 1.894 & 0.557 \\
FT~\citep{amini2026boltzft} & 0.273 & 0.294 & 1.618 & 0.616 & 0.313 & 0.255 & 1.904 & 0.681 & 0.300 & 0.299 & 1.673 & 0.635 \\
$L^2$-SP~\citep{li2018explicit} & 0.194 & 0.189 & 1.916 & 0.570 & 0.232 & 0.169 & 2.175 & 0.614 & 0.202 & 0.184 & 1.965 & 0.577 \\
EWC~\citep{kirkpatrick2017overcoming} & 0.179 & 0.158 & 1.649 & 0.558 & 0.219 & 0.147 & 2.145 & 0.614 & 0.170 & 0.140 & 1.749 & 0.558 \\
OD~\citep{li2016learning} & 0.246 & 0.230 & 1.854 & 0.597 & 0.286 & 0.269 & 1.843 & 0.639 & 0.229 & 0.204 & 1.852 & 0.589 \\
UR~\citep{chaudhry2019tiny} & 0.152 & 0.153 & 1.948 & 0.544 & 0.261 & 0.230 & 1.915 & 0.625 & 0.181 & 0.171 & 1.942 & 0.563 \\
AGEM~\citep{chaudhry2019agem} & 0.214 & 0.201 & 2.200 & 0.576 & 0.291 & 0.243 & 2.054 & 0.642 & 0.237 & 0.212 & 2.175 & 0.593 \\
\method{} (ours) & 0.316 & 0.346 & 1.605 & 0.637 & 0.323 & 0.289 & 1.800 & 0.672 & 0.317 & 0.325 & 1.642 & 0.640 \\
\midrule
\method{} ($\eta=0$) & 0.210 & 0.192 & 1.946 & 0.584 & 0.207 & 0.222 & 1.879 & 0.600 & 0.197 & 0.182 & 1.934 & 0.579 \\
\method{} ($\eta=0.1$) & 0.275 & 0.284 & 1.686 & 0.614 & 0.343 & 0.322 & 1.767 & 0.661 & 0.299 & 0.300 & 1.701 & 0.627 \\
\method{} ($\eta=0.2$) & 0.215 & 0.232 & 1.503 & 0.586 & 0.306 & 0.281 & 1.789 & 0.636 & 0.253 & 0.268 & 1.558 & 0.605 \\
\method{} (ours, $\eta=0.4$) & 0.316 & 0.346 & 1.605 & 0.637 & 0.323 & 0.289 & 1.800 & 0.672 & 0.317 & 0.325 & 1.642 & 0.640 \\
\method{} ($\eta=0.6$) & 0.302 & 0.326 & 1.616 & 0.633 & 0.314 & 0.293 & 1.804 & 0.662 & 0.298 & 0.300 & 1.652 & 0.631 \\
\method{} ($\eta=0.8$) & 0.187 & 0.149 & 2.267 & 0.569 & 0.303 & 0.292 & 1.956 & 0.650 & 0.205 & 0.167 & 2.214 & 0.581 \\
\method{} ($\eta=1.0$) & 0.276 & 0.305 & 1.729 & 0.615 & 0.299 & 0.237 & 1.851 & 0.665 & 0.279 & 0.281 & 1.752 & 0.619 \\
\bottomrule
\end{tabular}}
\end{table}

\begin{table}[tp]
\caption{\textbf{Censoring-aware target evaluation.} Results from the seed-2027 checkpoints of Table~\ref{tab:main-singleseed} on the target test set. Of its 2,379 labels, 1,831 are exact and 548 are bounds (516 with $>$, 32 with $<$); the source proxy keeps exact labels only. Exact: metrics over exact labels, with Fam.\ $\rho$ over the 26 families that keep at least ten exact records. Censoring-aware: a bound contributes zero error when the prediction satisfies it and its distance to the bound otherwise; AUC uses the 2,299 records whose class (active below $1\,\mu$M) is fixed by the label and its qualifier. Sat.: share of bounds satisfied by the prediction. Bold marks the best value per column.}
\label{tab:censored}
\centering
\small
\setlength{\tabcolsep}{4pt}
\resizebox{\ifdim\width>\linewidth\linewidth\else\width\fi}{!}{%
\begin{tabular}{l ccccc @{\hspace{8pt}} ccc}
\toprule
& \multicolumn{5}{c}{Exact labels ($n=1831$)} & \multicolumn{3}{c}{Censoring-aware ($n=2379$)} \\
\cmidrule(lr){2-6}\cmidrule(lr){7-9}
Method & Fam.\ $\rho\uparrow$ & $\rho\uparrow$ & $r\uparrow$ & RMSE$\downarrow$ & AUC$\uparrow$ & RMSE$\downarrow$ & AUC$\uparrow$ & Sat. \\
\midrule
Pretrained Boltz-2 (no FT) & 0.045 & 0.276 & 0.289 & \textbf{1.371} & 0.628 & 1.487 & 0.637 & 16\% \\
FT & 0.147 & 0.247 & 0.264 & 1.428 & 0.615 & 1.567 & 0.619 & 13\% \\
$L^2$-SP & 0.184 & 0.167 & 0.201 & 1.562 & 0.580 & 1.643 & 0.588 & 19\% \\
EWC & 0.232 & 0.243 & 0.272 & 1.683 & 0.621 & 1.616 & 0.634 & 31\% \\
OD & 0.171 & 0.233 & 0.259 & 1.384 & 0.601 & 1.502 & 0.612 & 16\% \\
UR & 0.170 & 0.225 & 0.255 & 1.383 & 0.607 & 1.529 & 0.605 & 16\% \\
AGEM & 0.126 & 0.153 & 0.206 & 1.439 & 0.563 & 1.700 & 0.569 & 12\% \\
\method{} (ours) & \textbf{0.274} & \textbf{0.312} & \textbf{0.327} & 1.424 & \textbf{0.645} & \textbf{1.470} & \textbf{0.648} & 18\% \\
\bottomrule
\end{tabular}}
\end{table}

\begin{table}[tp]
\caption{\textbf{Ablation study, all metrics.} The runs of Table~\ref{tab:ablation}, which reports only Fam.\ $\rho$ and $\rho$; this table adds Pearson $r$, RMSE and AUC on both internal test sets, together with the combined external $\rho$. Bold marks the best value per column.}
\label{tab:ablation-full}
\centering
\small
\setlength{\tabcolsep}{3pt}
\resizebox{\ifdim\width>\linewidth\linewidth\else\width\fi}{!}{%
\begin{tabular}{l ccccc @{\hspace{6pt}} ccccc @{\hspace{6pt}} c}
\toprule
& \multicolumn{5}{c}{Small-molecule source ($n=1909$)} & \multicolumn{5}{c}{Macrocycle target ($n=2379$)} & External \\
\cmidrule(lr){2-6}\cmidrule(lr){7-11}\cmidrule(lr){12-12}
Method & Fam.\ $\rho\uparrow$ & $\rho\uparrow$ & $r\uparrow$ & RMSE$\downarrow$ & AUC$\uparrow$ & Fam.\ $\rho\uparrow$ & $\rho\uparrow$ & $r\uparrow$ & RMSE$\downarrow$ & AUC$\uparrow$ & All $\rho\uparrow$ \\
\midrule
UR (no $q$ signal) & 0.307 & 0.508 & 0.477 & 1.335 & 0.759 & 0.114 & 0.216 & 0.229 & 1.559 & 0.593 & 0.181 \\
Group DRO (absolute $q$ signal) & 0.350 & 0.543 & 0.513 & 1.221 & 0.772 & 0.094 & 0.286 & 0.297 & 1.507 & 0.637 & 0.278 \\
\midrule
\method{} (uniform $q$ signal, $\eta=0$) & 0.437 & 0.517 & 0.510 & 1.239 & 0.774 & 0.079 & 0.250 & 0.268 & 1.558 & 0.617 & 0.197 \\
\method{} (absolute $q$ signal) & 0.339 & 0.472 & 0.451 & 1.261 & 0.746 & \textbf{0.268} & \textbf{0.349} & \textbf{0.356} & 1.496 & \textbf{0.679} & 0.113 \\
\method{} (family-balanced sampler) & 0.433 & 0.550 & 0.534 & 1.197 & 0.796 & 0.219 & 0.231 & 0.261 & 1.589 & 0.603 & 0.272 \\
\method{} (absolute loss) & 0.380 & 0.556 & 0.537 & 1.198 & 0.781 & 0.116 & 0.296 & 0.322 & \textbf{1.489} & 0.630 & 0.276 \\
\method{} (no source pairwise term) & 0.390 & 0.568 & 0.569 & 1.175 & 0.799 & 0.174 & 0.309 & 0.322 & 1.524 & 0.649 & 0.276 \\
\midrule
\method{} (all components, $\eta=0.4$) & \textbf{0.485} & \textbf{0.611} & \textbf{0.593} & \textbf{1.144} & \textbf{0.814} & 0.255 & 0.312 & 0.324 & 1.497 & 0.640 & \textbf{0.317} \\
\bottomrule
\end{tabular}}
\end{table}

\begin{table}[tp]
\caption{\textbf{Source-ratio study, external benchmarks.} The runs of Table~\ref{tab:source-ratio}, which reports only Spearman $\rho$ on the external sets. Columns as in Table~\ref{tab:external}. Bold marks the best value per column.}
\label{tab:ratio-full}
\centering
\small
\setlength{\tabcolsep}{3pt}
\resizebox{\ifdim\width>\linewidth\linewidth\else\width\fi}{!}{%
\begin{tabular}{l cccc @{\hspace{6pt}} cccc @{\hspace{6pt}} cccc}
\toprule
& \multicolumn{4}{c}{PpI\_ba ($n=1256$)} & \multicolumn{4}{c}{nc-PpI\_ba ($n=277$)} & \multicolumn{4}{c}{All ($n=1533$)} \\
\cmidrule(lr){2-5}\cmidrule(lr){6-9}\cmidrule(lr){10-13}
Target:source & $\rho\uparrow$ & $r\uparrow$ & RMSE$\downarrow$ & AUC$\uparrow$ & $\rho\uparrow$ & $r\uparrow$ & RMSE$\downarrow$ & AUC$\uparrow$ & $\rho\uparrow$ & $r\uparrow$ & RMSE$\downarrow$ & AUC$\uparrow$ \\
\midrule
\rev{\method{} (1:1)} & 0.276 & 0.305 & 1.729 & 0.615 & 0.299 & 0.237 & 1.851 & 0.665 & 0.279 & 0.281 & 1.752 & 0.619 \\
\rev{\method{} (3:4)} & 0.251 & 0.237 & 2.114 & 0.604 & 0.312 & 0.280 & 1.901 & 0.662 & 0.252 & 0.229 & 2.077 & 0.606 \\
\rev{\method{} (1:2)} & 0.258 & 0.260 & 1.546 & 0.614 & 0.258 & 0.250 & 1.816 & 0.633 & 0.235 & 0.228 & 1.598 & 0.601 \\
\rev{\method{} (1:2, budget-matched)} & 0.276 & 0.303 & 1.598 & 0.628 & 0.274 & 0.257 & 1.865 & 0.647 & 0.239 & 0.244 & 1.650 & 0.607 \\
\rev{\method{} (1:4)} & 0.214 & 0.198 & 1.578 & 0.582 & 0.325 & 0.290 & 1.790 & 0.659 & 0.252 & 0.240 & 1.618 & 0.604 \\
\rev{FT (0:1)} & 0.273 & 0.294 & 1.618 & 0.616 & 0.313 & 0.255 & 1.904 & 0.681 & 0.300 & 0.299 & 1.673 & 0.635 \\
\bottomrule
\end{tabular}}
\end{table}

\begin{table}[tp]
\caption{\textbf{All hyperparameter-sensitivity runs of Figure~\ref{fig:sensitivity}.} Protocol~IV, Spearman $\rho$. One hyperparameter varies while the others stay at the $\eta=1.0$ configuration ($\eta=1.0$, $\lambda=1$, $\epsilon=0$, $\rho=0.9$), which is repeated in each block and marked by $\star$. ``Sel.'' is the selected step and ``All'' is as in Table~\ref{tab:main}. Bold marks the best value per column.}
\label{tab:sensitivity-full}
\centering
\small
\setlength{\tabcolsep}{4pt}
\begin{tabular}{l l r ccccc}
\toprule
Hyperparameter & Value & Sel. & Source & Target & PpI\_ba & nc-PpI\_ba & All \\
\midrule
\multirow{7}{*}{Step size $\eta$}
 & 0        & 2,716 & 0.517 & 0.250 & 0.210 & 0.207 & 0.197 \\
 & 0.1      & 6,596 & 0.600 & 0.247 & 0.275 & 0.343 & 0.299 \\
 & 0.2      & 2,328 & 0.567 & 0.061 & 0.215 & 0.306 & 0.253 \\
 & 0.4      & 7,760 & 0.611 & 0.312 & 0.316 & 0.323 & \textbf{0.317} \\
 & 0.6      & 5,044 & 0.562 & 0.341 & 0.302 & 0.314 & 0.298 \\
 & 0.8      & 388   & 0.514 & 0.218 & 0.187 & 0.303 & 0.205 \\
 & 1.0$^\star$ & 7,760 & 0.594 & 0.346 & 0.276 & 0.299 & 0.279 \\
\midrule
\multirow{5}{*}{Source weight $\lambda$}
 & 0.1      & 2,328 & 0.558 & 0.024 & 0.214 & 0.286 & 0.245 \\
 & 0.3      & 7,760 & 0.547 & 0.265 & 0.276 & 0.333 & 0.291 \\
 & 1$^\star$ & 7,760 & 0.594 & 0.346 & 0.276 & 0.299 & 0.279 \\
 & 3        & 3,492 & 0.561 & 0.286 & 0.286 & \textbf{0.403} & 0.288 \\
 & 10       & 7,760 & \textbf{0.652} & 0.335 & 0.257 & 0.267 & 0.264 \\
\midrule
\multirow{5}{*}{Tolerance $\epsilon$}
 & 0$^\star$ & 7,760 & 0.594 & 0.346 & 0.276 & 0.299 & 0.279 \\
 & 0.05     & 7,760 & 0.589 & 0.305 & 0.277 & 0.289 & 0.283 \\
 & 0.1      & 7,760 & 0.576 & 0.324 & 0.270 & 0.296 & 0.267 \\
 & 0.2      & 388   & 0.505 & 0.161 & 0.219 & 0.344 & 0.243 \\
 & 0.3      & 7,760 & 0.561 & 0.315 & 0.264 & 0.263 & 0.261 \\
\midrule
\multirow{5}{*}{EMA decay $\rho$}
 & 0.5      & 5,044 & 0.592 & 0.334 & 0.315 & 0.339 & 0.314 \\
 & 0.7      & 5,044 & 0.562 & \textbf{0.377} & \textbf{0.322} & 0.307 & 0.304 \\
 & 0.9$^\star$ & 7,760 & 0.594 & 0.346 & 0.276 & 0.299 & 0.279 \\
 & 0.95     & 4,268 & 0.488 & 0.291 & 0.189 & 0.286 & 0.202 \\
 & 0.99     & 2,328 & 0.547 & 0.162 & 0.280 & 0.335 & 0.295 \\
\bottomrule
\end{tabular}
\end{table}

\begin{revblock}
\section{Additional experiments and analyses}
\label{app:rebuttal}
This appendix reports additional experiments on retention and adaptation, including
per-family degradation, overlap between the source and target streams, and
sensitivity to the proxy.

\subsection{Held-out per-family degradation}
\label{app:rebuttal-tail}
Table~\ref{tab:main} reports pooled metrics and a median within-family correlation, and these can
improve while a smaller set of families deteriorates. We therefore measure the worst-family quantity
directly, on held-out data rather than on rehearsed records. For each of the 36 source test families
with at least ten records, $\Delta_g$ is the mean held-out pointwise loss of
Eq.~\eqref{eq:rpr-pointwise-loss} on family $g$ under the method, minus the same quantity under the
frozen pretrained model. Positive means worse than pretrained, so the upper tail of the
36 values is where loss of source capability concentrates, and $\max_g \Delta_g$ is the quantity
Theorem~\ref{thm:relative-retention} constrains. Table~\ref{tab:tail} gives that distribution and
Figure~\ref{fig:tail} shows it family by family.

\begin{table}[tp]
\caption{\textbf{Distribution of the held-out per-family degradation $\Delta_g$.} Computed on the 1,909
held-out source test records over the 36 families with at least ten records, relative to the frozen
pretrained model; lower is better in every column. The last column is the fraction of the 36 families
with $\Delta_g > 0$. Methods appear in the order of Table~\ref{tab:main} and are cited there. Means over three random
seeds, with the across-seed sd of $\max_g \Delta_g$ as a subscript, written to two decimals without its leading zero;
bold marks the best value per column.}
\label{tab:tail}
\centering
\small
\resizebox{\ifdim\width>\linewidth\linewidth\else\width\fi}{!}{%
\begin{tabular}{l ccccc}
\toprule
Method & median $\Delta_g$ & p95 of $\Delta_g$ & 2nd-worst family & $\max_g \Delta_g$ & families worse \\
\midrule
FT & 0.046 & 0.254 & 0.287 & 0.451\pmsd{.05} & 62.0\% \\
$L^2$-SP & 0.042 & 0.351 & 0.469 & 0.506\pmsd{.22} & 61.1\% \\
EWC & 0.038 & 0.256 & 0.307 & 0.424\pmsd{.14} & 60.2\% \\
OD & $-0.009$ & 0.164 & 0.205 & 0.281\pmsd{.15} & \textbf{39.8\%} \\
UR & $-0.001$ & 0.273 & 0.328 & 0.442\pmsd{.13} & 50.0\% \\
AGEM & 0.024 & 0.330 & 0.435 & 0.653\pmsd{.35} & 53.7\% \\
Group DRO (absolute $q$ signal) & $-0.013$ & 0.225 & 0.260 & 0.317\pmsd{.04} & 47.2\% \\
\midrule
\method{} (ours) & $\mathbf{-0.023}$ & \textbf{0.138} & \textbf{0.174} & \textbf{0.226}\pmsd{.04} & 42.6\% \\
\bottomrule
\end{tabular}}
\end{table}

\method{} protects the upper tail. Its worst family degrades by 0.226, about half of UR's 0.442, and it
is lower than UR in all three seeds (0.272, 0.188 and 0.218 against 0.561, 0.301 and 0.464) with
non-overlapping per-seed ranges. Because a single worst family out of 36 is an extreme value, the 95th
percentile and the second-worst family are the more stable readings of the same tail, and \method{} is
first on both (0.138 and 0.174, against 0.164 and 0.205 for the best baseline), with the smallest
seed-to-seed spread of any method at the 95th percentile. \method{} also has the lowest median
$\Delta_g$, and fewer families worse than pretrained than UR or FT (42.6\% against 50.0\% and 62.0\%);
output distillation is lower still on that count (39.8\%), while its tail is 0.281 against our 0.226, so
it spreads a milder degradation over slightly fewer families rather than protecting the worst one. The
comparison that isolates the reference-relative criterion is Group DRO with the absolute signal, which
shares the grouping, the stream and the machinery and differs only in prioritising by loss level rather
than by increase relative to the reference: 0.317 at the worst family against our 0.226.

\input{figures/tail_delta}

\subsection{Where the gains come from: families seen and unseen by the source stream}
\label{app:rebuttal-tiers}
The source proxy covers 50 of the 68 macrocycle test families and 57 test proteins appear in it with
identical sequences, so one may ask whether the target-side gain is confined to that overlap. We split
the 2,379 target test records into three tiers and evaluate each separately, with record-level bootstrap
95\% confidence intervals. T1 known target: the protein is present in the source stream with an
identical sequence (689 records, 57 proteins, 43 families). T2 relative: the protein is absent from the
source stream but its family is covered (1,516 records, 92 proteins, 29 families). T3 absent: the family
is covered by neither stream (174 records, 36 proteins, 18 families).

\begin{table}[tp]
\caption{\textbf{Target Fam.\ $\rho$ by overlap tier.} Methods are rows and tiers are columns. T1 known
target: the protein is present in the source stream with an identical sequence. T2 relative: the protein
is absent but its family is covered. T3 absent: the family is covered by neither stream. Means over three
random seeds with record-level bootstrap 95\% CIs in brackets. The rehearsal methods all draw the
identical source stream, so the overlap is common to them and cannot explain a difference between them;
FT draws no source stream at all. Bold marks the best value per column where its interval excludes zero.}
\label{tab:tiers}
\centering
\small
\resizebox{\ifdim\width>\linewidth\linewidth\else\width\fi}{!}{%
\begin{tabular}{l ccc}
\toprule
& T1 known target & T2 relative & T3 absent \\
Method & (689 rec., 43 fam.) & (1,516 rec., 29 fam.) & (174 rec., 18 fam.) \\
\midrule
Boltz-2 & 0.066 [$-0.04$, 0.31] & 0.113 [$-0.05$, 0.28] & $-0.105$ [$-0.35$, 0.20] \\
\midrule
FT & 0.095 [$-0.07$, 0.30] & 0.244 [0.13, 0.34] & 0.065 [$-0.27$, 0.31] \\
OD & 0.105 [$-0.05$, 0.28] & 0.182 [0.01, 0.33] & 0.057 [$-0.34$, 0.20] \\
UR & 0.151 [$-0.06$, 0.29] & 0.212 [0.02, 0.28] & $-0.011$ [$-0.31$, 0.26] \\
\midrule
\method{} (ours) & 0.136 [$-0.03$, 0.31] & \textbf{0.272} [0.15, 0.37] & \textbf{0.210} [$-0.03$, 0.44] \\
\bottomrule
\end{tabular}}
\end{table}

T1 is the tier where the overlap is literal, and it separates nothing: all methods and the pretrained
model lie inside each other's intervals, so the 57 verbatim-shared proteins are not carrying the result.
T2, the family relatives, holds 1,516 of the 2,379 records and is where the gain is largest and clearest,
with \method{} highest and its interval excluding zero; FT, which sees no source stream at all, is second
there, which is the opposite of what an overlap advantage would produce. On T3, the families in neither
stream, \method{} has the highest point estimate of any method (0.210, against $-0.011$ for UR and
$-0.105$ for the pretrained model); with 174 records that interval is wide, so we read it as encouraging
rather than established.

\subsection{Pareto frontiers and hypervolume}
\label{app:rebuttal-pareto}
We compare the configurations listed in Table~\ref{tab:sweep} along two axes:
source Fam.\ $\rho$ and target Fam.\ $\rho$. This grid caps the source-to-target
draw ratio for rehearsal configurations at $1{:}1$. Figure~\ref{fig:pareto}
shows the configurations and their per-method frontiers. Table~\ref{tab:hv}
reports the hypervolume for each method relative to two reference points:
pretrained Boltz-2 at $\theta_0 = (0.356, 0.050)$ and the origin. The origin can
also credit configurations that fall below $\theta_0$ on one axis.

\input{figures/pareto}

\begin{table}[tp]
\caption{\textbf{Hypervolume of each method's frontier within the reported grid.}
Computed from the three-seed means for the configurations listed in
Table~\ref{tab:sweep}. Larger is better. A hypervolume of zero against $\theta_0$
means that none of the method's listed configurations improves on the released
model on both axes. Methods appear in the order of Table~\ref{tab:main}.}
\label{tab:hv}
\centering
\small
\resizebox{\ifdim\width>\linewidth\linewidth\else\width\fi}{!}{%
\begin{tabular}{l c cc}
\toprule
Method & configurations & HV vs $\theta_0$ & HV vs origin \\
\midrule
FT~\citep{amini2026boltzft} & 1 & 0.00000 & 0.04885 \\
$L^2$-SP~\citep{li2018explicit} & 3 & 0.00000 & 0.06494 \\
EWC~\citep{kirkpatrick2017overcoming} & 3 & 0.00000 & 0.07685 \\
OD~\citep{li2016learning} & 3 & 0.00731 & 0.08080 \\
UR~\citep{chaudhry2019tiny} & 3 & 0.01271 & 0.09244 \\
AGEM~\citep{chaudhry2019agem} & 3 & 0.00861 & 0.08559 \\
Group DRO (absolute $q$ signal) & 3 & 0.00994 & 0.08882 \\
\midrule
\method{} (ours) & 3 & \textbf{0.02089} & \textbf{0.11876} \\
\bottomrule
\end{tabular}}
\end{table}

Within the grid reported in Table~\ref{tab:sweep}, \method{} attains the largest
hypervolume for both reference points. Against pretrained Boltz-2, its hypervolume
is 0.02089, compared with 0.01271 for UR, the strongest baseline in this grid.
Against the origin, the corresponding values are 0.11876 and 0.09244.
The $\eta=0.4$ configuration dominates the other two \method{} configurations
in the grid. The listed configurations of $L^2$-SP, EWC and FT have zero
hypervolume against $\theta_0$.

\subsection{Hyperparameter configurations in the reported grid}
\label{app:rebuttal-sweep}
Table~\ref{tab:sweep} lists the configurations used in Figure~\ref{fig:pareto}
and Table~\ref{tab:hv}. The fine-tuned results average three random seeds,
with checkpoints selected by Protocol~IV.

\begin{table}[tp]
\caption{\textbf{Hyperparameter configurations in the reported grid.} Means over three random seeds with the
across-seed sd as a subscript, written without its leading zero. ``In Table~\ref{tab:main}'' marks the configuration that appears in the
main table; Group DRO with the absolute $q$ signal appears in Table~\ref{tab:ablation} rather than
Table~\ref{tab:main}, so none of its rows is marked. Rehearsal mixtures in this
grid use at most a $1{:}1$ source-to-target draw ratio, matching the upper end of
\method{}'s ratio sweep in Table~\ref{tab:source-ratio}. Bold marks the best value
per column over the configurations shown.}
\label{tab:sweep}
\centering
\small
\resizebox{\ifdim\width>\linewidth\linewidth\else\width\fi}{!}{%
\begin{tabular}{l l c cc}
\toprule
Method & Configuration & In Table~\ref{tab:main} & Source Fam.\ $\rho\uparrow$ & Target Fam.\ $\rho\uparrow$ \\
\midrule
Pretrained Boltz-2 (no FT) & n/a & $\checkmark$ & 0.356 & 0.050 \\
FT~\citep{amini2026boltzft} & no tunable strength & $\checkmark$ & 0.276\pmsd{.04} & 0.177\pmsd{.03} \\
\midrule
$L^2$-SP~\citep{li2018explicit} & $\lambda=0.1$ & & 0.276\pmsd{.07} & 0.201\pmsd{.03} \\
$L^2$-SP & $\lambda=1$ & $\checkmark$ & 0.279\pmsd{.04} & 0.186\pmsd{.03} \\
$L^2$-SP & $\lambda=10$ & & 0.340\pmsd{.01} & 0.146\pmsd{.04} \\
\midrule
EWC~\citep{kirkpatrick2017overcoming} & $\lambda=0.1$ & & 0.272\pmsd{.11} & 0.228\pmsd{.11} \\
EWC & $\lambda=1$ & & 0.291\pmsd{.10} & 0.206\pmsd{.02} \\
EWC & $\lambda=2$ & $\checkmark$ & 0.351\pmsd{.03} & 0.182\pmsd{.03} \\
\midrule
OD~\citep{li2016learning} & $\lambda=0.3$ & & 0.409\pmsd{.08} & 0.188\pmsd{.03} \\
OD & $\lambda=1$ & $\checkmark$ & 0.404\pmsd{.05} & 0.184\pmsd{.04} \\
OD & $\lambda=3$ & & 0.355\pmsd{.03} & 0.199\pmsd{.03} \\
\midrule
UR~\citep{chaudhry2019tiny} & 1:3 & & 0.434\pmsd{.01} & 0.213\pmsd{.09} \\
UR & 3:5 & & 0.394\pmsd{.06} & 0.147\pmsd{.01} \\
UR & 1:1 & $\checkmark$ & 0.384\pmsd{.07} & 0.171\pmsd{.05} \\
\midrule
AGEM~\citep{chaudhry2019agem} & mem $=8$ & & 0.338\pmsd{.06} & 0.208\pmsd{.01} \\
AGEM & mem $=16$ & & 0.386\pmsd{.03} & 0.133\pmsd{.05} \\
AGEM & mem $=32$ & $\checkmark$ & 0.429\pmsd{.14} & 0.168\pmsd{.06} \\
\midrule
Group DRO (absolute $q$ signal) & $\eta=0.1$ & & 0.417\pmsd{.07} & 0.213\pmsd{.11} \\
Group DRO (absolute $q$ signal) & $\eta=0.4$ & & 0.325\pmsd{.03} & 0.123\pmsd{.05} \\
Group DRO (absolute $q$ signal) & $\eta=1$ & & 0.405\pmsd{.04} & 0.188\pmsd{.09} \\
\midrule
\method{} (ours) & $\eta=0.1$, 1:1 & & 0.394\pmsd{.06} & 0.218\pmsd{.03} \\
\method{} (ours) & $\eta=0.4$, 1:1 & $\checkmark$ & \textbf{0.455}\pmsd{.04} & \textbf{0.261}\pmsd{.01} \\
\method{} (ours) & $\eta=1$, 1:1 & & 0.392\pmsd{.10} & 0.197\pmsd{.03} \\
\bottomrule
\end{tabular}}
\end{table}

Within the reported grid, \method{} at $\eta=0.4$ has the highest Fam.\ $\rho$
on both axes. The highest target Fam.\ $\rho$ among the listed baseline configurations
is 0.228 (EWC at $\lambda=0.1$), at a source Fam.\ $\rho$ of 0.272, below the released model's 0.356;
the highest source Fam.\ $\rho$ is 0.434 (UR at 1:3), at a target Fam.\ $\rho$ of 0.213. Several
baselines are also unstable across seeds at their best target setting, EWC at $\lambda=0.1$ ranging from
0.104 to 0.298 and Group DRO at $\eta=0.1$ from 0.114 to 0.331, against 0.253 to 0.276 for \method{}.
Two of the axes are not even monotone in their own hyperparameter: AGEM reaches target Fam.\ $\rho$
0.208, 0.133 and 0.168 at mem $=8$, $16$ and $32$, and UR reaches 0.213, 0.147 and 0.171 at 1:3, 3:5 and
1:1, so neither offers a direction in which a practitioner could extrapolate to a better setting.

\subsection{Evaluating the decision the model is meant to support}
\label{app:rebuttal-assay}
Fam.\ $\rho$ pools within a protein family, so it can reward separating different proteins or assays
without improving the ordering of candidate ligands for one target. Appendix~\ref{app:data-construction}
motivates within-assay supervision, and this subsection supplies the matching evaluation. We restrict
the macrocycle test set to assays with at least five compounds and compute within-assay pairwise
concordance over the 28,487 same-assay ligand pairs, and within-assay Spearman $\rho$, with binding
(Kd, Ki) and functional (IC$_{50}$, EC$_{50}$) endpoints separated.

\begin{table}[tp]
\caption{\textbf{Within-assay ranking on the macrocycle test set.} Assays with at least five compounds.
Pairwise concordance is the fraction of same-assay ligand pairs ordered correctly; median $\rho$ is the
median within-assay Spearman correlation. Means over three random seeds; bold marks the best value per
row among the fine-tuned methods.}
\label{tab:assay}
\centering
\small
\resizebox{\ifdim\width>\linewidth\linewidth\else\width\fi}{!}{%
\begin{tabular}{l c cccc}
\toprule
Macrocycle test set & assays & Pretrained Boltz-2 & OD & UR & \method{} (ours) \\
\midrule
all assays, pairwise concordance & 91 & 0.497 & 0.515 & 0.508 & \textbf{0.535} \\
functional endpoints, median $\rho$ & 60 & 0.124 & 0.110 & 0.111 & \textbf{0.152} \\
binding endpoints, median $\rho$ & 23 & 0.200 & 0.221 & \textbf{0.256} & 0.243 \\
all assays, median $\rho$ & 91 & 0.163 & 0.101 & 0.111 & \textbf{0.153} \\
\bottomrule
\end{tabular}}
\end{table}

On pairwise concordance, the quantity closest to the prioritisation decision, \method{} is the best of
all methods (0.535 against 0.497 for the released model). With the endpoints separated it is also best
on the functional assays, which are 60 of the 91; on the 23 binding assays every fine-tuned method
improves on the released model, and uniform replay leads \method{} there by 0.013. On median
within-assay $\rho$ over all 91 assays, \method{} comes closest of the fine-tuned models to the released
model's ordering, within about 0.01 (0.153 against 0.163), whereas UR and OD lose about 0.05. That the
released model is nominally highest in that row belongs next to its target Fam.\ $\rho$ of 0.050: it
holds a within-assay ordering that it cannot carry across targets. \method{} is the only fine-tuned
method that acquires the cross-target ranking while keeping the within-assay ordering at the level of
the model it started from.

\subsection{Where the residual RMSE gap comes from}
\label{app:rebuttal-rmse}
Table~\ref{tab:rmse-decomp} compares RMSE on the 1,831 exact-label target test
records. Before recalibration, \method{} has a mean RMSE of 1.416 across three
seeds, compared with 1.371 for pretrained Boltz-2, 1.387 for FT and 1.448 for UR.

\begin{table}[tp]
\caption{\textbf{Decomposition of the exact-label target RMSE.} The 1,831 exact-label target test
records have a label sd of 1.370. Calibration slope is the coefficient of a least-squares fit of
the label on the prediction, so a value near 0.5 means the predictions are about twice as spread as they
should be relative to their correlation with the label. ``After recalibration'' refits a single affine
map $a\hat y + b$ on the target validation set and applies it unchanged to the test set.
Censoring-aware RMSE (RMSE cens.) uses all 2,379 target records, charging a bound zero error when the
prediction satisfies it. Columns: RMSE on exact labels, prediction sd, calibration slope, RMSE after
recalibration (RMSE recal.) and censoring-aware RMSE. Fine-tuned results are means over three
random seeds. The pretrained model is seed-independent. Bold marks the best value per column.}
\label{tab:rmse-decomp}
\centering
\small
\resizebox{\ifdim\width>\linewidth\linewidth\else\width\fi}{!}{%
\begin{tabular}{l ccccc}
\toprule
Method & RMSE & pred.\ sd & calib.\ slope & RMSE recal. & RMSE cens. \\
\midrule
Boltz-2 & \textbf{1.371} & 0.767 & \textbf{0.516} & 1.344 & 1.487 \\
FT & 1.387 & 0.796 & 0.497 & 1.321 & 1.538 \\
UR & 1.448 & 0.782 & 0.514 & 1.320 & 1.542 \\
\midrule
\method{} (ours) & 1.416 & \textbf{0.891} & 0.492 & \textbf{1.306} & \textbf{1.485} \\
\bottomrule
\end{tabular}}
\end{table}

All four models have calibration slopes near 0.5 on the exact-label test set.
After fitting an affine map for each model on the target validation set and applying
it unchanged to the test set, \method{} has the lowest RMSE in
Table~\ref{tab:rmse-decomp}. A paired record-level bootstrap gives
$\method{} - \text{pretrained} = -0.0382$ with 95\% CI $[-0.0522, -0.0240]$, and
$\method{} - \text{UR} = -0.0134$ with 95\% CI $[-0.0206, -0.0066]$, so both differences are resolved.
The censoring-aware RMSE over all 2,379 records is 1.485 for \method{} and
1.487 for the released model. FT has the lowest value among the fine-tuned
baselines in the table (1.538). On the exact-label subset, the released model's
predictions have an sd of 0.767, compared with 0.891 for \method{} and 1.370
for the labels.

\subsection{Robustness to the composition and coverage of the proxy}
\label{app:rebuttal-proxy}
Retention is measured on a proxy whose family composition and coverage need not match the true
pretraining mixture, and Theorem~\ref{thm:relative-retention} is stated under full coverage and matched
within-family distributions. We therefore perturb the proxy and rerun both \method{} and uniform replay
on each perturbation, holding every other training setting fixed, over three random seeds. The
composition is re-skewed as $p(\text{family}) \propto n^\alpha$ at $\alpha = +1$, $0$ and $-1$, where
$n$ is the number of records in a family, and the coverage is halved from 248 families to 124 at an
unchanged step count.

\begin{table}[tp]
\caption{\textbf{Proxy perturbations.} Each row re-builds the rehearsal proxy and reruns both methods
with every other setting unchanged. $\max_g \Delta_g$ is the worst-family degradation of
Table~\ref{tab:tail}; lower is better. Means over three random seeds, with the across-seed sd as a
subscript, written to two decimals without its leading zero. Every row is a head-to-head comparison at a
matched cost.}
\label{tab:proxy}
\centering
\small
\setlength{\tabcolsep}{4pt}
\resizebox{\ifdim\width>\linewidth\linewidth\else\width\fi}{!}{%
\begin{tabular}{l cc cc cc}
\toprule
& \multicolumn{2}{c}{$\max_g \Delta_g\downarrow$} & \multicolumn{2}{c}{Source Fam.\ $\rho\uparrow$} & \multicolumn{2}{c}{Target Fam.\ $\rho\uparrow$} \\
\cmidrule(lr){2-3}\cmidrule(lr){4-5}\cmidrule(lr){6-7}
Proxy & \method{} & UR & \method{} & UR & \method{} & UR \\
\midrule
Original (248 families) & 0.226\pmsd{.04} & 0.442\pmsd{.13} & 0.455\pmsd{.04} & 0.384\pmsd{.07} & 0.261\pmsd{.01} & 0.171\pmsd{.05} \\
$\alpha = 0$, uniform over families & 0.195\pmsd{.05} & 0.304\pmsd{.08} & 0.443\pmsd{.03} & 0.415\pmsd{.04} & 0.194\pmsd{.04} & 0.187\pmsd{.03} \\
$\alpha = +1$, large families up & 0.233\pmsd{.14} & 0.220\pmsd{.06} & 0.416\pmsd{.11} & 0.501\pmsd{.02} & 0.210\pmsd{.04} & 0.172\pmsd{.02} \\
50\% family coverage & 0.277\pmsd{.06} & 0.395\pmsd{.05} & 0.296\pmsd{.09} & 0.354\pmsd{.04} & 0.151\pmsd{.06} & 0.187\pmsd{.11} \\
$\alpha = -1$, inverse to family size & 0.349\pmsd{.06} & 0.335\pmsd{.03} & 0.294\pmsd{.05} & 0.403\pmsd{.04} & 0.124\pmsd{.10} & 0.256\pmsd{.01} \\
\bottomrule
\end{tabular}}
\end{table}

\begin{table}[tp]
\caption{\textbf{Provenance of every hyperparameter.} ``Selected'' means chosen on the target validation
set by median within-family Spearman correlation under protocol~IV; ``fixed in advance'' means the value
was set before any result was seen, with no validation statistic entering the choice; ``sensitivity
only'' means the setting was varied to report its effect, and those runs contributed nothing to
Table~\ref{tab:main}. The baseline strengths are of the second kind: the sweeps in
Table~\ref{tab:sweep} report their full range and fed no selection, so the configuration each baseline
contributes to Table~\ref{tab:main} is its prescribed setting rather than its best sweep point.}
\label{tab:provenance}
\centering
\footnotesize
\resizebox{\ifdim\width>\linewidth\linewidth\else\width\fi}{!}{%
\begin{tabular}{l l l}
\toprule
Method & Setting & Provenance \\
\midrule
All methods & step budget, equal target exposure, loss weights, optimizer & fixed in advance \\
All methods & checkpoint, by protocol~IV & selected \\
\midrule
$L^2$-SP & $\lambda = 1$ & fixed in advance; range swept in Table~\ref{tab:sweep} \\
EWC & $\lambda = 2$, on a Fisher rescaled to mean one & fixed in advance; range swept in Table~\ref{tab:sweep} \\
OD & $\lambda = 1$ & fixed in advance; range swept in Table~\ref{tab:sweep} \\
UR & source:target $1{:}1$ & fixed in advance, the replay stream shared by every rehearsal method; range swept in Table~\ref{tab:sweep} \\
AGEM & memory of 32 source batches & fixed in advance, as prescribed by \citet{chaudhry2019agem}; range swept in Table~\ref{tab:sweep} \\
FT & no tunable strength & n/a \\
\midrule
\method{} & step size $\eta$ & selected (Table~\ref{tab:eta-main}) \\
\method{} & source:target draw & selected (Table~\ref{tab:source-ratio}) \\
\method{} & $\lambda = 1$, $\epsilon = 0$, $\rho = 0.9$ & fixed in advance; sensitivity only in Fig.~\ref{fig:sensitivity} \\
\method{} & $G = 248$ rehearsal families & fixed in advance \\
\bottomrule
\end{tabular}}
\end{table}

Over the five settings of Table~\ref{tab:proxy} the worst-family comparison separates the two methods
on three and leaves them comparable on two. \method{} is ahead on the original proxy, at $\alpha = 0$ and under
halved coverage, by 0.226 against 0.442, 0.195 against 0.304 and 0.277 against 0.395, reductions of
49\%, 36\% and 30\% whose gaps all exceed the larger of the two across-seed standard deviations.
On the other two rows, the re-skews that change the family sizes most, the two methods are comparable:
the gaps are 0.013 at $\alpha = +1$ and 0.014 at $\alpha = -1$ in uniform replay's favour, increases of
6\% and 4\% that are both smaller than the across-seed spread of either method. Measured over three
seeds, differences of that size do not establish an ordering, whereas the three large ones do.

The second reading is stability. Over the five settings \method{}'s worst-family degradation stays
within $0.195$ to $0.349$, a range of 0.154, while uniform replay's moves from $0.220$ to $0.442$, a
range of 0.222. Uniform replay is the more proxy-sensitive of the two, which matters because the
composition and coverage of the proxy are exactly what cannot be checked against the unavailable
pretraining corpus. A useful way to read the same fact: \method{}'s worst value on any proxy we built,
0.349, is still below uniform replay's value on the proxy the rest of the paper uses, 0.442.

Uniform replay's best row is $\alpha = +1$, where the proxy is drawn in proportion to family size. That
is the composition under which its implicit assumption of a representative sample is closest to true,
so the reweighting \method{} performs has the least imbalance to exploit. The mechanism is the expected
one rather than a failure of the implementation.

Two further details. Under halved coverage \method{} is lower in all three seeds with non-overlapping
ranges, while the absolute level of retention falls for both methods, as
Proposition~\ref{prop:proxy-retention} predicts when the reference loss is estimated from half as many
families. At $\alpha = -1$, which allocates rehearsal inversely to family size so that the families
holding the most held-out records receive the least of it, \method{} does not keep its advantage at the
step size selected for the original proxy, since $\eta$ and the proxy composition are coupled through
the scale of the per-family excess losses. Re-selecting the step size confirms that reading and partly
repairs it. At $\eta = 0.1$ under halved coverage \method{} recovers the retention axis, source
Fam.\ $\rho$ 0.381 against uniform replay's 0.354, and draws level on the target axis, 0.194 against
0.187, where uniform replay's across-seed sd of 0.108 covers the gap; the across-seed spread also
collapses, our source sd falling from 0.091 at $\eta = 0.4$ to 0.011 at $\eta = 0.1$. Under
$\alpha = -1$ the same re-selection lifts target Fam.\ $\rho$ from 0.124 to 0.192 but does not catch
uniform replay's 0.256. Re-tuning $\eta$ therefore recovers the coverage axis and stabilises both, but
it does not recover the composition axis, and we report that as a limit of the method rather than as a
tuning detail.

\subsection{Which settings were fixed in advance and which were selected}
\label{app:rebuttal-provenance}
Table~\ref{tab:provenance} states, for every hyperparameter of every method, whether it was fixed before
any run, selected using the target validation set, or varied only as a sensitivity analysis that entered
no selection. No test data entered any choice, and the selection statistic is the one that also selects
checkpoints, the median within-family Spearman correlation on the target validation set.

\end{revblock}

%% file: figures/tail_delta.tex
\begin{figure}[tp]
\centering
\begin{tikzpicture}
\begin{groupplot}[
  group style={group size=2 by 1, horizontal sep=1.4cm},
  width=0.47\textwidth, height=5.6cm,
  tick label style={font=\scriptsize},
  label style={font=\scriptsize},
  title style={font=\small},
  grid=major, grid style={gray!18},
  ymin=-0.46, ymax=0.70,
]
\nextgroupplot[
  title={Families ordered by $\Delta_g$},
  xlabel={family rank (worst to best)}, ylabel={$\Delta_g$ (lower is better)},
  xmin=0.5, xmax=36.5,
  legend style={font=\scriptsize, at={(1.22,-0.38)}, anchor=north, legend columns=4,
                draw=gray!40, column sep=14pt, /tikz/every even column/.append style={column sep=4pt},
                row sep=2pt},
  legend cell align=left,
]
\addplot[gray!70, solid, semithick, mark=none] coordinates {(1,0.3887) (2,0.2511) (3,0.2145) (4,0.2121) (5,0.1788) (6,0.1741) (7,0.1194) (8,0.1035) (9,0.1027) (10,0.0816) (11,0.0749) (12,0.0688) (13,0.0666) (14,0.0657) (15,0.0612) (16,0.0445) (17,0.0404) (18,0.0386) (19,0.0378) (20,0.0274) (21,0.0241) (22,0.0078) (23,0.0027) (24,-0.0061) (25,-0.0215) (26,-0.0231) (27,-0.0309) (28,-0.0319) (29,-0.0321) (30,-0.0629) (31,-0.0797) (32,-0.0958) (33,-0.1118) (34,-0.1763) (35,-0.1860) (36,-0.1921)};
\addlegendentry{FT}
\addplot[brown!70, solid, semithick, mark=none] coordinates {(1,0.4802) (2,0.3371) (3,0.2326) (4,0.2245) (5,0.2137) (6,0.1685) (7,0.1364) (8,0.1297) (9,0.1263) (10,0.1072) (11,0.1055) (12,0.1029) (13,0.0938) (14,0.0852) (15,0.0532) (16,0.0530) (17,0.0478) (18,0.0470) (19,0.0315) (20,0.0298) (21,0.0291) (22,0.0285) (23,0.0196) (24,0.0155) (25,0.0123) (26,-0.0054) (27,-0.0305) (28,-0.0543) (29,-0.0557) (30,-0.0564) (31,-0.0645) (32,-0.0782) (33,-0.0792) (34,-0.0855) (35,-0.1039) (36,-0.1453)};
\addlegendentry{$L^2$-SP}
\addplot[olive!80, solid, semithick, mark=none] coordinates {(1,0.2998) (2,0.2331) (3,0.2288) (4,0.1619) (5,0.1600) (6,0.1378) (7,0.1362) (8,0.1277) (9,0.1134) (10,0.0834) (11,0.0813) (12,0.0771) (13,0.0749) (14,0.0717) (15,0.0678) (16,0.0617) (17,0.0564) (18,0.0425) (19,0.0362) (20,0.0283) (21,0.0238) (22,0.0220) (23,0.0110) (24,0.0047) (25,0.0004) (26,-0.0147) (27,-0.0213) (28,-0.0262) (29,-0.0274) (30,-0.0386) (31,-0.0537) (32,-0.0564) (33,-0.0592) (34,-0.0613) (35,-0.1245) (36,-0.1292)};
\addlegendentry{EWC}
\addplot[teal, solid, semithick, mark=none] coordinates {(1,0.2373) (2,0.1709) (3,0.1653) (4,0.0992) (5,0.0888) (6,0.0623) (7,0.0519) (8,0.0326) (9,0.0311) (10,0.0205) (11,0.0171) (12,0.0166) (13,0.0151) (14,0.0112) (15,-0.0042) (16,-0.0118) (17,-0.0203) (18,-0.0316) (19,-0.0326) (20,-0.0345) (21,-0.0354) (22,-0.0368) (23,-0.0395) (24,-0.0464) (25,-0.0484) (26,-0.0516) (27,-0.0572) (28,-0.0591) (29,-0.0635) (30,-0.0811) (31,-0.0912) (32,-0.0915) (33,-0.1211) (34,-0.1993) (35,-0.2360) (36,-0.2778)};
\addlegendentry{OD}
\addplot[orange!90!black, solid, semithick, mark=none] coordinates {(1,0.3462) (2,0.2599) (3,0.2415) (4,0.1990) (5,0.1573) (6,0.1374) (7,0.1196) (8,0.1189) (9,0.0853) (10,0.0585) (11,0.0495) (12,0.0436) (13,0.0425) (14,0.0292) (15,0.0281) (16,0.0242) (17,0.0155) (18,-0.0006) (19,-0.0019) (20,-0.0070) (21,-0.0217) (22,-0.0759) (23,-0.0780) (24,-0.0919) (25,-0.1109) (26,-0.1157) (27,-0.1181) (28,-0.1232) (29,-0.1509) (30,-0.1772) (31,-0.1780) (32,-0.1997) (33,-0.2073) (34,-0.2099) (35,-0.2782) (36,-0.3149)};
\addlegendentry{UR}
\addplot[violet, solid, semithick, mark=none] coordinates {(1,0.6530) (2,0.3200) (3,0.2190) (4,0.2101) (5,0.1994) (6,0.1961) (7,0.1746) (8,0.1675) (9,0.1668) (10,0.1112) (11,0.1096) (12,0.1039) (13,0.1006) (14,0.0556) (15,0.0497) (16,0.0454) (17,0.0418) (18,0.0390) (19,0.0200) (20,0.0038) (21,-0.0510) (22,-0.0541) (23,-0.0558) (24,-0.0766) (25,-0.1009) (26,-0.1128) (27,-0.1223) (28,-0.1316) (29,-0.1319) (30,-0.1611) (31,-0.1718) (32,-0.1891) (33,-0.1938) (34,-0.2668) (35,-0.2792) (36,-0.3261)};
\addlegendentry{AGEM}
\addplot[blue!55!black, dashed, semithick, mark=none] coordinates {(1,0.2344) (2,0.2223) (3,0.2057) (4,0.1882) (5,0.1835) (6,0.1621) (7,0.1519) (8,0.1141) (9,0.0991) (10,0.0608) (11,0.0588) (12,0.0552) (13,0.0325) (14,0.0250) (15,0.0169) (16,0.0038) (17,0.0037) (18,-0.0178) (19,-0.0341) (20,-0.0465) (21,-0.0539) (22,-0.0684) (23,-0.0717) (24,-0.0757) (25,-0.0882) (26,-0.1380) (27,-0.1501) (28,-0.1510) (29,-0.1566) (30,-0.1659) (31,-0.1711) (32,-0.2014) (33,-0.2207) (34,-0.2228) (35,-0.2556) (36,-0.4214)};
\addlegendentry{Group DRO (abs.)}
\addplot[red!80!black, solid, ultra thick, mark=none] coordinates {(1,0.2260) (2,0.1337) (3,0.1276) (4,0.0993) (5,0.0874) (6,0.0827) (7,0.0693) (8,0.0562) (9,0.0485) (10,0.0353) (11,0.0297) (12,0.0184) (13,0.0177) (14,0.0092) (15,0.0045) (16,-0.0059) (17,-0.0119) (18,-0.0264) (19,-0.0305) (20,-0.0489) (21,-0.0491) (22,-0.0602) (23,-0.0652) (24,-0.0730) (25,-0.0796) (26,-0.0966) (27,-0.1302) (28,-0.1445) (29,-0.1542) (30,-0.1661) (31,-0.1871) (32,-0.1944) (33,-0.2145) (34,-0.2741) (35,-0.2992) (36,-0.4204)};
\addlegendentry{\method{} (ours)}
\addplot[black, densely dotted, thin, mark=none, forget plot] coordinates {(0.5,0) (36.5,0)};
\nextgroupplot[
  title={Same values as box plots},
  ylabel={$\Delta_g$},
  xtick={1,2,3,4,5,6,7,8},
  xticklabels={FT,$L^2$-SP,EWC,OD,UR,AGEM,gDRO,\method{}},
  x tick label style={rotate=35, anchor=north east, font=\scriptsize},
  xmin=0.4, xmax=8.6,
  boxplot/draw direction=y,
]
\addplot+[boxplot prepared={draw position=1, lower whisker=-0.1921, lower quartile=-0.0311, median=0.0382, upper quartile=0.0869, upper whisker=0.3887}, gray!70, solid, semithick, mark=none] coordinates {};
\addplot+[boxplot prepared={draw position=2, lower whisker=-0.1453, lower quartile=-0.0365, median=0.0392, upper quartile=0.1120, upper whisker=0.4802}, brown!70, solid, semithick, mark=none] coordinates {};
\addplot+[boxplot prepared={draw position=3, lower whisker=-0.1292, lower quartile=-0.0225, median=0.0394, upper quartile=0.0909, upper whisker=0.2998}, olive!80, solid, semithick, mark=none] coordinates {};
\addplot+[boxplot prepared={draw position=4, lower whisker=-0.2778, lower quartile=-0.0577, median=-0.0321, upper quartile=0.0232, upper whisker=0.2373}, teal, solid, semithick, mark=none] coordinates {};
\addplot+[boxplot prepared={draw position=5, lower whisker=-0.3149, lower quartile=-0.1193, median=-0.0013, upper quartile=0.0652, upper whisker=0.3462}, orange!90!black, solid, semithick, mark=none] coordinates {};
\addplot+[boxplot prepared={draw position=6, lower whisker=-0.3261, lower quartile=-0.1246, median=0.0295, upper quartile=0.1251, upper whisker=0.6530}, violet, solid, semithick, mark=none] coordinates {};
\addplot+[boxplot prepared={draw position=7, lower whisker=-0.4214, lower quartile=-0.1503, median=-0.0260, upper quartile=0.0704, upper whisker=0.2344}, blue!55!black, solid, semithick, mark=none] coordinates {};
\addplot+[boxplot prepared={draw position=8, lower whisker=-0.4204, lower quartile=-0.1338, median=-0.0284, upper quartile=0.0386, upper whisker=0.2260}, red!80!black, solid, semithick, mark=none] coordinates {};
\addplot[black, densely dotted, thin, mark=none, forget plot] coordinates {(0.4,0) (8.6,0)};
\end{groupplot}
\end{tikzpicture}
\vspace{1.5cm}
\caption{\textbf{Held-out per-family degradation, family by family.} Each curve or box summarizes the
36 values of $\Delta_g$ of Table~\ref{tab:tail}, the change in mean held-out pointwise loss on a source
test family relative to the frozen pretrained model; the dotted line at zero is the pretrained model, so
everything above it is a family that got worse. Left: the 36 families ordered from worst to best for each
method, so the upper tail is the left edge of the plot and the rank at which a curve crosses zero is the
number of families that deteriorate. Right: the same values as box plots, with whiskers spanning the full
range, where gDRO is Group DRO with the absolute $q$ signal. Here each family's $\Delta_g$ is averaged over the three seeds before the distribution is formed,
whereas Table~\ref{tab:tail} averages each statistic over seeds; the two therefore differ slightly in the
extremes, and the ordering of the methods is the same. \method{} has the lowest curve over most of the
range and the lowest worst family; output distillation crosses zero slightly earlier, that is it has
marginally fewer deteriorating families, with a heavier tail.}
\label{fig:tail}
\end{figure}
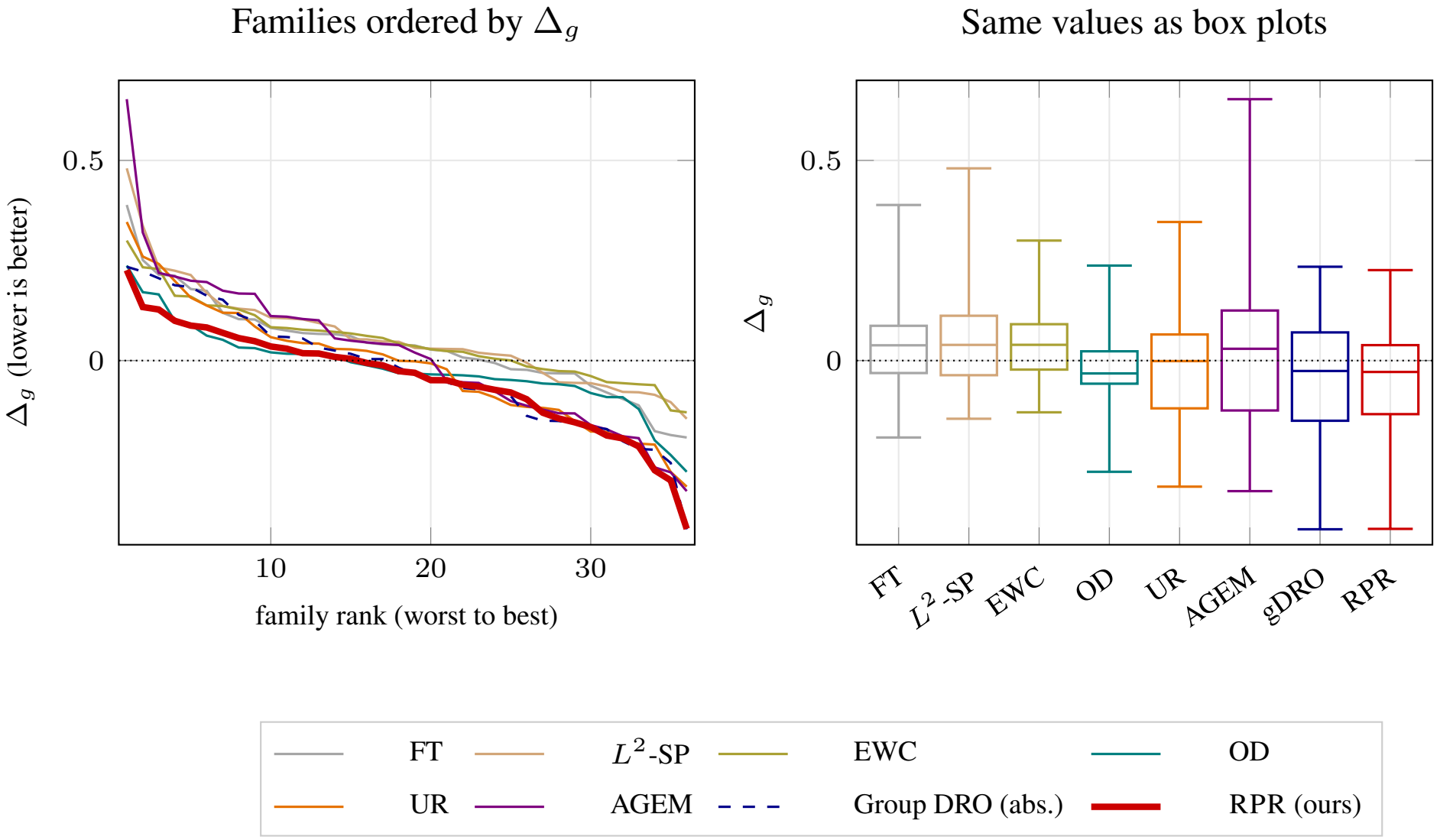

%% file: figures/pareto.tex
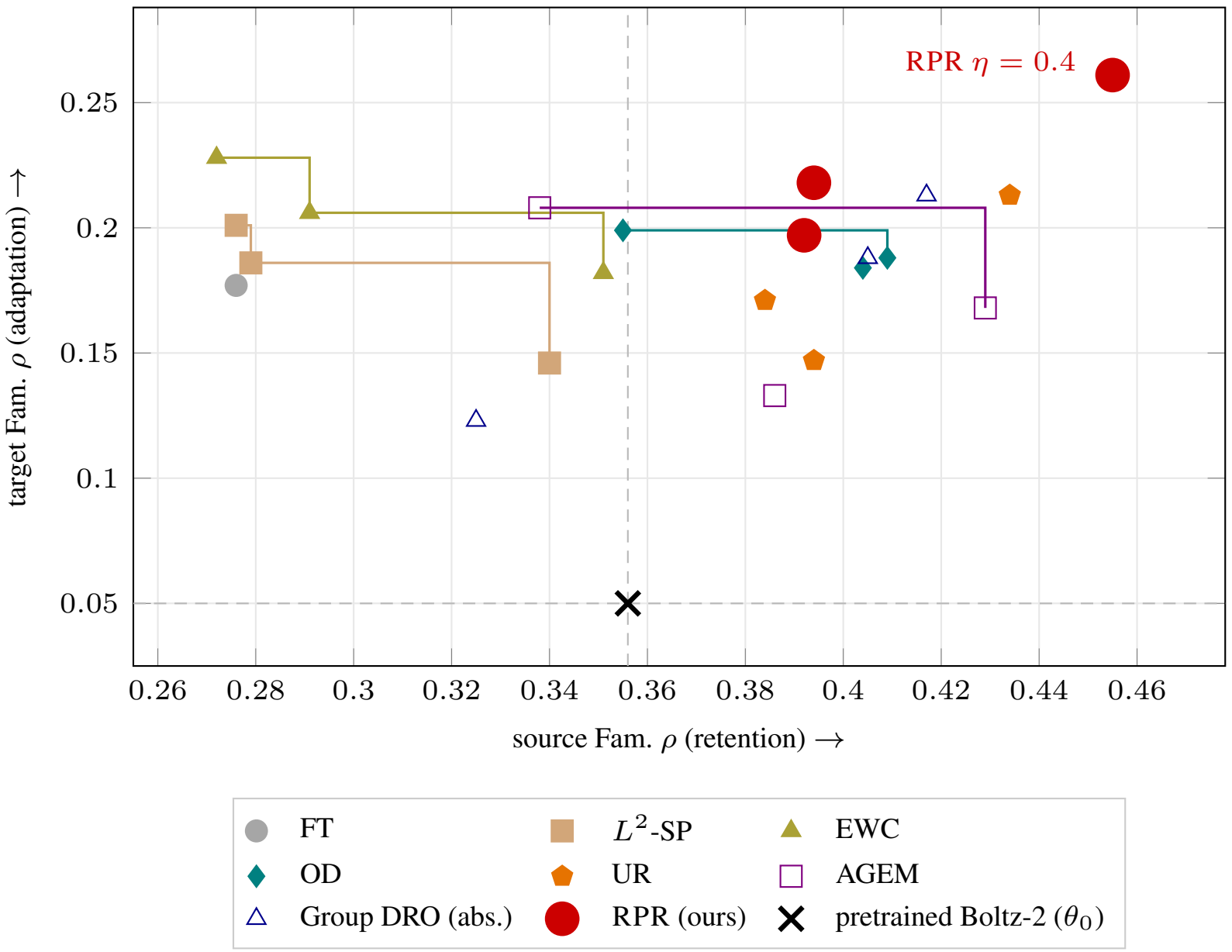
\begin{figure}[tp]
\centering
\begin{tikzpicture}
\begin{axis}[
  width=0.78\textwidth, height=7.2cm,
  xlabel={source Fam.\ $\rho$ (retention) $\rightarrow$},
  ylabel={target Fam.\ $\rho$ (adaptation) $\rightarrow$},
  xmin=0.255, xmax=0.478, ymin=0.025, ymax=0.288,
  tick label style={font=\scriptsize}, label style={font=\scriptsize},
  grid=major, grid style={gray!18},
  ytick={0.05,0.10,0.15,0.20,0.25},
  yticklabel style={/pgf/number format/fixed, /pgf/number format/precision=2},
  scaled y ticks=false,
  legend style={font=\scriptsize, at={(0.5,-0.20)}, anchor=north, legend columns=3,
                draw=gray!40, column sep=6pt},
  legend cell align=left,
]
\addplot[gray!55, densely dashed, thin, mark=none, forget plot] coordinates {(0.356,0.025) (0.356,0.288)};
\addplot[gray!55, densely dashed, thin, mark=none, forget plot] coordinates {(0.255,0.050) (0.478,0.050)};
\addplot[only marks, gray!70, mark=*, mark size=2.6pt] coordinates {(0.2760,0.1770)};
\addlegendentry{FT}
\addplot[brown!70, semithick, mark=none, forget plot] coordinates {(0.2760,0.2010) (0.2790,0.2010) (0.2790,0.1860) (0.3400,0.1860) (0.3400,0.1460)};
\addplot[only marks, brown!70, mark=square*, mark size=2.6pt] coordinates {(0.2760,0.2010) (0.2790,0.1860) (0.3400,0.1460)};
\addlegendentry{$L^2$-SP}
\addplot[olive!80, semithick, mark=none, forget plot] coordinates {(0.2720,0.2280) (0.2910,0.2280) (0.2910,0.2060) (0.3510,0.2060) (0.3510,0.1820)};
\addplot[only marks, olive!80, mark=triangle*, mark size=2.6pt] coordinates {(0.2720,0.2280) (0.2910,0.2060) (0.3510,0.1820)};
\addlegendentry{EWC}
\addplot[teal, semithick, mark=none, forget plot] coordinates {(0.3550,0.1990) (0.4090,0.1990) (0.4090,0.1880)};
\addplot[only marks, teal, mark=diamond*, mark size=2.6pt] coordinates {(0.4090,0.1880) (0.4040,0.1840) (0.3550,0.1990)};
\addlegendentry{OD}
\addplot[only marks, orange!90!black, mark=pentagon*, mark size=2.6pt] coordinates {(0.4340,0.2130) (0.3940,0.1470) (0.3840,0.1710)};
\addlegendentry{UR}
\addplot[violet, semithick, mark=none, forget plot] coordinates {(0.3380,0.2080) (0.4290,0.2080) (0.4290,0.1680)};
\addplot[only marks, violet, mark=square, mark size=2.6pt] coordinates {(0.3380,0.2080) (0.3860,0.1330) (0.4290,0.1680)};
\addlegendentry{AGEM}
\addplot[only marks, blue!55!black, mark=triangle, mark size=2.6pt] coordinates {(0.4170,0.2130) (0.3250,0.1230) (0.4050,0.1880)};
\addlegendentry{Group DRO (abs.)}
\addplot[only marks, red!80!black, mark=*, mark size=4pt] coordinates {(0.3940,0.2180) (0.4550,0.2610) (0.3920,0.1970)};
\addlegendentry{\method{} (ours)}
\addplot[only marks, black, mark=x, mark size=4pt, very thick] coordinates {(0.356,0.050)};
\addlegendentry{pretrained Boltz-2 ($\theta_0$)}
\node[font=\scriptsize, anchor=east, red!80!black] at (axis cs:0.4505,0.2655) {\method{} $\eta=0.4$};
\end{axis}
\end{tikzpicture}
\vspace{-0.15cm}
\caption{\textbf{Source retention and target adaptation across the reported grid.}
Each configuration marker shows a three-seed mean for one of the 22
configurations listed in Table~\ref{tab:sweep}. Rehearsal configurations in this
grid use at most a $1{:}1$ source-to-target draw ratio. The step lines connect
each method's non-dominated configurations, and the dashed lines cross at the
pretrained Boltz-2 reference $\theta_0$. Within this grid, \method{} at
$\eta=0.4$ is the sole non-dominated configuration.}
\label{fig:pareto}
\end{figure}